%% file: paper.tex
\documentclass[]{fairmeta}
\usepackage{horizonlab}

\definecolor{hwmink}{HTML}{19354A}
\input{table/report_style}

\newcommand{\codeurl}{https://github.com/HorizonRobotics/HWM}
\newcommand{\projecturl}{https://horizonrobotics.github.io/HWM}

\title{\calmfont{\fontsize{17pt}{21pt}\selectfont
HWM-0 Technical Report:\\[3pt]
Scaling Robot Learning through Unified World Modeling}}

\author{\calmfont{Horizon Robotics World Model Team}}

\code{\href{\codeurl}{https://github.com/HorizonRobotics/HWM}}
\webpage{\href{\projecturl}{https://horizonrobotics.github.io/HWM}}

\begin{document}

\abstract{

Building generalist robots requires learning from diverse world experience beyond robot demonstrations.
We introduce HWM-0 (Horizon World Model), a unified world model that integrates embodied understanding, world prediction, and action prediction.
By jointly modeling task semantics, visual dynamics, and shared task-space actions, HWM-0 learns from over 100,000 hours of human, robot, and simulated experience.
A single checkpoint achieves competitive performance across five robot benchmarks without benchmark-specific post-training.
Scaling egocentric experience improves action prediction and closed-loop robot execution.
HWM-0 achieves leading performance across multiple robot benchmarks and demonstrates strong instruction following in understanding, prediction, and execution.
Real-world experiments further demonstrate generalist manipulation, dexterous adaptation, and agent-guided execution.
These results support unified world modeling as a scalable foundation for robot learning.

}

\sbox{\hwmTitleLogos}{%
  \includegraphics[width=1.5cm]{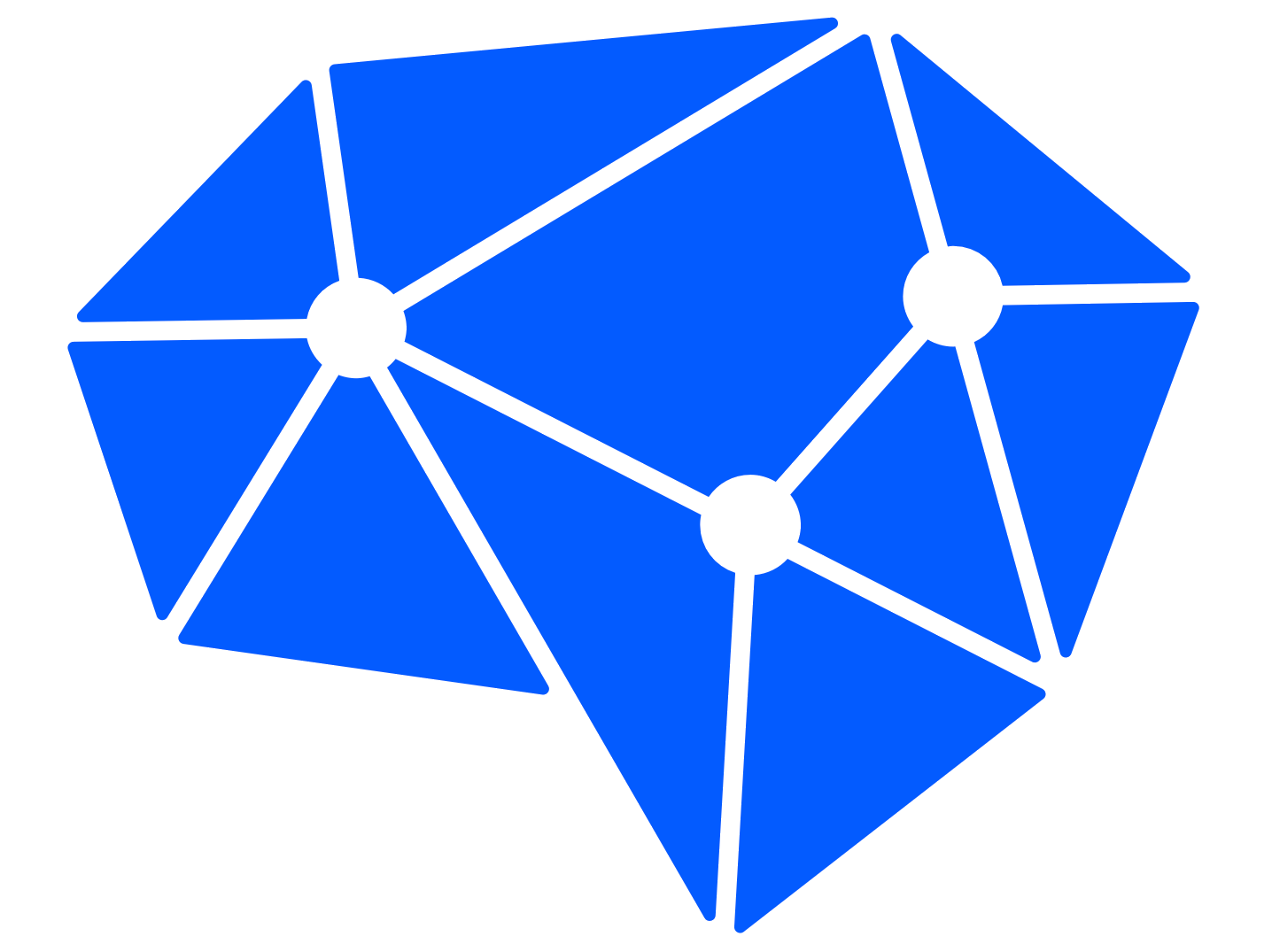}%
}
\maketitle
\input{figure/report_overview}
\hwmcontentspage
\input{sections/introduction}
\input{sections/method}
\input{sections/data_training}

\input{sections/evaluation}

\input{sections/conclusion}

\input{sections/authors}

\clearpage
\bibliographystyle{unsrtnat}
\bibliography{paper}
\clearpage
\appendix

\input{sections/appendix}

\end{document}

%% file: table/report_style.tex
\colorlet{hwmTableInk}{hwmblue}
\colorlet{hwmTableHead}{white}
\colorlet{hwmTableBand}{white}
\colorlet{hwmTableGroupInk}{hwmblue}
\colorlet{hwmTableRule}{black}

\definecolor{hwmTableOurs}{HTML}{F4F9FE}

\newcolumntype{Y}{>{\raggedright\arraybackslash}X}
\newcolumntype{G}[1]{>{\centering\arraybackslash}p{#1}}
\newcolumntype{Q}[1]{>{\centering\arraybackslash\bfseries}p{#1}}
\newcolumntype{B}{>{\bfseries}c}
\newenvironment{CompactReportTabular}[1]{%
  \begin{adjustbox}{max width=\linewidth}%
  \begin{tabular}{#1}%
}{%
  \end{tabular}%
  \end{adjustbox}%
}
\newlength{\ReportTableWidth}
\newcommand{\ReportTable}[1][1.12]{%
  \centering\small
  \setlength{\ReportTableWidth}{\linewidth}%
  \setlength{\tabcolsep}{4pt}%
  \renewcommand{\arraystretch}{#1}%
  \arrayrulecolor{hwmTableRule}%
  \setlength{\heavyrulewidth}{.75pt}%
  \setlength{\lightrulewidth}{.40pt}%
  \setlength{\cmidrulewidth}{.30pt}%
  \setlength{\aboverulesep}{1.2pt}%
  \setlength{\belowrulesep}{1.5pt}%
  \setlength{\cmidrulesep}{1pt}%
  \captionsetup{font=small,labelfont={bf,color=hwmblue},labelsep=period,
    justification=justified,singlelinecheck=false,skip=6pt}%
}
\newcommand{\ReportTableStandard}{\ReportTable[1.12]}
\newenvironment{ReportTableBlock}[1]{%
  \centering\begin{minipage}{#1}%
}{%
  \end{minipage}\par
}
\newcommand{\ReportTableCompact}{%
  \ReportTable[1.14]%
  \footnotesize
  \setlength{\tabcolsep}{2.5pt}%
}
\newcommand{\TableFlushRule}[1]{\specialrule{#1}{0pt}{0pt}}
\newcommand{\TableHead}[1]{\leavevmode{\sffamily\bfseries\color{hwmTableInk}#1}}
\newcommand{\TableHeadLines}[1]{\TableHead{\ensuremath{%
  \vcenter{\kern2pt\hbox{\shortstack{#1}}\kern2pt}}}}
\newcommand{\TableGroup}[1]{\leavevmode{\sffamily\bfseries\color{hwmTableGroupInk}#1}}
\newcommand{\TableBest}[1]{\textbf{#1}}
\newcommand{\IFCell}[2]{%
    \textcolor{black!65}{#1}%
    \kern0.5pt\textcolor{black!35}{/}\kern0.5pt%
    #2%
}

%% file: figure/report_overview.tex
\begin{figure}[!htbp]
\centering
\includegraphics[width=\linewidth]{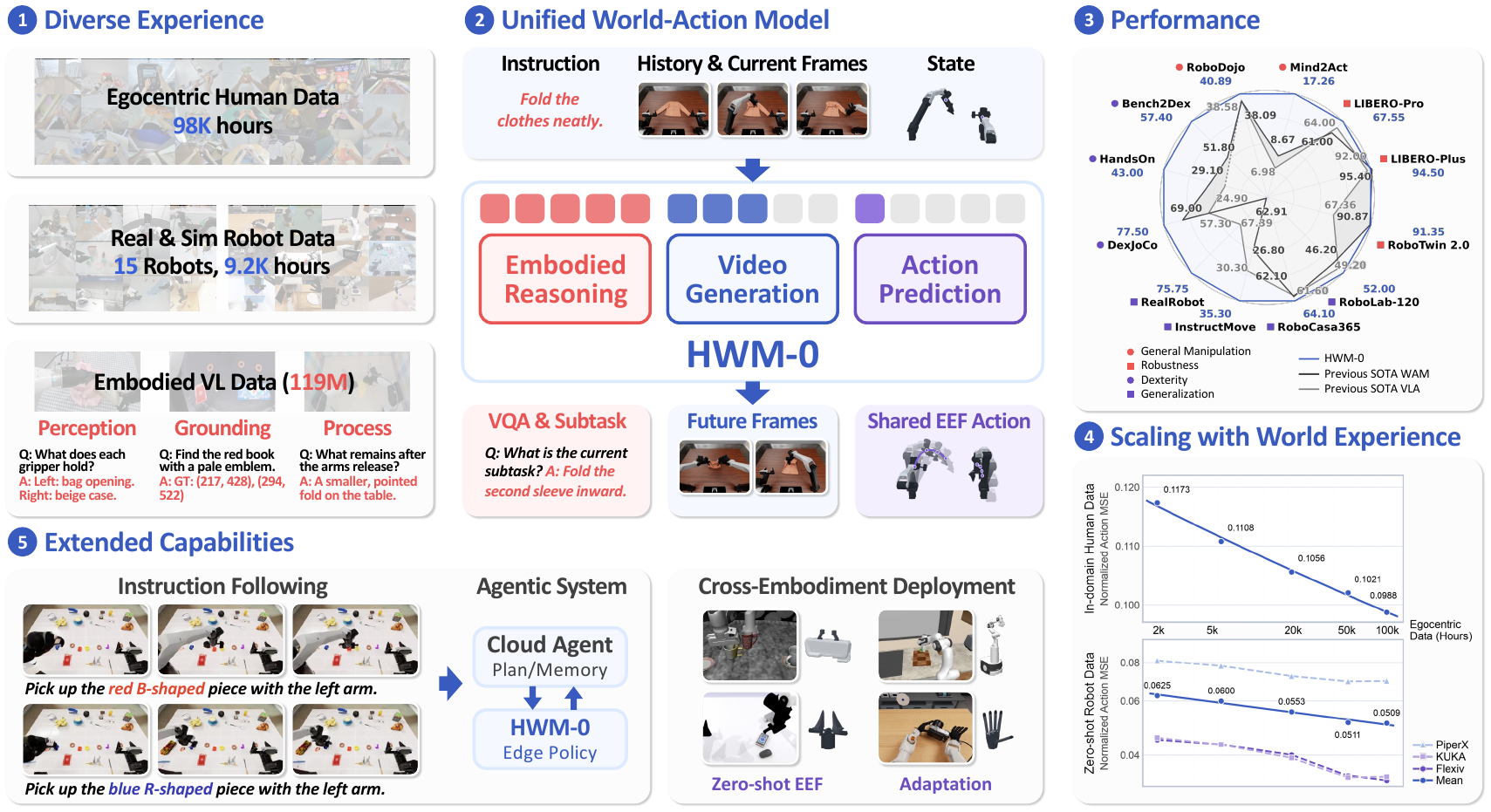}
\caption{\textbf{HWM-0 overview.} HWM-0 learns from diverse world experience at scale by integrating embodied understanding, world prediction, and action prediction within a unified world model. HWM-0 achieves leading performance across multiple robot benchmarks and exhibits improved action prediction as egocentric training data increases. Beyond benchmark performance, HWM-0 further demonstrates versatility in instruction following, agent-guided execution, and cross-embodiment deployment.}
\label{fig:overview}
\end{figure}

%% file: sections/introduction.tex
\section{Introduction}
\label{sec:introduction}

A generalist robot model should learn from diverse world experience at scale and acquire capabilities that transfer across tasks, environments, and embodiments.
Recent vision-language-action (VLA) models have made substantial
progress toward generalist control by training on diverse robot
demonstrations~\citep{rtx,pi0,pi05,qwenrobotmanip}.
However, collecting robot demonstrations is slow and costly, and their limited diversity constrains the scaling of robot learning. Human videos and simulation offer promising sources of experience beyond robot demonstrations, yet each has limitations: human videos capture diverse physical interactions without directly providing robot control signals, while simulation introduces discrepancies in appearance and physical dynamics.
The core challenge, therefore, is to learn across heterogeneous data sources that differ in observations, temporal structures, action representations,
and available supervision.

World-action models (WAMs) bridge visual experience and robot control by coupling world prediction with action learning~\citep{dreamzero,rewam}.
World prediction provides a shared learning objective across embodiments, enabling robot policies to learn from human videos with or without action labels~\citep{ego4wam}.
Yet different embodiments share more than visual dynamics: they also share task semantics and task-space motion.
Task semantics specify the intended interaction~\citep{cogwam}, while task-space motion provides a common representation of how different embodiments perform it~\citep{wax}.
These observations motivate \emph{unified world modeling}, which integrates embodied understanding, world prediction, and action prediction within a shared learning framework.

We introduce HWM-0, a unified world model for scalable robot learning from diverse world experience (\ReportFloatRef[Figure]{fig:overview}).
HWM-0 integrates embodied understanding with joint world-action prediction, grounding future interactions and robot actions in task intent. Across embodiments, it models interaction dynamics from observation history and represents motion in a shared task space while retaining native control information.

Trained on over 100,000 hours of human, robot, and simulated interactions, HWM-0 achieves leading performance across ten major robot learning benchmarks.
Increasing the amount of egocentric training data improves action prediction and closed-loop execution, with gains extending beyond the training distribution.
HWM-0 further extends robot capabilities through model adaptation and agent composition.
We organize the report around three contributions:

\begin{itemize}[leftmargin=*]

\item \HWMLeadIn{Unified Learning from Diverse Experience.}
We develop a unified world model that learns task semantics, visual dynamics, and actions from over 100,000 hours of heterogeneous experience. A single checkpoint with a shared action head achieves competitive performance across five robot benchmarks without benchmark-specific post-training, while downstream adaptation enables leading performance across a broader range of benchmarks.

\item \HWMLeadIn{Scaling Robot Learning with World Experience.}
We show that increasing egocentric human experience improves action prediction and closed-loop robot execution. Gains on held-out robot observations and unseen task variants support scaling robot learning with human experience.

\item \HWMLeadIn{Embodied Understanding and Instruction Following.}
We demonstrate HWM-0's embodied understanding capabilities and its ability to follow instructions in world prediction and robot execution.
These capabilities provide a natural-language interface for extending robot execution through high-level planning and agent composition.

\end{itemize}

\newpage

%% file: sections/method.tex
\section{HWM-0 Model}
\label{sec:method}

\subsection{Unified Model Architecture}
HWM-0 is a unified world model for embodied understanding, world prediction, and robot control (\ReportFloatRef[Figure]{fig:architecture}). The understanding branch is a vision-language model (VLM) that encodes the instruction and visual input into semantic representations. The video and action branches form a dual-branch mixture of transformers (MoT)~\citep{mot} that predicts future video and actions. Both branches are conditioned directly on these semantic representations, and the action branch additionally attends to predictive features from the video branch.
The model configuration is summarized in Appendix~\ref{sec:model_configuration}.
\input{figure/architecture}

\paragraph{Understanding branch.}
The understanding branch is a vision-language model (VLM) that takes task instruction and visual observation as input. It grounds the instruction in the scene by associating it with the relevant objects and their spatial relations. During joint training, the video and action branches cross-attend to VLM hidden states at selected prompt positions. These hidden states serve as semantic representations that provide both branches with scene-grounded task information (Section~\ref{sec:embodied_understanding}).

\paragraph{Video branch.}
The video branch predicts future observations given the task instruction and visual history. Our fine-tuned embodied VLM jointly encodes the instruction and the current observation. The video DiT incorporates these multimodal features and historical observations to model future dynamics in the latent space of a causal video autoencoder. We train the video DiT using flow matching~\citep{flowmatching} to predict the velocity of noisy future latents.  Section~\ref{sec:video_pretraining} describes video generation and pretraining, while Section~\ref{sec:cross_embodiment} details the encoding and packing of historical observations.

\paragraph{Action branch.}
The action branch predicts action chunks in a shared action representation comprising end-effector (EEF) poses and opening. It is a 32-block transformer with hidden size 1,024. Its input sequence starts with a clean proprioceptive state token, whose missing or invalid channels are masked to zero. The state token is followed by 48 noisy action tokens, one per step at 30\,Hz. The flow velocity of each action token is predicted through a linear projection. When a target robot uses a different control interface, we add an embodiment-specific input projection and output head for its native state and action channels (Section~\ref{sec:cross_embodiment}). For video-to-action attention, video keys are mapped to the action time axis via modality-aligned rotary position encodings (RoPE)~\citep{rope}.

\paragraph{Asymmetric world-action attention.}
The video and action branches are coupled through asymmetric world-action attention.
Both branches receive semantic representations from the VLM through cross-attention.
During joint denoising, the action branch attends to intermediate video features at selected layers, capturing both current observations and predicted dynamics without RGB decoding.
This asymmetric attention mechanism allows the video branch to be trained independently on videos without action annotations.

During joint training on action-labeled samples, the action loss can also update the video branch. Semantic conditioning and video-to-action attention provide complementary inputs to action prediction: task intent grounded in the scene and predictive features of how the scene evolves. The inference modes are described in Appendix~\ref{sec:inference_recipe}.

\subsection{Embodied Vision-Language Learning}
\label{sec:embodied_understanding}

General visual and language understanding underpins embodied intelligence. Robot learning also requires grounding task intent in the current physical state: what the model perceives, where it attends, which subtask it predicts, and how it expects the scene to change. We develop task-oriented embodied understanding to condition world-action learning.

\paragraph{Task-oriented embodied understanding.}
We consider four capabilities for task-oriented embodied understanding.
Object and scene recognition identifies objects involved in an interaction, their visible properties, and gripper states. For example, the prompt ``Describe the current state of the gripper on the left arm'' is answered with ``holding''. Spatial localization grounds object descriptions in the image through points and bounding boxes and captures relative position through left--right relations and object ordering. The description ``A narrow light-blue pen lying nearly vertically'' is paired with the point $(349, 462)$.

Given the current observation and the overall task instruction, the prediction of the subtask identifies which subtask the robot should perform at that frame. Each frame takes its subtask phrase from the annotated segment it belongs to. For the instruction ``Pack the permanent magnet ingot'', frames in the pickup segment are labeled ``Pick up the permanent magnet ingot from the table''. In addition, process prediction captures how the current subtask unfolds and what changes by the end of the interaction. We use segment-level annotations that describe the manipulation skill, the objects involved, and the outcome. For example, the left gripper lowers a pink toy into an open box and releases it, leaving all three toys visible in the box.

\paragraph{Vision-language supervision.}
We develop these capabilities through supervised fine-tuning of the vision-language model in the understanding branch. The supervision associates visual observations with task-relevant semantic information. Each training example pairs a visual observation $o_i$ and a text prompt $q_i$ with an annotated response $y_i$. We train the VLM to generate the response autoregressively by minimizing the mean token-level cross-entropy
\begin{equation}
  \mathcal{L}_{\mathrm{Text}}
  = -\frac{1}{\sum_{i=1}^{B} T_i}
    \sum_{i=1}^{B} \sum_{t=1}^{T_i}
    \log p_{\theta}\!\left(y_{i,t} \mid o_i, q_i, y_{i,<t}\right),
\end{equation}
where $B$ is the batch size and $T_i$ is the number of supervised response tokens in example $i$.

\paragraph{Semantic conditioning for world-action learning.}
We refer to the use of the understanding branch's learned semantic representations to condition world prediction and action prediction as semantic conditioning. The task instruction specifies the intended interaction; the semantic representations ground it in the observations. During unified world-action mid-training (Stage 3, Section~\ref{sec:training}), the understanding branch remains frozen while the video and action branches learn under semantic conditioning. We examine the resulting instruction-following capabilities in Section~\ref{sec:instruction}.

\subsection{Embodied Video Generation}
\label{sec:video_pretraining}

\paragraph{Instruction-grounded future prediction.}
Recent robot policies and world-action models use video prediction to support action learning. Prior methods differ in how they use it. VPP and VPP2~\citep{vpp,vpp2} learn policies from predictive video representations. GigaWorld-Policy~\citep{gigaworldpolicy} uses video generation as an auxiliary training signal. WALL-WM~\citep{wallwm} adds event-level supervision to world-action modeling. To help action learning, a predicted video must show the interaction requested by the instruction. When multiple interactions are possible in the same scene, the model must predict the one specified by the instruction. In our preliminary experiments, a Wan-based video generator~\citep{wan,wan22ti2v} conditioned on UMT5~\citep{umt5} text embeddings struggled to follow instructions in such scenes. To address this limitation, we develop a new video generation framework that leverages the stronger multimodal understanding capabilities of our fine-tuned embodied VLM (Section~\ref{sec:embodied_understanding}). The VLM jointly encodes task instructions and visual observations, providing semantic guidance for video generation through its hidden states.

\paragraph{Vision-language-conditioned video generation.}
The video branch uses a diffusion transformer (DiT)~\citep{dit}
to predict future observations in the latent space of the causal
video VAE from Wan~2.2 TI2V-5B~\citep{wan22ti2v}.
The DiT processes the observation context and noisy future latents
as spatiotemporal tokens with rotary position embeddings (RoPE).
For temporal RoPE, we use physical time instead of discrete frame
indices. Each latent frame is assigned a timestamp $t_v$ in seconds
relative to the current observation ($t_v=0$).
This preserves the actual time intervals between frames and
accommodates videos with different frame rates and irregular sampling.
Video tokens attend to the hidden states of the understanding branch
(Section~\ref{sec:embodied_understanding}) through cross-attention.
The output head then maps the future video tokens back to the
latent grid to predict flow velocities.

\paragraph{Video pretraining objective.}
The video branch is first pretrained on approximately 100,000 hours of interaction video (Stage~2, Section~\ref{sec:training}). For each sample, a clean future latent $Y_v$ is mixed with Gaussian noise $\epsilon_v\sim\mathcal{N}(0,I)$ at a sampled level $\tau_v$, giving $\widetilde{Y}_v=(1-\tau_v)Y_v+\tau_v\epsilon_v$. Given $\widetilde{Y}_v$, $\tau_v$, and the conditioning context, the video branch predicts a velocity $\hat{u}_v$. The training objective is
\begin{equation}
  \mathcal{L}_{\mathrm{video}}
  = \mathbb{E}\!\left[\left\|\hat{u}_v-u_v\right\|_{M_v}^{2}\right],
  \qquad u_v=\epsilon_v-Y_v,
  \label{eq:video_pretraining_loss}
\end{equation}
where $\|\cdot\|_{M_v}^{2}$ is the mean squared error over valid future latent elements, excluding the observed conditioning frame and temporal padding. We weight all $\tau_v$ values equally and sample them with a timestep shift of 2.8. The Stage~2 video checkpoint initializes the video branch for unified world-action mid-training. Its intermediate features help the action branch predict instruction-driven scene changes.

\subsection{Cross-Embodiment World-Action Learning}
\label{sec:cross_embodiment}
Learning across human, robot, and simulated data requires addressing differences in interaction dynamics and action representations. Similar visual observations may correspond to different motion directions or interaction stages, while similar task intent may require different native controls across embodiments. We address these challenges through history-conditioned world prediction and shared task-space action representations~\citep{wax}. Modality-aligned RoPE couples the video and action branches for joint world-action learning.

\paragraph{History-conditioned world prediction.}
A single observation may not fully determine the dynamic state of an interaction. We condition world prediction on historical observations to capture motion trends, interaction phases, and previous task states.

To control the number of visual tokens, we use history packing, where we encode past and current observations with a causal video autoencoder and pack their latents at multiple resolutions:

\begin{equation}
  \mathcal{C}_t =
  \operatorname{Concat}\!\left[
  P_1(Z_t^{\mathrm{end}}),\,
  P_2(Z_t^{\mathrm{near}}),\,
  P_4(Z_t^{\mathrm{far}})
  \right].
\end{equation}

We retain the oldest and current latents at the finest scale and compress intermediate latents according to their temporal distance.
Each $P_s$ is a trainable 3D projection with kernel and stride $(s,2s,2s)$.

We assign RoPE relative to the current observation and pool per compression window.

The resulting context provides temporal information for modeling interaction dynamics while controlling the number of visual tokens. Future observations serve as prediction targets for learning these dynamics, even on samples without action labels.

\paragraph{Shared task-space actions.}
We distinguish shared actions, represented consistently across embodiments, from native actions, represented according to each robot's control interface. Although native action spaces differ across embodiments, similar physical interactions often involve similar task-space motion, providing a basis for cross-embodiment learning.

Our shared action representation consists of EEF poses and opening. Each side is represented by a 3D position, a 6D rotation representation, and a scalar opening value, yielding a 20-dimensional shared action representation for both sides. To ensure geometric consistency across embodiments, we standardize the EEF origin, local coordinate axes, and spatial reference frame.

\textbf{EEF origin.}
To accommodate grippers of varying lengths, dexterous hands, and human hands, we define the EEF origin at the human wrist or the base of the robot end effector. At deployment, geometric mappings or learned adapters translate shared task-space actions into embodiment-specific controls.

\textbf{Local coordinate axes.}
Different embodiments often use different local coordinate conventions, so equivalent physical poses have inconsistent representations. Following HoloBrain-0.5~\citep{holobrain05}, we unify the local EEF axes across embodiments.

\textbf{Spatial reference frame.}
To spatially align actions with visual observations, we express the EEF pose at each target step $k$ in the camera frame $C_t$ of the current observation:
\begin{equation}
  {}^{C_t}\!T_{E_k}
  = ({}^W\!T_{C_t})^{-1} {}^W\!T_{E_k},
\end{equation}
where $W$ denotes the recording frame and $E_k$ denotes the standardized wrist-centered EEF frame at step $k$.
We keep $C_t$ fixed throughout the action chunk, express translation in meters, and represent rotation using the first two columns of the rotation matrix~\citep{rot6d}.

\textbf{Cross-embodiment action adapter.}
To support cross-embodiment learning while preserving native control information, we introduce a cross-embodiment action adapter.
A shared encoder $f_s$ maps the 20-dimensional shared action representation $x_k$ to an action token $z_k$. When native control signals $q_k^e$ are available for embodiment $e$, an embodiment-specific encoder $f_e$ embeds these signals into the shared token space:
\begin{equation}
  z_k = f_s(x_k),\qquad
  z_k^e = z_k + f_e(q_k^e).
\end{equation}

Separate output heads predict shared and native actions from the action transformer. This design learns across embodiments through shared actions while preserving embodiment-specific control information, including arm joint targets, finger articulation, and mobile-base motion.

\paragraph{Modality-aligned RoPE.}
Video tokens use 3D RoPE over spatial coordinates $(x, y)$ and relative timestamps $t_v$ (in seconds; Section~\ref{sec:video_pretraining}), whereas action tokens---the current state at $t_a=0$ followed by future steps $t_a\in\{1,\dots,H\}$ sampled at control rate $r_a$ (corresponding to physical time $t_a/r_a$)---use 1D RoPE over discrete action-step coordinates $t_a$. Directly computing attention between 1D-rotated action queries and 3D-rotated video keys lacks a consistent geometric interpretation, since action tokens have no spatial coordinates and the two branches index time in different units. For video-to-action attention, we therefore keep 3D RoPE within the video branch and apply 1D RoPE to the unrotated current and future video keys after converting each video timestamp $t_v$ onto the action-step axis via $\tilde{t}_v = r_a t_v$ (\ReportFloatRef[Figure]{fig:architecture}):
\begin{equation}
  \begin{aligned}
    \text{Video branch:} \quad &
      \widetilde{Q}_v = R^{\mathrm{3D}}_{x,y,t_v} Q_v, \quad
      \widetilde{K}_v = R^{\mathrm{3D}}_{x,y,t_v} K_v, \\
    \text{Action branch:} \quad &
      \widetilde{Q}_a = R^{\mathrm{1D}}_{t_a} Q_a, \quad
      \widetilde{K}_a = R^{\mathrm{1D}}_{t_a} K_a, \quad
      \widetilde{K}_{v\to a} = R^{\mathrm{1D}}_{r_a t_v} K_v,
  \end{aligned}
\end{equation}
where $R^{\mathrm{3D}}$ and $R^{\mathrm{1D}}$ denote the 3D and 1D rotary operators (under a uniform latent video rate $r_v$ with frame index $n_v = r_v t_v$, the converted coordinate equivalently equals $\rho n_v$ with temporal rate ratio $\rho = r_a / r_v$). Action queries $\widetilde{Q}_a$ then attend jointly to $[\widetilde{K}_{v\to a};\, \widetilde{K}_a]$, aligning visual and action tokens along a shared timeline without introducing spatial-phase confusion.

\paragraph{Joint world-action modeling.}
We jointly model future visual observations and action trajectories under the task and observation context. The directed cross-branch attention described above allows action prediction to incorporate predictive visual features, while the joint learning objectives provide supervision from both visual dynamics and physical motion.

For modality $m\in\{v,a\}$, representing future video latents or action chunks, we independently sample Gaussian noise $\epsilon_m$ and noise level $\tau_m$. Given target $Y_m$, we construct the noisy sample
\[
  \widetilde{Y}_m = (1-\tau_m)Y_m+\tau_m\epsilon_m,
\]
with the corresponding velocity target $u_m=\epsilon_m-Y_m$.
The joint flow-matching objective~\citep{flowmatching} is

\begin{equation}
  \mathcal{L} =
  \sum_{m\in\{v,a\}} \lambda_m
  \mathbb{E}\!\left[
    w_m(\tau_m)\|\hat{u}_m-u_m\|_{M_m}^{2}
  \right],
\end{equation}

where $\lambda_m$ balances the objectives, $w_m$ weights the noise level, and $M_m$ masks missing targets, inactive control dimensions, and temporal padding.

This formulation accommodates training samples with heterogeneous supervision. Interaction videos provide visual prediction targets; estimated human motion provides shared task-space supervision where available; and robot demonstrations can additionally provide native controls. We jointly optimize the video and action branches using the available supervision, while keeping the understanding branch frozen.

%% file: figure/architecture.tex
\begin{figure}[htbp]
\centering
\includegraphics[width=\linewidth]{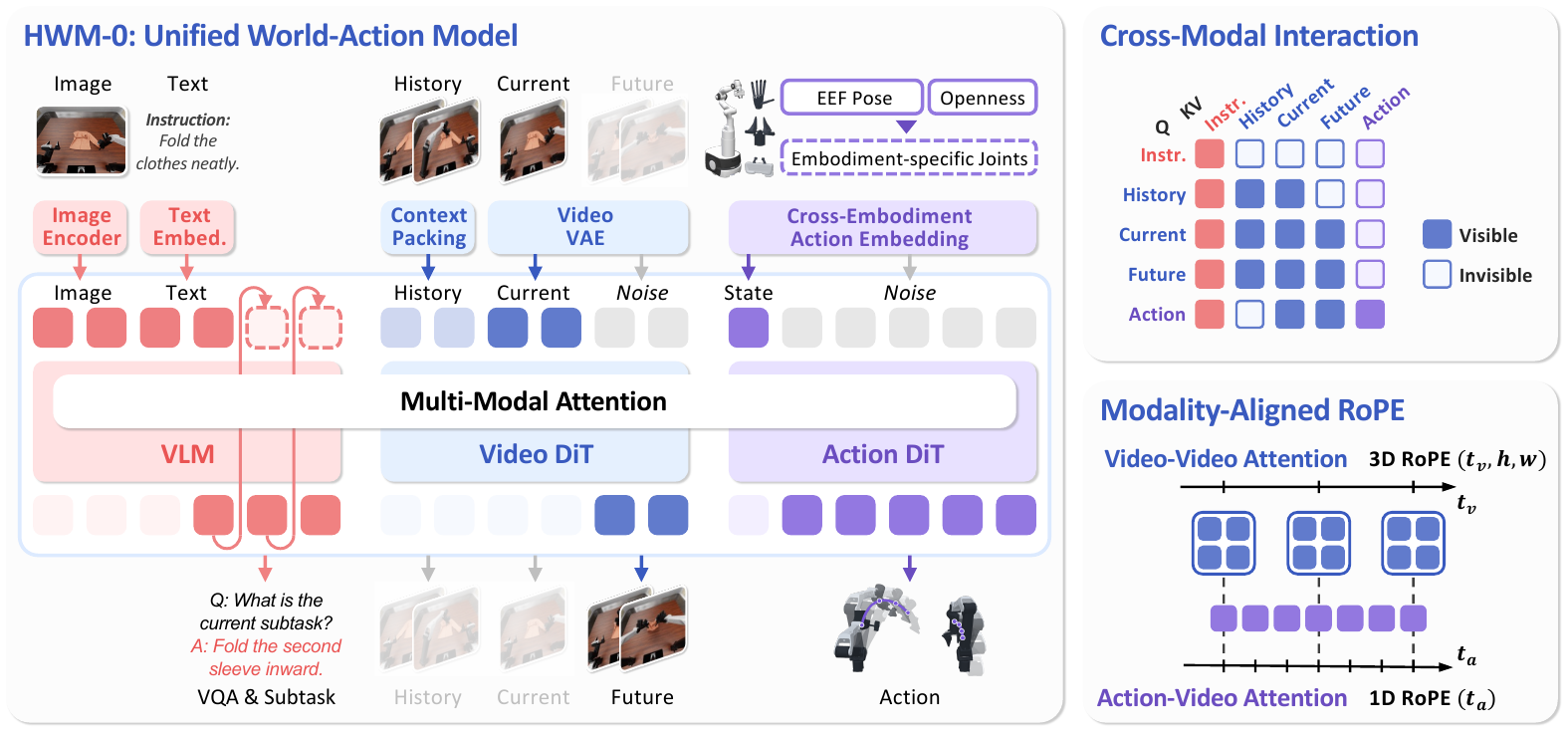}
\caption{\textbf{HWM-0 architecture.} HWM-0 integrates embodied understanding, world prediction, and action prediction within a unified multi-branch architecture. Task-grounded semantic representations condition both the video and action branches, while asymmetric world-action attention allows the action branch to leverage predictive visual features. The right-hand panels illustrate cross-modal attention patterns and modality-aligned RoPE, which aligns video and action tokens along a shared temporal axis.}
\label{fig:architecture}
\end{figure}

%% file: sections/data_training.tex
\section{Data, Training, and Adaptation}
\label{sec:training}

\subsection{Data Composition}

HWM-0 learns from a large-scale corpus of physical interaction data, comprising egocentric human videos, real-robot demonstrations, and simulated interactions.
The corpus spans approximately 108.2K hours across 5.68 million episodes (\ReportFloatRef[Table]{tab:data}).

\HWMLeadIn{Interaction Data.}
Real-robot demonstrations and simulated interactions provide observations paired with robot states and actions.
Egocentric human videos account for the majority of the corpus (98.9K hours, approximately 91\%).
We prioritize diversity across tasks and environments when constructing the egocentric dataset, strictly limiting the amount of data for each task to 20 hours.
This encourages broad coverage of manipulation behaviors and physical interactions rather than repeated exposure to a small set of tasks.
Where reliable hand tracks are available, we represent human hand motion in the same task space as robot end-effector motion
(Section~\ref{sec:cross_embodiment}).

\HWMLeadIn{Semantic Supervision.}
The corpus contains approximately 120 million vision-language question-answer pairs and 26.8 million annotated subtasks.
These annotations provide supervision for object and scene recognition, spatial localization, subtask prediction, and process prediction.
Subtask descriptions also provide language conditioning for video and action prediction. \ReportFloatRef[Table]{tab:data} counts each episode
once, even when it provides multiple types of
supervision.

\input{table/data}

\subsection{Data Processing and Annotation}
\label{sec:data_processing_annotation}

To support unified learning from heterogeneous world experience, we extract manipulation clips from egocentric human videos and real-robot demonstrations, validate available motion trajectories, and derive time-aligned vision-language supervision. \ReportFloatRef[Figure]{fig:data_processing} illustrates the semantic annotation and validation pipeline.

\input{figure/data_processing}

\subsubsection{Physical Data Processing}
\label{sec:data_intake_qc}

\paragraph{Interaction Screening and Segmentation.}
We synchronize available sensor streams and use motion and hand visibility to extract manipulation intervals from long egocentric videos, excluding idle or low-visibility segments. We reject robot clips with corrupted streams, static trajectories, or failed executions.

\paragraph{Action Trajectory Processing.}
For wearable recordings with 3D hand tracking and camera calibration, we assess spatial consistency by comparing projected hand joints with 2D hand detections. We also check wrist and head trajectories for temporal discontinuities. Where available, validated human motion estimates provide shared task-space supervision for world-action training (Section~\ref{sec:cross_embodiment}).

\subsubsection{Embodied Vision-Language Annotation}
\label{sec:embodied_language_annotation}

\paragraph{Spatiotemporal and Multi-View Inputs.}
We present sampled frames in chronological grids to a vision-language model (VLM), together with the task context and atomic action definitions. Each frame retains its source index and timestamp, enabling temporal alignment with the source video. For robot data with gripper states and wrist cameras, gripper-opening signals guide denser sampling around grasp or release events, and wrist views provide closer visual evidence of contact. However, gripper signals alone are not used to confirm contact.

\paragraph{Hierarchical Semantic Annotation.}
The VLM generates episode-level scene descriptions and an object catalog, maintaining consistent object identities across views and subtasks. It partitions each episode into contiguous, non-overlapping subtasks based on changes in the main operation or transitions to idle states. For example, picking up an ashtray and transferring it toward a bin constitute distinct subtasks despite a continuous grasp (\ReportFloatRef[Figure]{fig:data_processing}). Each subtask records an action instruction, the participating objects and hand roles, and observed object state changes.

\paragraph{Keyframe-Level Visual Grounding.}
\label{sec:keyframe_annotation}
We select up to two keyframes per subtask. The first shows a stable grasp, and an optional second captures a subsequent change in object pose or state before release. Subtasks without a clear grasp retain their temporal annotations without keyframes. For each keyframe, we retrieve the native-resolution image, describe visible hand--object interactions, and ground objects in the primary view using points and bounding boxes.

\paragraph{Training Supervision Construction.}
The resulting annotations supervise the embodied vision-language tasks defined in Section~\ref{sec:embodied_understanding}. Episode and keyframe descriptions support object and scene recognition. Frame-aligned subtask instructions and segment-level descriptions provide targets for subtask and process prediction, respectively. Finally, keyframe object annotations supervise spatial localization.

\subsubsection{Quality Assurance}
\label{sec:annotation_qa}

\paragraph{Structural Validation.}
We check every candidate annotation for temporal coverage, non-overlapping intervals, valid timestamps, and consistency with the object catalog and controlled vocabularies. Candidates that violate these constraints are retried or excluded.

\paragraph{Semantic Verification.}
A separate VLM audits a stratified subset across embodiments, tasks, and languages. It checks action labels, object assignments, spatial relations, and missed operations against the visual evidence. We fix or re-annotate samples with confirmed errors, and refine the annotation prompts when errors recur. Finally, we export structured JSON files linking source video IDs and timestamps to episode descriptions, subtask annotations, and keyframe labels for downstream training.

\subsection{Training Recipe}

HWM-0 is trained in three stages. Stage~1 adapts a VLM to embodied tasks. Stage~2 pretrains a video branch on interaction videos. Stage~3 initializes the video branch from the Stage~2 video checkpoint and trains it jointly with the action branch. Both branches are conditioned on semantic representations from the adapted VLM.

\paragraph{Stage 1. Embodied vision-language SFT.}
The understanding branch builds upon Qwen3.5~\citep{qwen35}, initialized with the embodied-pretrained weights of RynnBrain~1.1~\citep{rynnbrain11}. It is then fine-tuned on vision-language examples from four sources: general scene data, egocentric human videos, real-robot demonstrations, and simulated interactions. Each example pairs a visual observation and a task-specific prompt with an annotated response. The tasks cover object and scene recognition, spatial localization, subtask prediction, and process prediction. We train the model to generate the annotated response using token-level cross-entropy loss (Section~\ref{sec:embodied_understanding}). The hidden states of this fine-tuned VLM condition the video branch during Stage~2 video pretraining and both the video and action branches in Stage~3.

\paragraph{Stage 2. Embodied video pretraining.}
The video branch is pretrained on approximately 100,000 hours of physical-interaction videos. The data comes from three sources: egocentric human videos, real-robot demonstrations, and simulated interactions. For each clip, the model takes the visual context and available text annotations as input. Future frames serve as visual targets, and the video branch predicts the flow velocity of noisy future video latents. The flow-matching loss (Eq.~2) is computed only at valid future positions. The resulting checkpoint initializes the video branch in Stage~3. Joint training therefore starts from a model that already predicts how a scene evolves under an instruction.

\paragraph{Stage 3. Unified world-action mid-training.}
In Stage~3, we use semantic representations from the Stage~1 VLM to condition both the video and action branches. We jointly optimize these two branches using the masked flow-matching objective in Section~\ref{sec:cross_embodiment}. The training mixture includes egocentric human videos, real-robot demonstrations, and simulated interactions, along with training splits from selected robot benchmarks. Future frames provide visual targets. Validated human motion estimates and robot trajectories provide shared action targets. Masks exclude missing targets, inactive control dimensions, and temporal padding. \ReportFloatRef[Table]{tab:data} reports unique dataset sizes rather than sampling weights or multi-epoch token counts. Appendix~\ref{sec:appendix_midtraining} gives the training schedule and describes how we align video, action, and text within each window.

\subsection{Downstream Adaptation and Composition}
\label{sec:downstream_adaptation}

Unified world-action mid-training equips HWM-0 with general manipulation capabilities in a shared task space. To support robots whose control requirements go beyond end-effector motion, such as dexterous hands and mobile manipulators, we adapt HWM-0 to their native control spaces. For complex, long-horizon tasks that require reasoning and planning beyond physical execution, we use HWM-0 as a generalist manipulation policy and compose its learned skills through VLM-based planning.

\paragraph {Cross-Embodiment adaptation.}
We fine-tune HWM-0 from the Stage~3 mid-training checkpoint on target-domain
robot demonstrations to improve downstream execution. For robots
that can be controlled through EEF poses and gripper openings,
we retain the shared action representation used during mid-training.
For robots that require embodiment-specific control signals, such as arm
joint targets, finger articulation, or mobile-base motion, we use
embodiment-specific input projections and output heads
(Section~\ref{sec:cross_embodiment}).
During fine-tuning, we retain shared action supervision alongside
native action supervision where applicable, allowing the model
to build on shared motion knowledge while learning
embodiment-specific controls.
Detailed control interfaces and post-training configurations
are provided in Appendix~\ref{sec:protocol}.

\paragraph{Task composition.}
HWM-0 can directly execute a given task or subtask instruction without explicit subtask planning. For tasks that require selecting and coordinating multiple subtasks, a high-level goal alone may not sufficiently specify the interaction to perform at the current stage. HWM-0's instruction-following capabilities provide a natural-language interface through which a planner can guide physical execution (Section~\ref{sec:unified_instruction}). We explore two approaches to integrating planning with execution.

\begin{figure}[th]
\centering
\includegraphics[width=.8\linewidth]{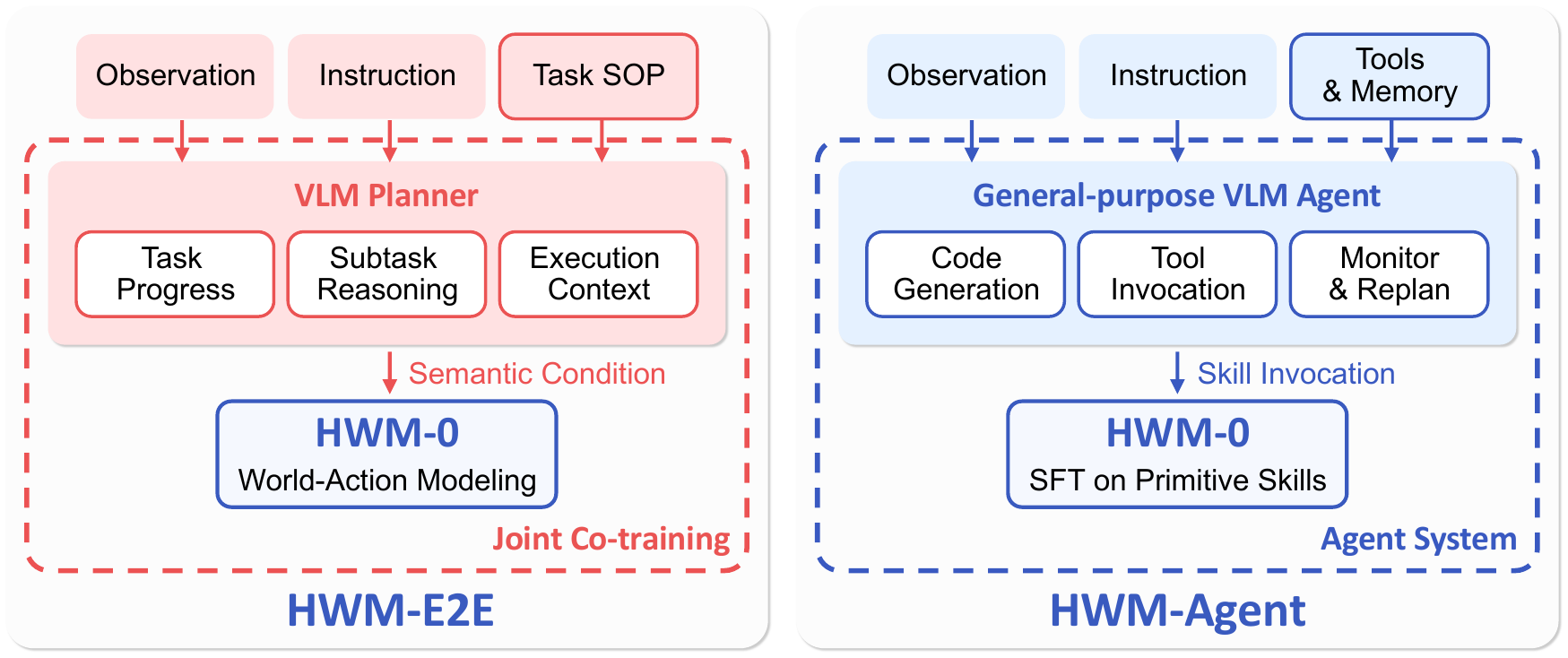}
\caption{\textbf{Task composition with HWM-0.} HWM-E2E (left) integrates a jointly trained internal VLM planner that selects subtasks given a task procedure and conditions world and action prediction on subtask instructions and the VLM's semantic representations.
HWM-Agent (right) composes HWM-0 with an external agent for task reasoning, subtask planning, execution monitoring, and replanning.}
\label{fig:long_horizon_adaptation}
\end{figure}

In \emph{HWM-E2E} (\ReportFloatRef[Figure]{fig:long_horizon_adaptation}, left), we jointly train the embodied VLM from Stage~1 as an internal VLM planner with HWM-0.
Given a task procedure and the current observation, the planner identifies the subtask to execute.
Both the subtask instruction and the VLM's semantic representations condition world and action prediction, integrating task progress understanding with physical execution.

In \emph{HWM-Agent} (right), we compose HWM-0 with an external agent to address tasks that require more flexible reasoning and planning.
The agent decomposes the task goal into natural-language subtask instructions, monitors execution through visual feedback, and revises its plan when necessary.
This approach extends HWM-0's task-level capabilities without requiring task-specific updates to the underlying policy, at the cost of additional inference
(Section~\ref{sec:agent_guided}).

%% file: table/data.tex
\begin{table}[t]
\centering
\ReportTableStandard
\caption{\textbf{Physical interaction data and derived annotations for HWM-0.}
The corpus supports vision-language fine-tuning, video pretraining, and joint video-action training.}
\label{tab:data}
\begin{tabular*}{\linewidth}{@{\extracolsep{\fill}}l*{5}{r}@{}}
\toprule
& \multicolumn{3}{c}{\TableHead{Interaction Data}}
& \multicolumn{2}{c@{}}{\TableHead{Semantic Supervision}} \\
\cmidrule(lr){2-4}\cmidrule(l){5-6}
\multicolumn{1}{@{}l}{\TableHead{Data Source}}
& \multicolumn{1}{r}{\TableHead{Hours}}
& \multicolumn{1}{r}{\TableHead{Episodes (k)}}
& \multicolumn{1}{r}{\TableHead{Tasks}}
& \multicolumn{1}{r}{\TableHead{QA Records (M)}}
& \multicolumn{1}{r@{}}{\TableHead{Subtask Spans (M)}} \\
\midrule
Human      & 98,904.64 & 4,732.9 & 15,034 & 69.69 & 24.98 \\
Real Robot &  7,029.42 &   578.3 &    614 & 34.68 &  1.46 \\
Simulation &  2,221.34 &   371.9 &    658 & 15.45 &  0.40 \\
\midrule
\textbf{Total}
& \textbf{108,155.40}
& \textbf{5,683.1}
& \textbf{16,306}
& \textbf{119.83}
& \textbf{26.84} \\
\bottomrule
\end{tabular*}
\end{table}

%% file: figure/data_processing.tex
\begin{figure}[!htbp]
\centering
\includegraphics[width=\linewidth]{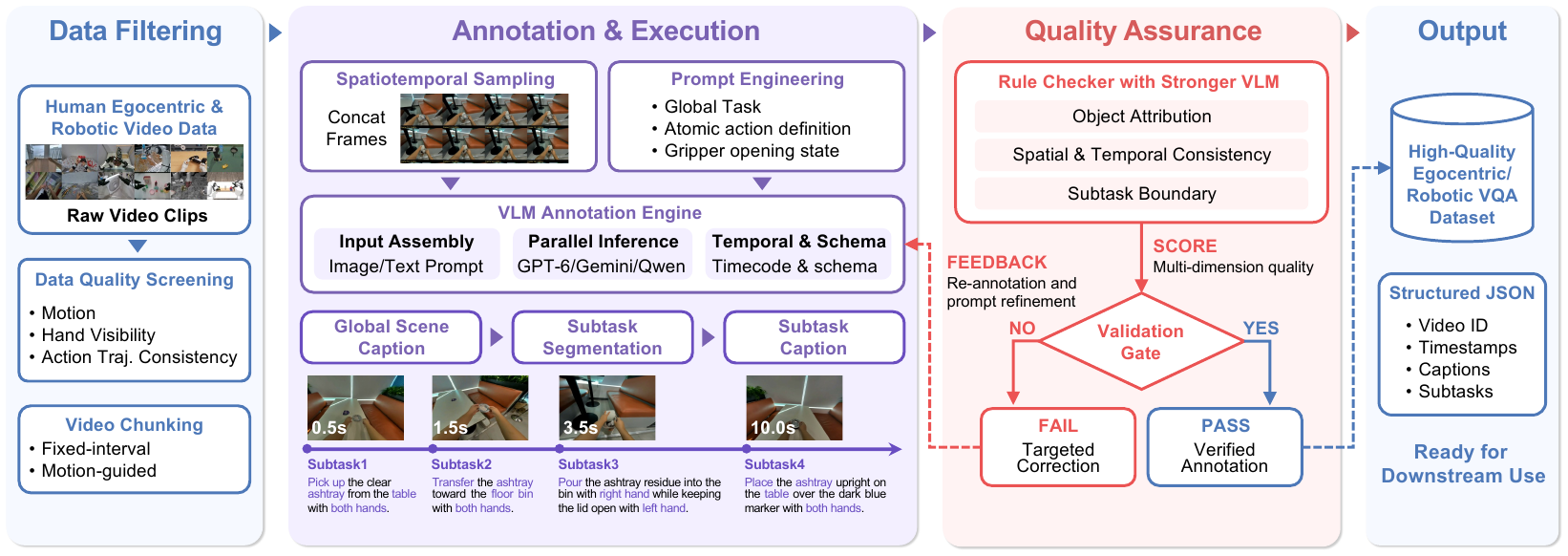}
\caption{\textbf{Structured vision-language annotation from manipulation videos.} Sampled frames from an egocentric episode are used to generate scene descriptions and temporally aligned subtask annotations. Every candidate annotation undergoes structural validation, and a separate VLM audits a stratified subset for semantic errors. Confirmed errors guide correction or re-annotation, and recurring errors inform prompt refinement. For downstream training, JSON exports link annotations to source video IDs and timestamps.}
\label{fig:data_processing}
\label{fig:data_annotation}
\end{figure}

%% file: sections/evaluation.tex
\section{Evaluation}
\label{sec:capabilities}
We evaluate HWM-0 along four dimensions: generalist robot capabilities, learning from world experience, instruction following, and real-world execution. Together, these evaluations examine whether unified world modeling enables scalable generalist robot learning.

\input{sections/robot_capabilities}

\input{sections/scaling}

\input{sections/instruction_following}

\input{sections/real_robot}

%% file: sections/robot_capabilities.tex
\subsection{Robot Capabilities}
\label{sec:benchmarks}

We evaluate the breadth of HWM-0's robot capabilities through a suite of benchmarks spanning four complementary dimensions. \ReportFloatRef[Figure]{fig:generalist} summarizes aggregate success rates across eight simulation benchmarks covering general manipulation, generalization across environments, robustness under perturbations, and dexterous manipulation (Sections~\ref{sec:general_manipulation}--\ref{sec:dexterous_manipulation}).

\input{figure/generalist_performance}

\subsubsection{General Manipulation Performance}
\label{sec:general_manipulation}
We evaluate whether HWM-0 can execute a broad range of manipulation tasks that demand precise control, memory, and sustained interaction. We use RoboDojo for a capability-level assessment and Mind2Act World to examine reasoning, physical execution, and their composition.

\paragraph{RoboDojo.}
RoboDojo groups 42 manipulation tasks into five categories: Generalization, Precision, Long-horizon, Memory, and Open~\citep{robodojopaper,dojo}.
Averaged over three seeds, HWM-0 achieves the highest overall progress score (48.20 PS) and terminal success rate (40.89\% SR) in \ReportFloatRef[Table]{tab:robodojo}, leading both metrics in Long-horizon, Memory, and Open.
The largest advantage in success rate is observed on Memory tasks, where HWM-0 achieves 66.78\%, 9.89 percentage points above the next-best policy.
On Generalization and Precision, however, HWM-0 still trails the leading policies.

\paragraph{Mind2Act World.}
Mind2Act World organizes 30 manipulation tasks into three views: Mind tests reasoning from past observations, Act tests precise and timely physical execution, and Mind2Act tests their composition within a task~\citep{mind2actworld}. This separation helps assess whether a policy can combine cognitive and motor capabilities as well as perform each in isolation. Across the Clean and Random settings, HWM-0 achieves an overall score of 17.92 and SR of 17.26\%, compared with 8.68 and 8.67\% for the strongest reference policy, InternW0-$\Delta$ (\ReportFloatRef[Table]{tab:mind2act}). HWM-0 leads both score and SR in all three views, with SRs of 12.93\%, 29.10\%, and 9.73\% on Mind, Act, and Mind2Act, respectively. Gains span all three groups, though the low Mind2Act SR leaves substantial room to improve combined reasoning and physical execution.

\input{table/manipulation_generalization}

\subsubsection{Generalization across Environments and Tasks}
\label{sec:environment_generalization}

We evaluate how well HWM-0 transfers its manipulation skills across environments and tasks. We use RoboLab-120 to assess performance across diverse objects and scene layouts, and RoboCasa365 to test how HWM-0 combines skills into new routines in familiar kitchen scenes.

\paragraph{RoboLab-120.}
RoboLab-120 evaluates language-conditioned manipulation across 120 simulated tasks that require policies to identify target objects, resolve relationships among them, and execute the specified actions~\citep{robolabpaper,robolab}. We use the same DROID-post-trained checkpoint as in the InstructMove policy comparison and real-world DROID evaluation (Sections~\ref{sec:unified_instruction} and~\ref{sec:droid_real}). Under the default instructions, HWM-0 achieves 52.0\% overall SR and a completion score of 66.7, the highest reported values for both metrics in \ReportFloatRef[Table]{tab:robolab}. Its largest margin is on simple tasks, which account for 64 of the 120 tasks: HWM-0 achieves 59.2\% SR, compared with 51.6\% for the next-best policy, BiMind v0.5. HWM-0 also leads on complex tasks with 42.9\% SR, ahead of Praxis-1~\citep{praxis1} at 40.0\%. On moderate tasks, however, HWM-0 achieves 44.1\% SR, below the 52.6\% reported by BiMind v0.5.

\paragraph{RoboCasa365.}
RoboCasa365 evaluates 18 seen atomic tasks, 16 seen composite tasks, and 16 unseen composite tasks in its pretraining kitchens~\citep{robocasa365,casa}. Across all 50 tasks, HWM-0 achieves the highest overall SR in \ReportFloatRef[Table]{tab:robocasa365}: 64.1\%, compared with 62.1\% for Motubrain 2.0. Its largest lead is on unseen composite tasks, where it reaches 45.1\% SR, 2.2 percentage points above the next-best policy, minionx (42.9\%). Task understanding offers a plausible explanation for this advantage. In HWM-0, the understanding branch learns to identify the target object and the current subtask from the instruction and the observed scene (Section~\ref{sec:embodied_understanding}). The action branch attends to these features when predicting the next movement, which may help it apply the appropriate skill at each stage of a new routine.

\input{table/robustness}

\subsubsection{Robustness under Perturbations}
\label{sec:robustness}

We evaluate whether HWM-0 maintains reliable task execution when visual observations, object configurations, and task instructions vary. We use RoboTwin 2.0, LIBERO-Plus, and LIBERO-Pro to examine robustness across randomized scenes and controlled perturbations.

\paragraph{RoboTwin 2.0.}
RoboTwin 2.0 evaluates the same 50 bimanual manipulation tasks under clean and randomized scene conditions~\citep{robotwin2,twin}. The randomized split varies lighting, backgrounds, tabletop clutter, and camera viewpoints while preserving the task goals. We evaluate a single checkpoint trained on clean demonstrations on both splits to assess robustness to these changes. On the clean split, HWM-0 achieves 93.08\% SR, ranking third behind CloudRobo-WM (95.28\%) and Noe-0-Preview (94.30\%). On the randomized split, HWM-0 ranks first at 89.62\% SR, exceeding the next-best policy, Noe-0-Preview, by 2.18 percentage points. Averaged across the two splits, HWM-0 achieves 91.35\% SR, the highest mean in \ReportFloatRef[Table]{tab:robotwin}, followed by Noe-0-Preview at 90.87\%.

\paragraph{LIBERO-Plus.}
The benchmark tests robustness by varying the camera viewpoint, initial robot pose, instruction wording, lighting, background texture, sensor noise, and object layout~\citep{liberoplus}. Using the same Stage~3 mid-training checkpoint as in Section~\ref{sec:one_model_oob}, without benchmark-specific post-training, HWM-0 achieves an out-of-the-box mean success rate of 94.5\% with equal weighting of the seven categories, ranking second to Motubrain 2.0 (95.4\%) in \ReportFloatRef[Table]{tab:libero_plus}. HWM-0 leads when the initial robot pose changes (97.2\%) and when the object layout changes (91.3\%); Motubrain 2.0 ranks second in both settings, at 94.2\% and 90.2\%, respectively~\citep{motubrainplus}. These perturbations preserve the task goal but change where the robot starts or which objects it encounters. In HWM-0, the understanding branch learns to locate the instructed target in the observed scene (Section~\ref{sec:embodied_understanding}). Access to these spatial features may help the action branch adjust the movement to reach the intended object from a different starting pose or in a different layout.

\input{table/bench2dex}
\input{table/dexjoco}

\paragraph{LIBERO-Pro.}
LIBERO-Pro probes whether policies trained on LIBERO~\citep{libero} adapt to changes in object appearance, initial object positions, instruction wording, and task goals~\citep{liberopro}. Using the same Stage~3 mid-training checkpoint as in Section~\ref{sec:one_model_oob}, without benchmark-specific post-training, HWM-0 achieves an out-of-the-box mean SR of 66.56\% across the Object, Position, Semantic, and Task settings (\ReportFloatRef[Table]{tab:libero_pro}), 2.58 percentage points above the strongest compared policy, Continuous Reasoning (63.98\%).

\subsubsection{Dexterous Manipulation Performance}
\label{sec:dexterous_manipulation}

\input{table/handson}

We evaluate whether HWM-0 can perform manipulation that requires precise finger control, coordinated hand movements, and sustained contact with objects. We use Bench2Dex, DexJoCo, and HandsOn to assess dexterous skills across single-arm and bimanual tasks.

\paragraph{Bench2Dex.}
Bench2Dex evaluates bimanual dexterous manipulation across 26 task--embodiment settings and four scene-variation channels~\citep{bench2dex}. Equivariance perturbations change task geometry, while invariance perturbations change visual context, allowing the benchmark to assess both geometric adaptation and robustness to visual variation. We compare vision-only, multi-task policies in \ReportFloatRef[Table]{tab:bench2dex}. HWM-0 achieves the highest overall SR and composite score among the compared policies, at 57.4\% and 67.16, respectively, with a success-conditioned efficiency of 1.021. Its SR exceeds WorldScape Policy 2.5-Preview by 5.6 percentage points. HWM-0 also leads the Equi., Inv., and Full channels, reaching 55.5\% SR under combined perturbations compared with the next-best 50.5\%. Its latched stage completion rate of 69.1\% trails WorldScape's 74.0\%, leaving room to improve intermediate progress despite the higher final SR.

\paragraph{DexJoCo.}
DexJoCo evaluates functional dexterous manipulation through eleven tasks covering tool use, articulated-object interaction, and bimanual coordination~\citep{dexjoco}. Six tasks use a single arm and five require both hands, testing whether a policy can coordinate finger motions with arm movements to complete everyday objectives. Under randomized object placement, HWM-0 achieves 78.1\% mean SR across all eleven tasks and 77.5\% on the ten-task subset excluding iPad (\ReportFloatRef[Table]{tab:dexjoco}). On the ten-task comparison, it exceeds PointWAM~\citep{pointwam} by 8.5 percentage points. Across all compared policies, HWM-0 leads on six of the eleven tasks. Its largest margins are on iPad and Hanoi, reaching 84.0\% and 69.3\% SR compared with the next-best values of 48.0\% and 50.0\%. These gains span single-arm tool use and bimanual coordination.

\paragraph{HandsOn.}
HandsOn evaluates dexterous manipulation across primitive, functional, and contact-rich interactions~\citep{handson}. These categories cover object transport and reorientation, purposeful use of tools and mechanisms, and tasks requiring precise or sustained contact. In \ReportFloatRef[Table]{tab:handson}, HWM-0 achieves 43.0\% full-horizon SR, exceeding OpenWAM by 13.9 percentage points. It leads all three interaction categories with 63.4\%, 33.2\%, and 31.5\% SR, respectively, showing gains across both basic manipulation and more demanding object interactions. Within the expert 75th-percentile duration, HWM-0 achieves 27.2\% SR, compared with 14.6\% for the strongest reference policy at this time limit, $\pi_{0.5}$~\citep{pi05}.

Across these benchmarks, HWM-0 demonstrates broad manipulation capabilities, including adaptation to spatial changes, robustness to environmental perturbations, and dexterous control.

%% file: figure/generalist_performance.tex
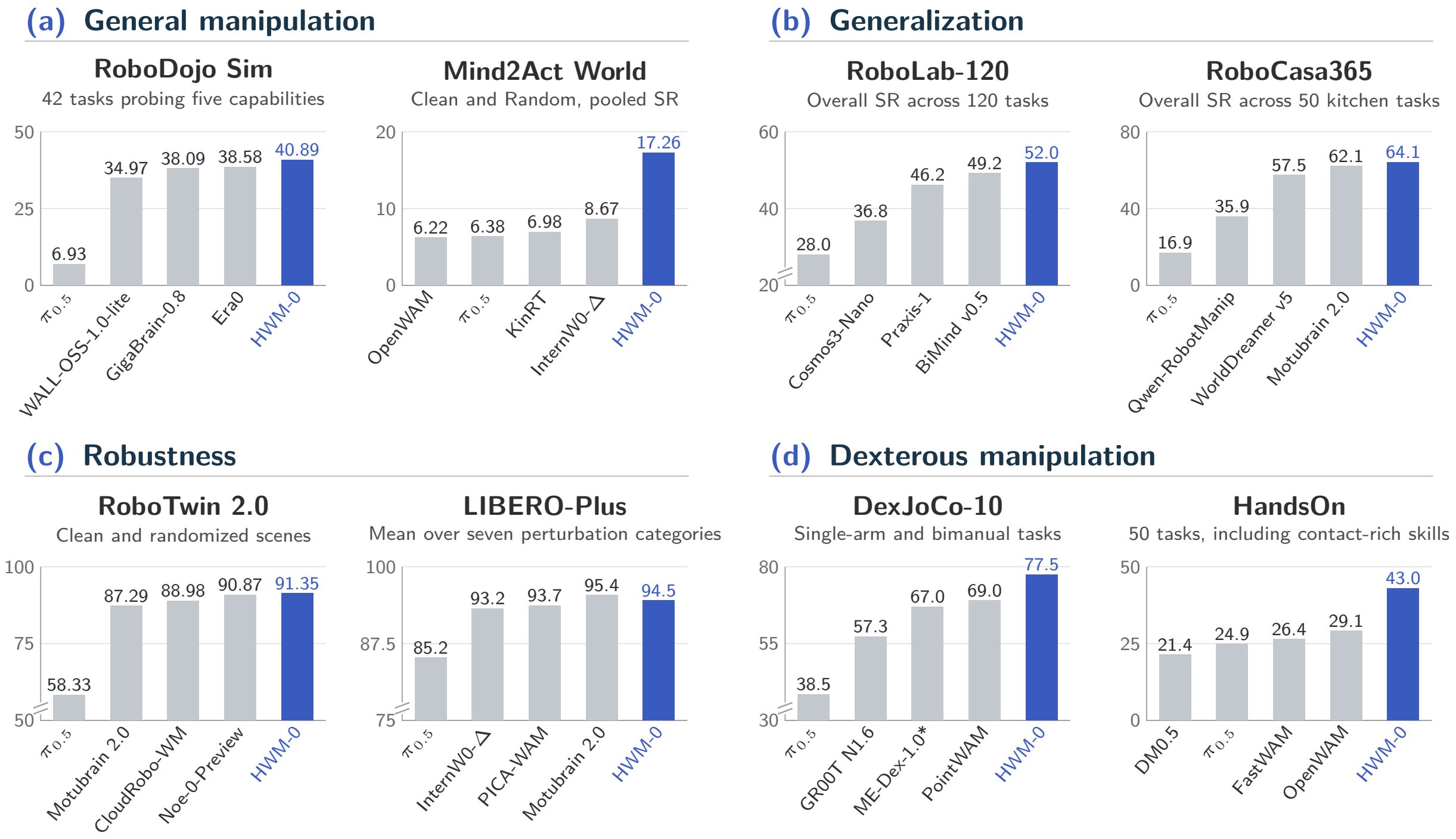
\begin{figure}[t]
\centering
\begingroup
\colorlet{hwmPerfBaseline}{hwmBaseline}
\colorlet{hwmPerfAccent}{hwmblue}
\colorlet{hwmPerfGrid}{black!12}
\colorlet{hwmPerfAxis}{black!38}
\colorlet{hwmPerfText}{black!82}
\newcommand{\HWMPerfPanel}[6][1]{%
  \node[font=\sffamily\bfseries\fontsize{8.5}{10}\selectfont,
        text=hwmPerfText] at (3.81,4.34) {#2};
  \node[font=\sffamily\fontsize{6.2}{7.2}\selectfont,text=black!70,inner sep=0pt]
        at (3.81,3.74) {\hwmPanelFocus};
  \foreach \tick in {#5}{%
    \pgfmathsetmacro{\ty}{3.10*(\tick-#3)/(#4-#3)}
    \draw[hwmPerfGrid,line width=.3pt] (.88,\ty)--(6.74,\ty);
    \node[anchor=east,inner sep=1pt,font=\sffamily\fontsize{6}{7}\selectfont,
          text=black!58] at (.83,\ty) {\tick};
  }
  \draw[hwmPerfAxis,line width=.35pt] (.88,3.10)--(.88,0)--(6.74,0);
  \ifdim #3pt>0pt\relax
    \draw[white,line width=1.8pt] (.73,.13)--(1.03,.24)
                                     (.73,.25)--(1.03,.36);
    \draw[hwmPerfAxis,line width=.45pt] (.73,.13)--(1.03,.24)
                                        (.73,.25)--(1.03,.36);
  \fi
  \foreach \model/\score [count=\idx from 0] in {#6}{%
    \pgfmathsetmacro{\cx}{1.465+1.172*\idx}
    \ifdefstring{\model}{HWM-0}
      {\colorlet{barfill}{hwmPerfAccent}\colorlet{labelink}{hwmPerfAccent}}
      {\colorlet{barfill}{hwmPerfBaseline}\colorlet{labelink}{hwmPerfText}}%
    \node[anchor=east,rotate=50,inner sep=0pt,outer sep=0pt,
          font=\sffamily\fontsize{5.9}{6.5}\selectfont,text=labelink]
          at (\cx,-.16) {\model};
    \ifdim\score pt<0pt\relax
      \node[anchor=south,inner sep=1pt,font=\sffamily\fontsize{6}{7}\selectfont,text=black!65]
          at (\cx,.1) {n/r};
    \else
      \pgfmathsetmacro{\by}{3.10*(\score-#3)/(#4-#3)}
      \fill[barfill] ({\cx-.33},0) rectangle ({\cx+.33},\by);
      \node[anchor=south,inner sep=1pt,font=\sffamily\fontsize{5.8}{7}\selectfont,
            text=labelink] at (\cx,\by)
              {\pgfmathprintnumber[fixed,fixed zerofill,precision=#1,assume math mode]{\score}};
    \fi
  }
}

\newcommand{\HWMPerfGroup}[2]{%
  \node[anchor=west,inner sep=0pt,font=\sffamily\bfseries\fontsize{9.5}{11}\selectfont,
        text=hwmink] at (.55,5.30) {\textcolor{hwmPerfAccent}{#1}\hspace{.55em}#2};
  \draw[hwmPerfAxis!65,line width=.4pt] (.55,4.93)--(14.20,4.93);
}
\begin{adjustbox}{max width=\linewidth}
\begin{tikzpicture}[x=.54cm,y=.55cm]
  \begin{scope}[shift={(0,0)}]
    \HWMPerfGroup{(a)}{General manipulation}
    \begin{scope}[shift={(0.0,0)}]
      \def\hwmPanelFocus{42 tasks probing five capabilities}
      \HWMPerfPanel[2]{RoboDojo Sim}{0}{50}{0,25,50}
        {{$\pi_{0.5}$}/6.93,
         {WALL-OSS-1.0-lite}/34.97,
         {GigaBrain-0.8}/38.09,
         {Era0}/38.58,
         {HWM-0}/40.89}
    \end{scope}
    \begin{scope}[shift={(7.43,0)}]
      \def\hwmPanelFocus{Clean and Random, pooled SR}
      \HWMPerfPanel[2]{Mind2Act World}{0}{20}{0,10,20}
        {{OpenWAM}/6.22,
         {$\pi_{0.5}$}/6.38,
         {KinRT}/6.98,
         {InternW0-$\Delta$}/8.67,
         {HWM-0}/17.26}
    \end{scope}
  \end{scope}
  \begin{scope}[shift={(15.3,0)}]
    \HWMPerfGroup{(b)}{Generalization}
    \begin{scope}[shift={(0.0,0)}]
      \def\hwmPanelFocus{Overall SR across 120 tasks}
      \HWMPerfPanel{RoboLab-120}{20}{60}{20,40,60}
        {{$\pi_{0.5}$}/28.00,
         {Cosmos3-Nano}/36.80,
         {Praxis-1}/46.20,
         {BiMind v0.5}/49.20,
         {HWM-0}/52.0}
    \end{scope}
    \begin{scope}[shift={(7.43,0)}]
      \def\hwmPanelFocus{Overall SR across 50 kitchen tasks}
      \HWMPerfPanel{RoboCasa365}{0}{80}{0,40,80}
        {{$\pi_{0.5}$}/16.90,
         {Qwen-RobotManip}/35.90,
         {WorldDreamer v5}/57.50,
         {Motubrain 2.0}/62.10,
         {HWM-0}/64.10}
    \end{scope}
  \end{scope}
  \begin{scope}[shift={(0,-8.78)}]
    \HWMPerfGroup{(c)}{Robustness}
    \begin{scope}[shift={(0.0,0)}]
      \def\hwmPanelFocus{Clean and randomized scenes}
      \HWMPerfPanel[2]{RoboTwin 2.0}{50}{100}{50,75,100}
        {{$\pi_{0.5}$}/58.33,
         {Motubrain 2.0}/87.29,
         {CloudRobo-WM}/88.98,
         {Noe-0-Preview}/90.87,
         {HWM-0}/91.35}
    \end{scope}
    \begin{scope}[shift={(7.43,0)}]
      \def\hwmPanelFocus{Mean over seven perturbation categories}
      \HWMPerfPanel{LIBERO-Plus}{75}{100}{75,87.5,100}
        {{$\pi_{0.5}$}/85.2,
         {InternW0-$\Delta$}/93.2,
         {PICA-WAM}/93.7,
         {Motubrain 2.0}/95.4,
         {HWM-0}/94.5}
    \end{scope}
  \end{scope}
  \begin{scope}[shift={(15.3,-8.78)}]
    \HWMPerfGroup{(d)}{Dexterous manipulation}
    \begin{scope}[shift={(0.0,0)}]
      \def\hwmPanelFocus{Single-arm and bimanual tasks}
      \HWMPerfPanel{DexJoCo-10}{30}{80}{30,55,80}
        {{$\pi_{0.5}$}/38.5,
         {GR00T N1.6}/57.3,
         {ME-Dex-1.0*}/67.00,
         {PointWAM}/69.00,
         {HWM-0}/77.50}
    \end{scope}
    \begin{scope}[shift={(7.43,0)}]
      \def\hwmPanelFocus{50 tasks, including contact-rich skills}
      \HWMPerfPanel{HandsOn}{0}{50}{0,25,50}
        {{DM0.5}/21.4,
         {$\pi_{0.5}$}/24.90,
         {FastWAM}/26.40,
         {OpenWAM}/29.10,
         {HWM-0}/43.00}
    \end{scope}
  \end{scope}
\end{tikzpicture}
\end{adjustbox}
\endgroup
\caption{\textbf{Robot manipulation across eight simulation benchmarks.}
Bars show aggregate success rate (SR, \%); each panel has its own scale. LIBERO-Plus uses the mean over seven perturbation categories, and Mind2Act pools Clean and Random trials.
Sections~\ref{sec:general_manipulation}--\ref{sec:dexterous_manipulation} describe the benchmarks and metrics.}
\label{fig:generalist}
\end{figure}

%% file: table/manipulation_generalization.tex
\begingroup
\captionsetup{hypcap=false}
\begin{table}[p]
\ReportTableCompact
\vbox to \textheight{%
    \vfil
    \input{table/robodojo}\par
    \vfil
    \input{table/mind2act}\par
    \vfil
    \input{table/generalization_pair}\par
    \vfil
}
\end{table}
\endgroup

%% file: table/robodojo.tex
\captionof{table}{\textbf{RoboDojo.} Policy-track progress score (PS) and terminal success rate (SR, \%).
The overall average weights the five categories equally. HWM-0 uses HWM-E2E (Section~\ref{sec:robodojo_e2e}).
}
\label{tab:robodojo}
\begin{tabularx}{\linewidth}{Y*{12}{G{.05\ReportTableWidth}}}
\toprule
\rowcolor{hwmTableHead} & \multicolumn{2}{c}{\TableHead{Generalization}} & \multicolumn{2}{c}{\TableHead{Precision}} & \multicolumn{2}{c}{\TableHead{Long-horizon}} & \multicolumn{2}{c}{\TableHead{Memory}} & \multicolumn{2}{c}{\TableHead{Open}} & \multicolumn{2}{c}{\TableHead{Average}} \\
\cmidrule(lr){2-3}\cmidrule(lr){4-5}\cmidrule(lr){6-7}\cmidrule(lr){8-9}\cmidrule(lr){10-11}\cmidrule(lr){12-13}
\rowcolor{hwmTableHead}\TableHead{Policy} & \TableHead{PS} & \TableHead{SR} & \TableHead{PS} & \TableHead{SR} & \TableHead{PS} & \TableHead{SR} & \TableHead{PS} & \TableHead{SR} & \TableHead{PS} & \TableHead{SR} & \TableHead{PS} & \TableHead{SR} \\
\midrule[.35pt]
GR00T 1.7 & 2.16 & 1.22 & 2.54 & 0.67 & 8.30 & 3.58 & 1.06 & 0.89 & 0.18 & 0.17 & 2.85 & 1.31 \\
MolmoAct2 & 8.53 & 4.67 & 10.92 & 4.50 & 15.20 & 7.00 & 5.53 & 4.56 & 4.75 & 4.42 & 8.99 & 5.03 \\
$\pi_{0.5}$ & 13.38 & 8.17 & 12.40 & 5.50 & 23.54 & 14.67 & 5.89 & 4.67 & 1.98 & 1.67 & 11.44 & 6.93 \\
OpenWAM-$\alpha$ & 20.71 & 14.84 & 18.45 & 9.25 & 34.93 & 25.33 & 10.41 & 9.11 & 1.41 & 1.08 & 17.18 & 11.92 \\
VPP2-Preview & 31.34 & 24.62 & 33.75 & 25.58 & 35.31 & 22.17 & 50.78 & 50.33 & 5.83 & 5.42 & 31.40 & 25.62 \\
SANA-Robot & 26.61 & 21.12 & 38.33 & 28.67 & 48.68 & 28.75 & 52.73 & 52.33 & 5.21 & 4.58 & 34.31 & 27.09 \\
Rex-M1 Preview & 34.05 & 26.06 & 32.82 & 23.83 & 46.89 & 33.00 & 48.53 & 48.22 & 6.67 & 6.08 & 33.79 & 27.44 \\
Simate-beta & 35.09 & 27.95 & 34.35 & 26.92 & \underline{57.84} & \underline{43.42} & 33.33 & 33.00 & 9.12 & 8.50 & 33.95 & 27.96 \\
Bagel-Robotics-1 & 35.52 & 28.56 & 42.65 & 35.42 & 53.94 & 35.33 & 57.21 & \underline{56.89} & 3.93 & 3.33 & 38.65 & 31.91 \\
VPP2 & 36.39 & 29.50 & 43.03 & 35.17 & 56.28 & 37.00 & 56.01 & 55.56 & 4.61 & 4.08 & 39.26 & 32.26 \\
Era0-Preview & 42.55 & 36.05 & 38.23 & 31.83 & 48.98 & 38.42 & 55.17 & 53.89 & 8.21 & 7.42 & 38.63 & 33.52 \\
Motubrain 2.0 & 46.62 & 39.17 & \TableBest{44.90} & \underline{35.83} & 55.06 & 35.75 & 53.23 & 52.89 & 6.61 & 5.92 & 41.28 & 33.91 \\
WALL-OSS-1.0-lite & 46.66 & 37.94 & 38.16 & 29.08 & 49.94 & 32.25 & 57.42 & 56.00 & 20.76 & 19.58 & 42.59 & 34.97 \\
GigaBrain-0.8-WAM-Preview & \TableBest{53.51} & \TableBest{46.28} & 42.82 & 33.25 & 52.04 & 39.42 & 48.62 & 48.44 & \underline{23.25} & \underline{23.08} & \underline{44.05} & 38.09 \\
Era0 & \underline{47.87} & \underline{41.67} & \underline{43.26} & \TableBest{36.08} & 50.16 & 39.67 & \underline{57.70} & 56.33 & 20.03 & 19.17 & 43.80 & \underline{38.58} \\
\rowcolor{hwmTableOurs}\textbf{HWM-0} & 42.65 & 34.83 & 41.29 & 33.58 & \TableBest{60.40} & \TableBest{44.67} & \TableBest{67.08} & \TableBest{66.78} & \TableBest{29.56} & \TableBest{24.58} & \TableBest{48.20} & \TableBest{40.89} \\
\TableFlushRule{\heavyrulewidth}
\end{tabularx}

%% file: table/mind2act.tex
\captionof{table}{\textbf{Mind2Act World.} We report scores on a 0--100 scale and success rates (SR, \%) for Mind, Act, and Mind2Act across 9,000 episodes per policy, split equally between Clean and Random~\citep{mind2actworld}. The overall score weights these categories by 0.25, 0.25, and 0.50, respectively. Overall SR pools all episodes.}
\label{tab:mind2act}
\begin{tabularx}{\linewidth}{Y*{8}{G{.08\ReportTableWidth}}}
\toprule
\rowcolor{hwmTableHead} & \multicolumn{2}{c}{\TableHead{Mind}} & \multicolumn{2}{c}{\TableHead{Act}} & \multicolumn{2}{c}{\TableHead{Mind2Act}} & \multicolumn{2}{c}{\TableHead{Overall}} \\
\cmidrule(lr){2-3}\cmidrule(lr){4-5}\cmidrule(lr){6-7}\cmidrule(lr){8-9}
\rowcolor{hwmTableHead}\TableHead{Policy} & \TableHead{Score} & \TableHead{SR} & \TableHead{Score} & \TableHead{SR} & \TableHead{Score} & \TableHead{SR} & \TableHead{Score} & \TableHead{SR} \\
\midrule[.35pt]
FastWAM & 1.21 & 0.90 & 9.34 & 7.40 & 0.86 & 0.53 & 3.07 & 2.94 \\
G0.5 & 2.80 & 1.93 & 15.97 & 13.43 & 3.05 & 2.30 & 6.22 & 5.89 \\
OpenWAM & 3.24 & 2.70 & 16.87 & 14.30 & 2.45 & 1.67 & 6.25 & 6.22 \\
$\pi_{0.5}$ & 4.46 & 3.50 & 15.88 & 12.00 & \underline{5.08} & \underline{3.63} & 7.63 & 6.38 \\
Liber-0 Lite & 2.67 & 1.83 & 19.75 & 17.80 & 1.78 & 1.17 & 6.50 & 6.93 \\
X-VLA & 1.41 & 1.03 & \underline{21.89} & \underline{19.63} & 0.70 & 0.20 & 6.17 & 6.96 \\
KinRT & 5.65 & 4.40 & 17.39 & 13.60 & 4.31 & 2.93 & 7.92 & 6.98 \\
InternW0-$\Delta$ & \underline{6.12} & \underline{5.37} & 20.33 & 17.60 & 4.13 & 3.03 & \underline{8.68} & \underline{8.67} \\
\rowcolor{hwmTableOurs}\textbf{HWM-0} & \TableBest{15.52} & \TableBest{12.93} & \TableBest{33.22} & \TableBest{29.10} & \TableBest{11.46} & \TableBest{9.73} & \TableBest{17.92} & \TableBest{17.26} \\
\TableFlushRule{\heavyrulewidth}
\end{tabularx}

%% file: table/generalization_pair.tex
\input{table/robolab}
\input{table/robocasa365}
\newsavebox{\RoboLabTableBox}
\newsavebox{\RoboCasaTableBox}
\sbox{\RoboLabTableBox}{\RoboLabTableBody}
\sbox{\RoboCasaTableBox}{\RoboCasaTableBody}
\pgfmathsetlengthmacro{\GeneralizationBodyWidth}{0.974*\linewidth}
\pgfmathsetlengthmacro{\RoboLabPanelWidth}{%
  \GeneralizationBodyWidth*(\wd\RoboLabTableBox/(
  \wd\RoboLabTableBox+\wd\RoboCasaTableBox))}
\pgfmathsetlengthmacro{\RoboCasaPanelWidth}{%
  \GeneralizationBodyWidth-\RoboLabPanelWidth}
\pgfmathsetlengthmacro{\GeneralizationBodyHeight}{%
  max(\ht\RoboLabTableBox+\dp\RoboLabTableBox,
      \ht\RoboCasaTableBox+\dp\RoboCasaTableBox)*
  (\GeneralizationBodyWidth/(\wd\RoboLabTableBox+\wd\RoboCasaTableBox))}
\begin{tabular}{@{}p{\RoboLabPanelWidth}@{\hspace{.026\linewidth}}p{\RoboCasaPanelWidth}@{}}
  \captionof{table}{\RoboLabTableCaption}\label{tab:robolab} &
  \captionof{table}{\RoboCasaTableCaption}\label{tab:robocasa365}
  \tabularnewline[-.5\baselineskip]
  \raisebox{\depth}{\resizebox*{\linewidth}{\GeneralizationBodyHeight}{\usebox{\RoboLabTableBox}}} &
  \raisebox{\depth}{\resizebox*{\linewidth}{\GeneralizationBodyHeight}{\usebox{\RoboCasaTableBox}}}
  \tabularnewline
\end{tabular}

%% file: table/robolab.tex
\newcommand{\RoboLabTableCaption}{\textbf{RoboLab-120.} We evaluate 120 manipulation tasks under default instructions, with ten trials per task~\citep{robolabpaper,robolab}.
We report success rates (SR, \%) by difficulty and overall. Mod. denotes moderate difficulty, and Compl. denotes the completion score, which credits partial task progress.}
\newcommand{\RoboLabTableBody}{%
\begin{tabular}{l*{5}{c}}
\toprule
\rowcolor{hwmTableHead}\multicolumn{1}{l}{\TableHead{Policy}} & \TableHead{Simple} & \TableHead{Mod.} & \TableHead{Complex} & \TableHead{Overall} & \TableHead{Compl.} \\
\midrule[.35pt]
GR00T N1.6 & 8.8 & 7.9 & 0.0 & 7.2 & 17.1 \\
Cosmos3-Edge & 25.6 & 23.3 & 11.8 & 22.9 & -- \\
DreamZero & 26.1 & 30.0 & 14.1 & 25.7 & 39.8 \\
$\pi_{0.5}$ & 29.7 & 31.5 & 13.5 & 28.0 & 43.4 \\
Cosmos3-Nano & 40.6 & 35.4 & 25.3 & 36.8 & 51.9 \\
OASIS WAM & 41.4 & 37.9 & 32.4 & 39.0 & 53.7 \\
Atomic-WAM & 44.4 & 40.5 & 19.4 & 39.6 & \underline{55.5} \\
HiDream-O1-Embodied & 43.1 & 37.7 & 32.9 & 39.9 & 50.5 \\
FLUX 3 Action & 49.1 & 39.2 & 28.2 & 42.9 & -- \\
Praxis-1 & 46.9 & \underline{47.9} & \underline{40.0} & 46.2 & -- \\
BiMind v0.5 & \underline{51.6} & \TableBest{52.6} & 32.4 & \underline{49.2} & -- \\
\rowcolor{hwmTableOurs}\textbf{HWM-0} & \TableBest{59.2} & 44.1 & \TableBest{42.9} & \TableBest{52.0} & \TableBest{66.7} \\
\TableFlushRule{\heavyrulewidth}
\end{tabular}%
}

%% file: table/robocasa365.tex
\newcommand{\RoboCasaTableCaption}{\textbf{RoboCasa365.} We report success rates (SR, \%) across 50 tasks following the source protocols~\citep{robocasa365,casa,qwenrobotmanip}. Atomic denotes seen atomic tasks, while Comp.-S/U denote seen/unseen composite tasks. Total gives the reported overall SR.}
\newcommand{\RoboCasaTableBody}{%
\begin{tabular}{l*{4}{c}}
\toprule
\rowcolor{hwmTableHead}\multicolumn{1}{l}{\TableHead{Policy}} & \TableHead{Atomic} & \TableHead{Comp.-S} & \TableHead{Comp.-U} & \TableHead{Total} \\
\midrule[.35pt]
$\pi_{0.5}$ & 39.6 & 7.1 & 1.2 & 16.9 \\
GR00T N1.6 & 51.1 & 9.4 & 1.7 & 21.9 \\
Qwen-RobotManip & 68.6 & 20.1 & 14.9 & 35.9 \\
LoopWAM & 78.0 & 48.3 & 15.4 & 48.5 \\
Meituan-Robotics-0 & 77.6 & 56.9 & 26.9 & 54.8 \\
Xiaomi-Robotics-1 & 80.2 & 57.1 & 32.1 & 57.4 \\
WorldDreamer v5 & 82.0 & 56.0 & 31.3 & 57.5 \\
Innata-0-WAM & \TableBest{87.0} & \underline{62.9} & 29.8 & 61.0 \\
Axiom-0 & \underline{86.5} & 59.4 & 35.8 & 61.6 \\
minionx & 79.6 & 60.0 & \underline{42.9} & 61.6 \\
Motubrain 2.0 & 83.5 & \TableBest{64.8} & 35.2 & \underline{62.1} \\
\rowcolor{hwmTableOurs}\textbf{HWM-0} & 84.9 & 59.6 & \TableBest{45.1} & \TableBest{64.1} \\
\TableFlushRule{\heavyrulewidth}
\end{tabular}%
}

%% file: table/robustness.tex
\begingroup
\captionsetup{hypcap=false}
\begin{table}[p]
\ReportTableCompact
\vbox to \textheight{%
    \vfil
    \input{table/robustness_pair}\par
    \vfil
    \input{table/libero_plus}\par
    \vfil
}
\end{table}
\endgroup

%% file: table/robustness_pair.tex
\input{table/robotwin}
\input{table/libero_pro}
\newsavebox{\RoboTwinTableBox}
\newsavebox{\LiberoProTableBox}
\sbox{\RoboTwinTableBox}{\RoboTwinTableBody}
\sbox{\LiberoProTableBox}{\LiberoProTableBody}
\pgfmathsetlengthmacro{\RobustnessBodyWidth}{0.974*\linewidth}
\pgfmathsetmacro{\RobustnessBodyScale}{%
  \RobustnessBodyWidth/(\wd\RoboTwinTableBox+\wd\LiberoProTableBox)}
\pgfmathsetlengthmacro{\RoboTwinPanelWidth}{%
  \RobustnessBodyWidth*(\wd\RoboTwinTableBox/(
  \wd\RoboTwinTableBox+\wd\LiberoProTableBox))}
\pgfmathsetlengthmacro{\LiberoProPanelWidth}{%
  \RobustnessBodyWidth-\RoboTwinPanelWidth}
\pgfmathsetlengthmacro{\RobustnessBodyHeight}{%
  max(\ht\RoboTwinTableBox+\dp\RoboTwinTableBox,
      \ht\LiberoProTableBox+\dp\LiberoProTableBox)*
  \RobustnessBodyScale}
\begin{tabular}{@{}p{\RoboTwinPanelWidth}@{\hspace{.026\linewidth}}p{\LiberoProPanelWidth}@{}}
  \captionof{table}{\RoboTwinTableCaption}\label{tab:robotwin} &
  \captionof{table}{\LiberoProTableCaption}\label{tab:libero_pro}
  \tabularnewline[-.5\baselineskip]
  \raisebox{\depth}{\resizebox*{\linewidth}{\RobustnessBodyHeight}{\usebox{\RoboTwinTableBox}}} &
  \raisebox{\depth}{\resizebox*{\linewidth}{\RobustnessBodyHeight}{\usebox{\LiberoProTableBox}}}
  \tabularnewline
\end{tabular}

%% file: table/robotwin.tex
\newcommand{\RoboTwinTableCaption}{\textbf{RoboTwin 2.0.} We report success rates (\%) on Clean and Random after training on clean demonstrations~\citep{robotwin2,twin}.
}
\newcommand{\RoboTwinTableBody}{%
\begin{tabular}{l*{3}{c}}
\toprule
\rowcolor{hwmTableHead}\multicolumn{1}{l}{\TableHead{Policy}} & \multicolumn{1}{c}{\TableHead{Clean}} & \multicolumn{1}{c}{\TableHead{Random}} & \multicolumn{1}{c}{\TableHead{All}} \\
\midrule[.35pt]
StarVLA & 46.52 & 3.16 & 24.84 \\
FastWAM & 77.76 & 1.92 & 39.84 \\
X-VLA & 67.96 & 20.95 & 44.46 \\
Spatial Forcing & 77.18 & 26.74 & 51.96 \\
$\pi_{0.5}$ & 70.66 & 46.00 & 58.33 \\
GigaBrain-0.7 & 66.80 & 67.92 & 67.36 \\
UniWAM & 75.12 & 67.56 & 71.34 \\
EWAM & 82.16 & 72.08 & 77.12 \\
ME-Dex-1.0 & 89.58 & 68.12 & 78.85 \\
MWA-Phoenix & 86.54 & 72.42 & 79.48 \\
PICA-WAM & 90.68 & 74.70 & 82.69 \\
GO-3 Nano Preview & 88.54 & 81.48 & 85.01 \\
Motubrain 2.0 & 91.42 & 83.16 & 87.29 \\
CloudRobo-WM & \TableBest{95.28} & 82.68 & 88.98 \\
HumanWAM-Goal & 92.66 & 86.50 & 89.58 \\
Noe-0-Preview & \underline{94.30} & \underline{87.44} & \underline{90.87} \\
\rowcolor{hwmTableOurs}\textbf{HWM-0} & 93.08 & \TableBest{89.62} & \TableBest{91.35} \\
\TableFlushRule{\heavyrulewidth}
\end{tabular}%
}

%% file: table/libero_pro.tex
\newcommand{\LiberoProTableCaption}{\textbf{LIBERO-Pro.} We report zero-shot success rates (\%) for policies trained on LIBERO~\citep{libero}. Avg.\ weights the four perturbations equally: object appearance, position, instruction wording, and task goals~\citep{liberopro}. HWM-0 uses the shared Stage~3 release checkpoint out of the box (OOB); its per-perturbation scores are not reported here.}
\newcommand{\LiberoProTableBody}{%
\begin{tabular}{l*{5}{c}}
\toprule
\rowcolor{hwmTableHead}\TableHead{Policy} & \TableHead{Object} & \TableHead{Position} & \TableHead{Semantic} & \TableHead{Task} & \TableHead{Avg.} \\
\midrule[.35pt]
OpenVLA-OFT & 27.63 & 5.75 & 59.00 & 0.63 & 23.25 \\
NORA & 70.50 & 0.00 & 86.25 & 0.00 & 39.19 \\
MolmoAct & 76.00 & 1.50 & 85.75 & 1.50 & 41.19 \\
$\pi_0$ & 90.50 & 0.00 & 90.50 & 0.00 & 45.25 \\
X-VLA & 79.00 & 0.75 & 96.75 & 6.75 & 45.81 \\
VLA-Adapter & 73.75 & 0.00 & 90.75 & 19.75 & 46.06 \\
OpenVLA & \underline{93.00} & 0.00 & 97.25 & 0.00 & 47.56 \\
PatchWAM & 80.80 & 8.80 & 96.80 & 5.00 & 47.85 \\
SimVLA & 81.50 & 8.30 & \underline{98.80} & 6.00 & 48.65 \\
Flex-$\pi$ & 87.25 & 11.75 & 98.25 & 5.00 & 50.56 \\
HABILIS Brain 0 & 71.85 & 18.05 & 93.00 & 21.45 & 51.09 \\
$\pi_{0.5}$ & \TableBest{96.00} & 20.75 & 95.75 & 0.75 & 53.31 \\
Quantile Head & 85.80 & 31.30 & 97.80 & 26.00 & 60.23 \\
GAM & 75.75 & 32.75 & 95.00 & \TableBest{40.50} & 61.00 \\
QuoVLA & 88.25 & \underline{36.00} & \TableBest{99.50} & 25.50 & 62.31 \\
Continuous Reasoning & 84.60 & \TableBest{39.30} & 94.90 & \underline{37.10} & \underline{63.98} \\
\rowcolor{hwmTableOurs}\textbf{HWM-0 (OOB)} & -- & -- & -- & -- & \TableBest{66.56} \\
\TableFlushRule{\heavyrulewidth}
\end{tabular}%
}

%% file: table/libero_plus.tex
\captionof{table}{\textbf{LIBERO-Plus.} We report success rates (\%) across seven perturbation categories. HWM-0 is evaluated out of the box using the Stage~3 mid-training checkpoint, without benchmark-specific post-training. Mean weights the categories equally and determines the row order. Reported gives the original source aggregate, which may use different trial weights and is excluded from ranking. OpenVLA-OFT+ was fine-tuned on LIBERO-Plus data.}
\label{tab:libero_plus}
\pgfmathsetlengthmacro{\LiberoPlusBodyWidth}{\linewidth/\RobustnessBodyScale}
\resizebox{\linewidth}{!}{%
\begin{minipage}[t]{\LiberoPlusBodyWidth}
\setlength{\ReportTableWidth}{\linewidth}
\setlength{\tabcolsep}{2pt}
\renewcommand{\arraystretch}{0.98}
\begin{tabularx}{\linewidth}{YG{.073\ReportTableWidth}G{.063\ReportTableWidth}G{.086\ReportTableWidth}G{.059\ReportTableWidth}G{.108\ReportTableWidth}G{.061\ReportTableWidth}G{.067\ReportTableWidth}G{.083\ReportTableWidth}G{.065\ReportTableWidth}}
\toprule
\rowcolor{hwmTableHead}\multicolumn{1}{l}{\TableHead{Policy}} & \multicolumn{1}{c}{\TableHead{Camera}} & \multicolumn{1}{c}{\TableHead{Robot}} & \multicolumn{1}{c}{\TableHead{Language}} & \multicolumn{1}{c}{\TableHead{Light}} & \multicolumn{1}{c}{\TableHead{Background}} & \multicolumn{1}{c}{\TableHead{Noise}} & \multicolumn{1}{c}{\TableHead{Layout}} & \multicolumn{1}{c}{\TableHead{Reported}} & \multicolumn{1}{c}{\TableHead{Mean}} \\
\midrule[.35pt]
OpenVLA & 0.8 & 3.5 & 23.0 & 8.1 & 34.8 & 15.2 & 28.5 & 15.6 & 16.3 \\
WorldVLA & 0.1 & 27.9 & 41.6 & 43.7 & 17.1 & 10.9 & 38.0 & 25.0 & 25.6 \\
FastWAM & 16.4 & 44.5 & 68.9 & 78.2 & 53.7 & 37.7 & 60.7 & 51.4 & 51.4 \\
$\pi_0$ & 13.8 & 6.0 & 58.8 & 85.0 & 81.4 & 79.0 & 68.9 & 53.6 & 56.1 \\
$\pi_0$-FAST & 65.1 & 21.6 & 61.0 & 73.2 & 73.2 & 74.4 & 68.8 & 61.6 & 62.5 \\
MolmoAct2 & 39.4 & 50.7 & 75.7 & 84.9 & 89.8 & 49.0 & 55.9 & 63.6 & 63.6 \\
RIPT-VLA & 55.2 & 31.2 & 77.6 & 88.4 & 91.6 & 73.5 & 74.2 & 68.4 & 70.2 \\
OpenWAM-$\alpha$ & 33.8 & 76.1 & 88.0 & 97.0 & 87.1 & 39.8 & 77.5 & 69.2 & 71.3 \\
OpenVLA-OFT & 56.4 & 31.9 & 79.5 & 88.7 & 93.3 & 75.8 & 74.2 & 69.6 & 71.4 \\
X-VLA & 23.4 & 89.7 & 75.7 & 88.2 & 96.0 & 62.7 & 71.8 & 71.4 & 72.5 \\
StarVLA & 52.5 & 49.8 & 88.5 & 95.7 & 95.7 & 73.0 & 76.9 & 74.1 & 76.0 \\
GR00T 1.7 & 65.2 & 45.8 & 83.9 & 95.5 & 94.3 & 83.1 & 71.8 & 77.1 & 77.1 \\
GR00T N1.6 & 92.6 & 33.5 & 80.1 & 93.6 & 95.4 & 93.6 & 75.0 & 79.4 & 80.5 \\
OpenVLA-OFT+ & 92.8 & 30.3 & 85.8 & 94.9 & 93.9 & 89.3 & 77.6 & 79.6 & 80.7 \\
Spatial Forcing & \TableBest{95.2} & 47.9 & 73.5 & 91.2 & 95.6 & 92.2 & 74.8 & 80.5 & 81.5 \\
Abot-M0 & 60.4 & 67.9 & 86.4 & 96.2 & 91.6 & 86.4 & 82.6 & 80.5 & 81.6 \\
Cosmos-Policy & 75.8 & 63.3 & 81.7 & 96.5 & 88.9 & 92.7 & 82.2 & 82.2 & 83.0 \\
Being-H0.7 & 82.0 & 59.0 & 82.8 & 97.8 & 90.0 & 93.5 & 88.5 & 84.8 & 84.8 \\
$\pi_{0.5}$ & 78.4 & 73.6 & 80.8 & 96.2 & 94.1 & 89.0 & 84.5 & 84.4 & 85.2 \\
Qwen-RobotManip & 89.9 & 83.9 & 86.5 & 98.6 & \TableBest{99.9} & \TableBest{97.9} & 87.5 & 91.4 & 92.0 \\
UniWAM & 92.0 & 89.5 & 92.2 & 97.9 & 97.6 & 94.3 & 84.6 & 92.6 & 92.6 \\
InternW0-$\Delta$ & 90.6 & 91.1 & 92.9 & 95.8 & \underline{99.4} & 94.0 & 88.4 & 92.8 & 93.2 \\
PICA-WAM & 86.7 & 91.7 & \TableBest{95.3} & 98.0 & 99.3 & 96.6 & 88.4 & 93.3 & 93.7 \\
Motubrain 2.0 & \underline{94.5} & \underline{94.2} & \underline{93.4} & \TableBest{99.8} & 98.3 & \underline{97.3} & \underline{90.2} & 95.1 & \TableBest{95.4} \\
\rowcolor{hwmTableOurs}\textbf{HWM-0} & 88.9 & \TableBest{97.2} & 92.1 & \underline{99.0} & 98.4 & 94.9 & \TableBest{91.3} & 94.2 & \underline{94.5} \\
\TableFlushRule{\heavyrulewidth}
\end{tabularx}
\end{minipage}%
}

%% file: table/bench2dex.tex
\begin{table}[t]
\ReportTableCompact
\caption{\textbf{Bench2Dex.} We compare vision-only, multi-task policies on 26 bimanual task--embodiment settings~\citep{bench2dex,bench2dexleaderboard}. None, Equi., Inv., and Full denote no perturbation, equivariance, invariance, and combined perturbations. SR is stable success rate, and LSCR is latched stage completion rate, both in percent. Eff. denotes success-conditioned efficiency, and Score equals $0.45\,\mathrm{SR} + 0.45\,\mathrm{LSCR} + 10\,\mathrm{Eff.}$.}
\label{tab:bench2dex}
\begin{tabularx}{\linewidth}{Y*{8}{G{.074\ReportTableWidth}}}
\toprule
\rowcolor{hwmTableHead} & \multicolumn{4}{c}{\TableHead{SR by channel (\%)}} & \multicolumn{4}{c}{\TableHead{Overall}} \\
\cmidrule(lr){2-5}\cmidrule(lr){6-9}
\rowcolor{hwmTableHead}\TableHead{Policy} & \TableHead{None} & \TableHead{Equi.} & \TableHead{Inv.} & \TableHead{Full} & \TableHead{SR} & \TableHead{LSCR} & \TableHead{Eff.} & \TableHead{Score} \\
\midrule[.35pt]
Phoenix-MWA & 54.2 & 38.5 & 44.1 & 45.6 & 45.6 & 65.6 & 0.903 & 59.07 \\
GigaWorld-Policy-0.6 & 55.4 & \underline{48.2} & \underline{51.4} & \underline{50.5} & 51.4 & \underline{70.9} & 0.962 & 64.64 \\
WorldScape Policy 2.5-Preview & \TableBest{63.0} & 46.8 & 48.0 & 49.5 & \underline{51.8} & \TableBest{74.0} & \underline{0.978} & \underline{66.39} \\
\rowcolor{hwmTableOurs}\textbf{HWM-0} & \underline{56.5} & \TableBest{59.8} & \TableBest{57.9} & \TableBest{55.5} & \TableBest{57.4} & 69.1 & \TableBest{1.021} & \TableBest{67.16} \\
\TableFlushRule{\heavyrulewidth}
\end{tabularx}
\end{table}

%% file: table/dexjoco.tex
\begin{table}[t]
\ReportTableCompact\setlength{\tabcolsep}{2pt}
\caption{\textbf{DexJoCo.} We report multi-task success rates (SR, \%) under randomized object placement. Mean SR averages all eleven tasks (w/ iPad) or the ten excluding iPad (w/o iPad). An asterisk marks tactile input, and dashes indicate unreported results. Bold and underlining mark the highest and second-highest distinct scores across policies.}
\label{tab:dexjoco}
\begin{tabularx}{\linewidth}{Y*{13}{c}}
\toprule
\rowcolor{hwmTableHead} & \multicolumn{6}{c}{\TableHead{Single-arm}} & \multicolumn{5}{c}{\TableHead{Bimanual}} & \multicolumn{2}{c}{\TableHead{Mean SR}} \\
\cmidrule(lr){2-7}\cmidrule(lr){8-12}\cmidrule(lr){13-14}
\rowcolor{hwmTableHead}\TableHead{Policy} & \TableHead{Hammer} & \TableHead{Mouse} & \TableHead{Bucket} & \TableHead{Tongs} & \TableHead{Glasses} & \TableHead{Water} & \TableHead{iPad} & \TableHead{Hanoi} & \TableHead{Assembly} & \TableHead{Microwave} & \TableHead{Photo} & \TableHead{w/ iPad} & \TableHead{w/o iPad} \\
\midrule[.35pt]
DP-T & 58.7 & 38.7 & 55.3 & 6.0 & 11.3 & 60.0 & 0.0 & 8.0 & 1.3 & 42.7 & 28.0 & 28.2 & 31.0 \\
PointACT & 16.0 & 37.3 & 74.7 & 26.7 & 20.7 & 83.3 & -- & 10.0 & 2.0 & 54.0 & 12.0 & -- & 33.7 \\
$\pi_{0.5}$ & 74.7 & 48.0 & 60.7 & 44.0 & 28.0 & 79.3 & 0.0 & 4.7 & 4.0 & 34.7 & 7.3 & 35.0 & 38.5 \\
FastWAM & 43.3 & 77.3 & 81.3 & 47.3 & 62.7 & 42.7 & -- & 42.0 & 2.7 & \TableBest{88.7} & 40.7 & -- & 52.9 \\
GR00T N1.6 & 82.0 & 67.3 & 88.7 & 28.0 & 52.0 & 82.7 & -- & 34.0 & 6.0 & 78.7 & 53.3 & -- & 57.3 \\
DECO & 68.0 & \underline{90.0} & 80.0 & 46.0 & 50.0 & \underline{88.0} & 40.0 & 18.0 & 0.0 & 64.0 & \underline{76.0} & 56.4 & 58.0 \\
DECO.p\textsuperscript{*} & 76.0 & 80.0 & 84.0 & 60.0 & 62.0 & 76.0 & 32.0 & 24.0 & 6.0 & 68.0 & 68.0 & 57.8 & 60.4 \\
ME-Dex-1.0\textsuperscript{*} & \underline{86.0} & 76.0 & 92.0 & \TableBest{92.0} & 56.0 & 72.0 & \underline{48.0} & 32.0 & \TableBest{28.0} & \underline{88.0} & 48.0 & \underline{65.3} & 67.0 \\
PointWAM & 85.3 & \TableBest{97.3} & \TableBest{98.0} & 52.0 & \underline{74.0} & 86.7 & -- & \underline{50.0} & 9.3 & 84.0 & 53.3 & -- & \underline{69.0} \\
\rowcolor{hwmTableOurs}\textbf{HWM-0} & \TableBest{92.7} & 77.3 & \underline{95.3} & \underline{83.3} & \TableBest{75.3} & \TableBest{92.0} & \TableBest{84.0} & \TableBest{69.3} & \underline{16.7} & 85.3 & \TableBest{87.3} & \TableBest{78.1} & \TableBest{77.5} \\
\TableFlushRule{\heavyrulewidth}
\end{tabularx}
\end{table}

%% file: table/handson.tex
\begin{table}[ht]
\ReportTableCompact
\caption{\textbf{HandsOn.} We report task-averaged success rates (SR, \%) for primitive, functional, and contact-rich manipulation. All uses the full evaluation horizon, while All @1$\times$ uses the expert 75th-percentile duration~\citep{handson}.}
\label{tab:handson}
\begin{CompactReportTabular}{l*{5}{c}}
\toprule
\TableHead{Policy} & \TableHead{Primitive} & \TableHead{Functional} & \TableHead{Contact-rich} & \TableHead{All} & \TableHead{All @1$\times$} \\
\midrule
Spatial Forcing & 17.9 & 8.5 & 10.9 & 12.4 & 5.6 \\
Motus & 30.1 & 11.5 & 12.3 & 18.1 & 5.4 \\
HY-Embodied & 27.1 & 13.3 & 16.4 & 18.9 & 11.0 \\
LingBot-VLA & 26.9 & 14.3 & 17.9 & 19.7 & 12.0 \\
DM0.5 & 37.7 & 10.0 & 16.7 & 21.4 & 10.9 \\
$\pi_{0.5}$ & 40.4 & 14.6 & 19.7 & 24.9 & \underline{14.6} \\
FastWAM & \underline{42.7} & 20.2 & 15.3 & 26.4 & 10.2 \\
OpenWAM & 40.8 & \underline{23.8} & \underline{22.1} & \underline{29.1} & 8.3 \\
\rowcolor{hwmTableOurs}\textbf{HWM-0} & \TableBest{63.4} & \TableBest{33.2} & \TableBest{31.5} & \TableBest{43.0} & \TableBest{27.2} \\
\TableFlushRule{\heavyrulewidth}
\end{CompactReportTabular}
\end{table}

%% file: sections/scaling.tex
\subsection{Learning from World Experience}
\label{sec:world_experience}
A central goal of unified world modeling is to acquire generalist robot capabilities from diverse world experience at scale. We first examine the breadth of capabilities that a single HWM-0 model acquires across tasks and embodiments. We then investigate how these capabilities improve with increasing egocentric human experience. Finally, we examine how learned interaction motion generalizes to unseen robot embodiments and environments.

\subsubsection{One Model across Tasks and Embodiments}
\label{sec:one_model_oob}

\input{figure/one_model_performance}

To assess the generalist capabilities acquired through unified world-action mid-training, we evaluate a single HWM-0 Stage~3 mid-training checkpoint out of the box (OOB) across five simulation benchmarks: RoboDojo, RoboLab-120, InstructMove, LIBERO-Plus, and LIBERO-Pro. These benchmarks span diverse manipulation tasks across bimanual ARX X5 and single-arm Franka platforms. HWM-0 uses the shared action head across all five benchmarks, without benchmark-specific post-training.

We report progress scores (PS) for RoboDojo and InstructMove (compositional settings), and success rates (SR) for RoboLab-120 (default instructions), LIBERO-Plus, and LIBERO-Pro. For RoboDojo, we additionally include GPT-6 Astra~\citep{roboprobeastra} and Fable 5.1~\citep{anthropicfable52} as agent-based references, noting differences in their evaluation protocols.
As shown in \ReportFloatRef[Figure]{fig:one_model_oob}, a single HWM-0 model achieves competitive OOB performance across all five benchmarks. It reaches success rates of 94.50\% on LIBERO-Plus and 66.56\% on LIBERO-Pro, and a compositional progress score of 37.39 on InstructMove, exceeding the 36.50 of Cosmos3-Nano. While downstream adaptation can further improve performance, particularly on RoboDojo and RoboLab-120, these results demonstrate that diverse robot capabilities can coexist in a single set of model weights. We next examine how these capabilities improve as egocentric experience increases.

\subsubsection{Scaling with Egocentric Data}
\label{sec:scaling}

Egocentric human video provides manipulation experience at a scale that is difficult to match with robot demonstrations: our corpus spans more than 15,000 human tasks (\ReportFloatRef[Table]{tab:data}). To examine the effect of increasing egocentric experience, we train five models during Stage~3 (Section~\ref{sec:training}), mixing a fixed robot dataset with 2.0\%, 5.9\%, 19.7\%, 51.6\%, and 100\% of the human video in the largest mixture, or roughly 2K, 5K, 20K, 50K, and 100K hours, respectively. We train each model for approximately one epoch on its mixture and use its final exponential moving average (EMA) checkpoint without benchmark-specific post-training. We evaluate both open-loop action prediction and closed-loop robot execution under in-domain and zero-shot settings (\ReportFloatRef[Figure]{fig:scaling}). For open-loop evaluation, we compute action errors using the same normalization statistics across all datasets and model scales.

\input{figure/scaling}

\paragraph{In-domain Human Action Prediction.}
We measure how accurately HWM-0 predicts human hand motion on EgoDex~\citep{egodex} and EgoSuite, two sources used in mid-training.
We use the same 29,127 evaluation windows at every scale, compute normalized action mean squared error (MSE) over valid dimensions, and give each of the 9,713 tasks equal weight.
Error falls at every scale, from 0.1173 at 2K hours to 0.0988 at 100K hours, a reduction of 15.8\%.
The fitted power law summarizes the trend over these five measurements.

\paragraph{In-domain Robot Performance.}
To measure the effect on robot execution, we evaluate closed-loop success on RoboDojo~\citep{robodojopaper,dojo} and on the atomic tasks of RoboCasa365~\citep{robocasa365,casa}; the fixed robot dataset includes demonstrations from both benchmarks.
From 2K to 100K hours of human video, success on RoboDojo roughly triples, from 5.45\% to 16.48\%, while success on RoboCasa365 rises from 33.67\% to 40.89\%.
Both benchmarks improve at every scale, including from 50K to 100K hours.

\paragraph{Zero-shot Robot Action Prediction.}
\label{sec:unseen}
We test two kinds of distribution shift in open loop: new household scenes for the familiar PiperX robot, and two robot embodiments, KUKA and Flexiv, that were absent from mid-training.
All three datasets have lower action error at 100K hours than at 2K hours.
The pooled normalized MSE falls from 0.0625 to 0.0509 (18.6\%); most of that reduction occurs by 50K hours, when the error is already 0.0511.

\paragraph{Zero-shot Robot Performance.}
The closed-loop tests introduce new variants of familiar task families.
LIBERO-Pro~\citep{liberopro} changes objects, initial positions, instructions, or goals relative to standard LIBERO~\citep{libero} tasks.
InstructMove~\citep{instruct} tests six single-goal tasks in DROID simulation with scenes, objects, instructions, or task combinations unseen in mid-training. At each checkpoint, we evaluate 50 episodes per task and average the six success rates equally.
In \ReportFloatRef[Figure]{fig:scaling}(d), InstructMove success rises from 37.33\% at 2K hours to 54.00\% at 20K, stays there at 50K, and ends at 53.00\% at 100K.
LIBERO-Pro rises from 63.55\% to 67.55\% over the same 2K--100K range, with a dip at 50K. The scaling checkpoints are distinct from the shared Stage~3 release checkpoint used for the main benchmark comparisons and the out-of-the-box evaluation in Section~\ref{sec:one_model_oob}.
Thus additional human video improves success on both held-out suites overall, although neither curve increases at every scale.

Together, these results show that increasing egocentric experience benefits not only human motion prediction but also robot action prediction and execution. The gains extend to unseen robot observations and task variants, although their magnitude varies across evaluation settings.

\begin{figure}[t]
\centering
\includegraphics[width=\linewidth]{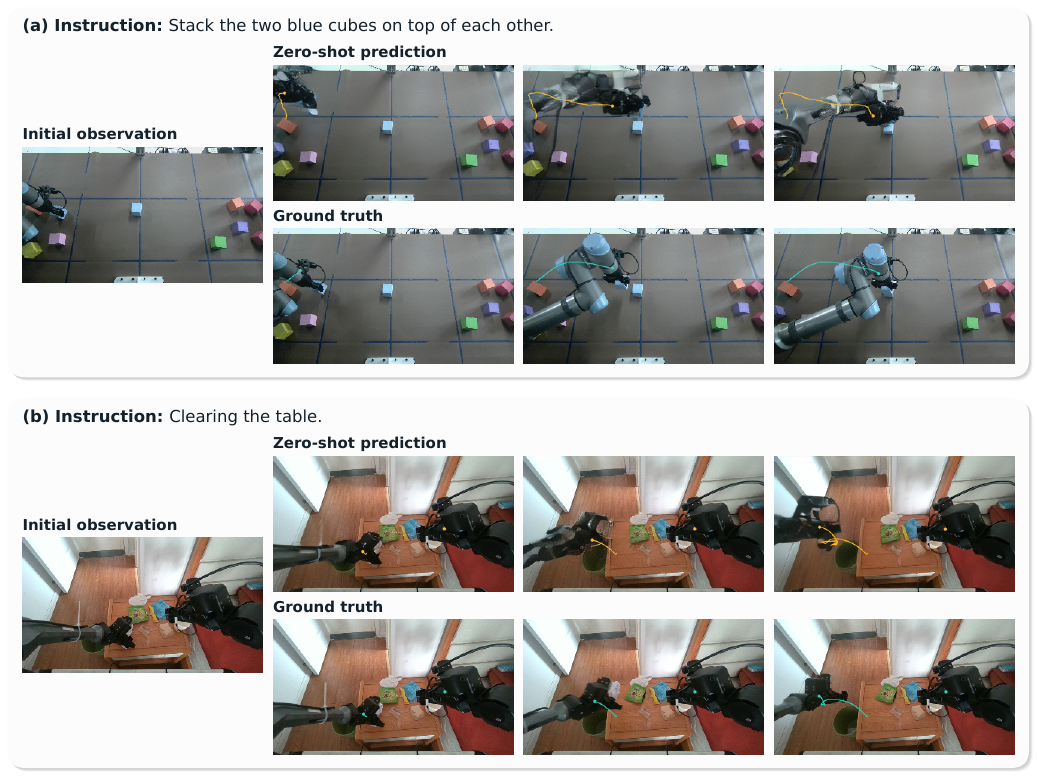}
\caption{\textbf{Zero-shot world-action prediction.} (a) Block stacking on an unseen robot (UR01). (b) Table clearing with PiperX in an unseen home. Frames are aligned by gripper position; gold and teal denote predicted and recorded EEF trajectories, respectively.}
\label{fig:cross_embodiment_stacking}
\end{figure}

\subsubsection{Zero-shot World-Action Prediction}
\label{sec:cross_embodiment_generation}

The preceding experiments show that increasing egocentric experience improves action prediction on unseen robot embodiments and environments. To further examine what transfers across these settings, we visualize joint world-action predictions on an unseen robot and in an unseen household environment (\ReportFloatRef[Figure]{fig:cross_embodiment_stacking}), focusing on the predicted interaction motion and its consistency across video and action modalities. Starting from the recorded observation and EEF state, HWM-0 predicts four successive 1.6-second segments. Each segment after the first uses the model's own final frame and EEF state from the preceding segment.

\paragraph{Unseen Robot.}
UR01 was absent from mid-training, but the camera viewpoint is familiar. In the block-stacking demonstration, the gripper carries a blue block from the left side of the table toward the target block near the center.
HWM-0 renders a Piper-like arm performing the same placement. The predicted gripper takes longer to move over the target, but the projected EEF path tracks the gripper across frames.

\paragraph{Unseen Environment.}
We test the familiar dual-arm PiperX in a real home unseen during mid-training. For the instruction \emph{Clearing the table}, the gripper on the left moves back from the near edge of the table while the other stays beside the objects on the right.
The video prediction preserves this division of motion, and the predicted EEF path traces the same leftward retreat as the recording. The motion remains recognizable even as the fingers blur in the later generated frames.

\paragraph{What Transfers.}
In both examples, task-space motion is preserved more faithfully than visual appearance. This observation is consistent with our cross-embodiment design (Section~\ref{sec:cross_embodiment})~\citep{wax}, which represents interaction motion in a shared task space while modeling its visual evolution through joint world-action prediction. The consistency between predicted EEF trajectories and generated visual dynamics suggests that HWM-0 can capture aspects of physical interaction that transfer beyond specific robot embodiments and environments.

%% file: figure/one_model_performance.tex
\begin{figure}[ht]
\centering
\begingroup
\colorlet{oobBase}{hwmBaseline}
\colorlet{oobAccent}{hwmblue}
\colorlet{oobGrid}{black!12}
\colorlet{oobAxis}{black!38}
\colorlet{oobInk}{black!82}
\newcommand{\HWMOOBPanel}[5]{%
  \node[font=\sffamily\bfseries\fontsize{7.8}{9}\selectfont,text=oobInk]
    at (15.5,27) {#1};
  \node[font=\sffamily\fontsize{5.9}{7}\selectfont,text=black!65]
    at (15.5,23.5) {#2};
  \foreach \tick in {#4}{%
    \pgfmathsetmacro{\ty}{20*\tick/#3}
    \draw[oobGrid,line width=.3pt] (3.5,\ty)--(28,\ty);
    \node[anchor=east,inner sep=1pt,font=\sffamily\fontsize{5.6}{7}\selectfont,text=black!60]
      at (3.3,\ty) {\tick};
  }
  \draw[oobAxis,line width=.35pt] (3.5,20)--(3.5,0)--(28,0);
  \foreach \model/\score [count=\idx from 0] in {#5}{%
    \pgfmathsetmacro{\cx}{6.6+6.1*\idx}
    \pgfmathsetmacro{\by}{20*\score/#3}
    \ifnum\idx=3\relax
      \colorlet{barfill}{oobAccent}\colorlet{labelink}{oobAccent}
    \else
      \colorlet{barfill}{oobBase}\colorlet{labelink}{oobInk}
    \fi
    \fill[barfill] ({\cx-1.9},0) rectangle ({\cx+1.9},\by);
    \node[anchor=south,inner sep=1pt,font=\sffamily\fontsize{5.5}{7}\selectfont,text=labelink]
      at (\cx,\by) {\score};
    \node[anchor=east,rotate=50,inner sep=0pt,font=\sffamily\fontsize{5.8}{7}\selectfont,text=labelink]
      at (\cx,-1.1) {\model};
  }
}
\begin{adjustbox}{max width=\linewidth}
\begin{tikzpicture}[x=1mm,y=1mm]
  \node[anchor=west,inner sep=0pt,font=\sffamily\bfseries\fontsize{10}{12}\selectfont,text=hwmink]
    at (1,34) {One shared checkpoint, no benchmark-specific post-training};
  \draw[oobGrid,line width=.4pt] (1,30.5)--(158,30.5);
  \begin{scope}
    \HWMOOBPanel{RoboDojo}{Overall PS}{40}{0,20,40}
      {{$\pi_{0.5}$}/11.44,{Fable 5.1}/27.60,{GPT-6 Astra}/28.97,{HWM-0 (OOB)}/32.09}
  \end{scope}
  \begin{scope}[shift={(32.5,0)}]
    \HWMOOBPanel{RoboLab-120}{Overall SR (\%)}{60}{0,30,60}
      {{$\pi_{0.5}$}/28.00,{Cosmos3-Nano}/36.80,{FLUX 3 Action}/42.90,{HWM-0 (OOB)}/40.50}
  \end{scope}
  \begin{scope}[shift={(65,0)}]
    \HWMOOBPanel{InstructMove}{Compositional PS}{50}{0,25,50}
      {{Cosmos3-Edge}/26.80,{$\pi_{0.5}$}/30.30,{Cosmos3-Nano}/36.50,{HWM-0 (OOB)}/37.39}
  \end{scope}
  \begin{scope}[shift={(97.5,0)}]
    \HWMOOBPanel{LIBERO-Plus}{Mean SR (\%)}{100}{0,50,100}
      {{$\pi_{0.5}$}/85.20,{PICA-WAM}/93.70,{Motubrain 2.0}/95.40,{HWM-0 (OOB)}/94.50}
  \end{scope}
  \begin{scope}[shift={(130,0)}]
    \HWMOOBPanel{LIBERO-Pro}{Mean SR (\%)}{88}{0,40,80}
      {{$\pi_{0.5}$}/53.31,{QuoVLA}/62.31,{Cont. Reasoning}/63.98,{HWM-0 (OOB)}/66.56}
  \end{scope}
\end{tikzpicture}
\end{adjustbox}
\endgroup
\caption{\textbf{One model across tasks and embodiments.} Out-of-the-box performance of HWM-0 across five simulation benchmarks. Bars show progress scores (PS) for RoboDojo and InstructMove, and success rates (SR, \%) for the remaining benchmarks.}
\label{fig:one_model_oob}
\end{figure}

%% file: figure/scaling.tex
\begin{figure}[t]
\centering
\includegraphics[width=\linewidth]{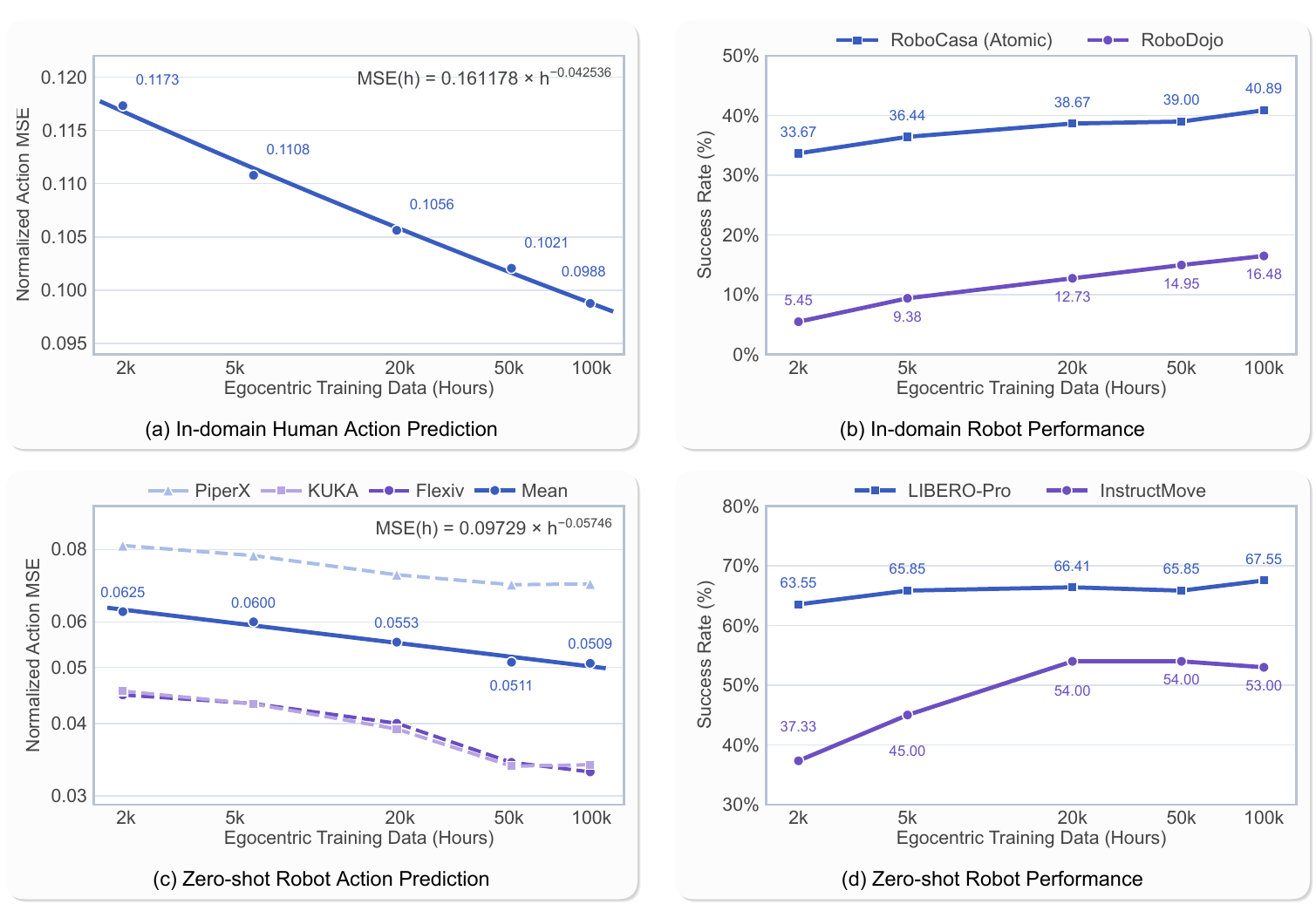}
\caption{\textbf{Scaling egocentric video.} With robot data fixed, we measure action error and rollout success in-domain (a, b) and zero-shot (c, d). Solid blue curves in (a, c) show power-law fits.}
\label{fig:scaling}
\end{figure}

%% file: sections/instruction_following.tex
\subsection{Embodied Understanding and Instruction Following}
\label{sec:instruction}
\input{figure/unified_instruction_side_by_side}

We evaluate HWM-0's ability to understand the physical world and
follow task instructions in world prediction and robot action.
The same physical scene can admit different interactions depending
on task intent. A unified model should reflect these differences in
its understanding, predicted futures, and actions, as illustrated
schematically in \ReportFloatRef[Figure]{fig:instructions}.

Instruction following is distinct from task completion: a policy may
attempt the intended interaction without completing it, or succeed
by relying on a scene-dependent default behavior.
We examine three complementary capabilities through separate
evaluation protocols: embodied understanding, instruction-conditioned
world prediction, and instruction-conditioned action execution.

\subsubsection{Embodied Understanding}
\label{sec:understanding}

We evaluate HWM-0-VL, which we fine-tune from
RynnBrain~1.1~\citep{rynnbrain11} on task-oriented data and public datasets.
\ReportFloatRef[Table]{tab:understanding} compares HWM-0-VL
with Cosmos3-Edge~4B~\citep{cosmos3} and five 2B models:
RynnBrain~\citep{rynnbrain}, RynnBrain~1.1~\citep{rynnbrain11},
SenseNova-SI-1.1~\citep{sensenovasi,sensenovasi11},
Cosmos-Reason2~\citep{cosmosreason2}, and Qwen3.5~\citep{qwen35}.

\input{table/understanding}

\paragraph{Task-Oriented Embodied Understanding.}
We evaluate object and scene recognition, subtask prediction, and process prediction using a task-oriented test set of 4,360 questions spanning 13 question types from AgiBot~\citep{agibotworld}, EgoSuite, ABC-130k, RoboDojo~\citep{robodojopaper}, EgoDex~\citep{egodex}, and AgileX. Spatial localization is evaluated on public benchmarks. All models receive the same question and current observation, with up to four preceding frames for temporal questions. We score arm identification by exact match after parsing the answer. A text-only language-model judge compares responses with reference answers, scoring gripper state as correct or incorrect and all remaining questions on a 0--5 scale. We rescale each score to 0--100 and average over all questions.
HWM-0-VL achieves the highest scores across all three categories, with an overall score of 79.26, compared with 51.78 for the strongest baseline, Qwen3.5, and 40.13 for RynnBrain 1.1.

\paragraph{General Embodied Understanding.}
We further evaluate HWM-0-VL on seven public benchmarks covering
spatial reasoning (MMSI~\citep{mmsibench}, MindCube~\citep{mindcube}, and EmbSpatial~\citep{embspatial}), spatial
understanding (RoboSpatial~\citep{robospatial}), and spatial grounding and affordance
localization (RefSpatial-Bench~\citep{roborefer}, Where2Place~\citep{robopoint}, and RoboAfford-Eval~\citep{roboafford}).
We follow the original RynnBrain evaluation protocols where
applicable and format RoboAfford-Eval coordinates as required by
the official script.
HWM-0-VL achieves the highest reported scores on RefSpatial-Bench,
Where2Place, RoboSpatial-VQA, and RoboSpatial-Overall, and ranks
second on MMSI, MindCube, RoboSpatial-Pointing, and RoboAfford-Eval.

\begin{figure}[ht]
    \centering
    \includegraphics[width=\linewidth]{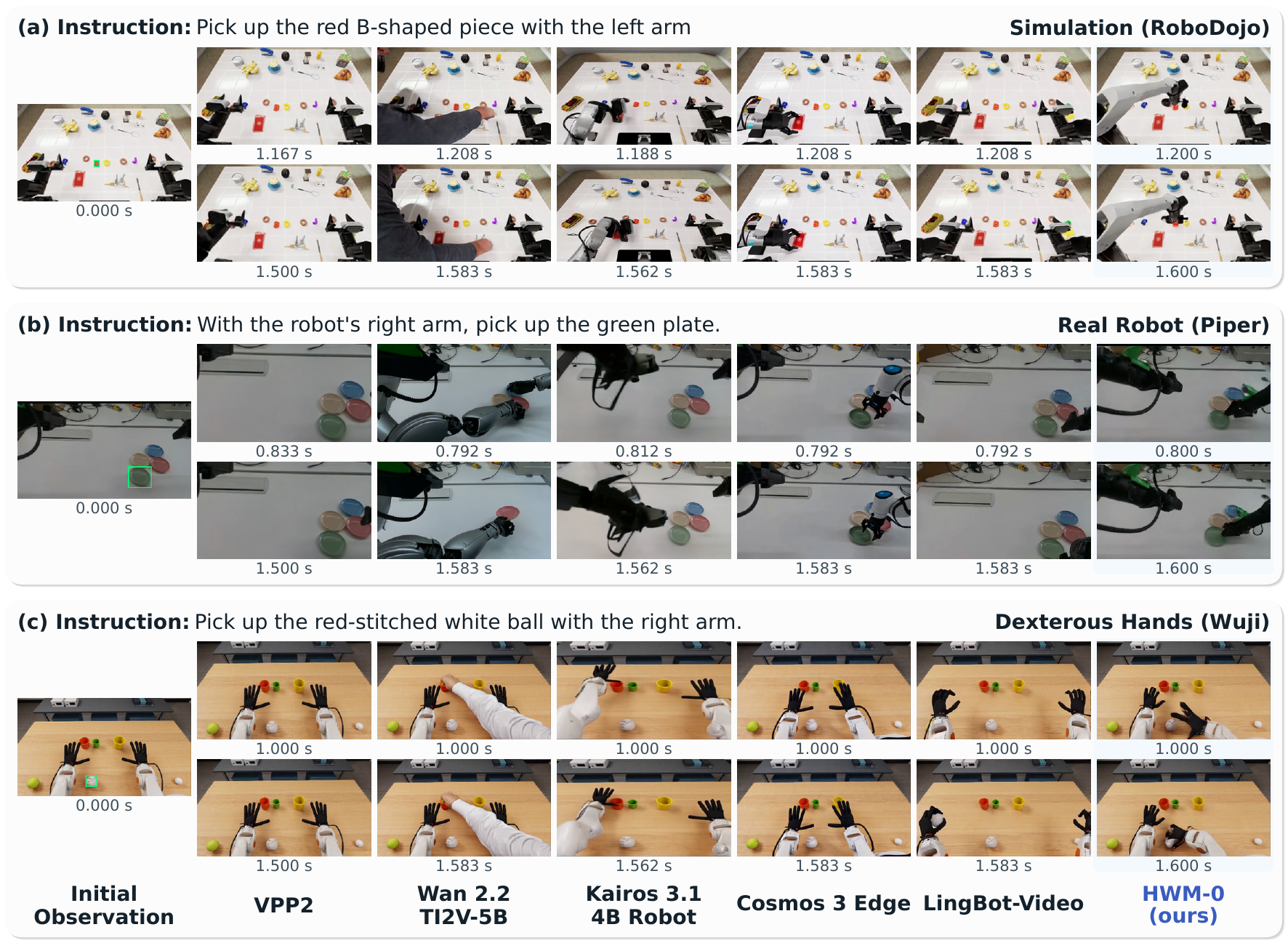}
    \caption{\textbf{Qualitative comparison of instruction-conditioned world prediction.}
    Video predictions conditioned on observations from simulated
    RoboDojo, real-robot AgileX, and Wuji dexterous-hand data.
    Each panel shows the input and two predicted frames per model
    from the first 1.6 seconds. The Wuji results use a separately
    fine-tuned HWM-0 variant.}
    \label{fig:physical_external_qualitative}
\end{figure}

\subsubsection{Instruction-Conditioned World Prediction}
\label{sec:world_prediction}

In embodied tasks, predicted videos are used to guide robot actions. Realism alone is therefore not enough: the prediction must show the interaction that the instruction asks for. For example, an arm can move naturally but reach for the wrong object. We evaluate whether generated videos follow the task instruction, rather than simply continuing the observed scene.

\paragraph{Evaluation Setup.}
We test instruction following with paired instructions (\ReportFloatRef[Figure]{fig:instructions}). Each scene has one initial observation and two instructions. The original instruction describes the recorded task. The edited instruction changes the target to another visible object. The edited case makes the test stricter: a model that only continues the observed scene may match the recorded task, but not the edited one.

The test set contains 90 scenes from three sources. With two instructions per scene, this gives 180 test cases per model. For the gripper subset, we evaluate the Stage~2 video checkpoint before unified world-action mid-training (Section~\ref{sec:training}). The gripper subset has 50 scenes: 30 from simulated RoboDojo episodes and 20 from real-world AgileX Piper recordings. In this subset, each instruction names the operation and the arm that performs it. If the new target is closer to the other arm, the edited instruction assigns the task to that arm instead.
The dexterous-hand subset has 40 scenes from the Wuji training split, recorded on a dual-arm platform with dexterous hands. This subset therefore measures instruction following on seen scenes, not generalization to new ones. It is evaluated with a separately fine-tuned HWM-0 variant. The ablation on VLM conditioning uses only the gripper subset.

We use Qwen-72B as a VLM judge to assess whether the predicted motion aligns with the specified operation, target object, and manipulating arm. Each prediction receives a binary score (0 or 1), with absent or incorrect motion counted as failure. Task completion is not required, as the evaluation focuses on instruction-conditioned motion prediction.

\input{table/world_prediction}

\paragraph{Comparison with Video Generators.}

We compare HWM-0 with five video generators on all three data sources: VPP2~\citep{vpp2}, Wan~2.2 TI2V-5B~\citep{wan22ti2v}, Kairos~3.1 4B Robot~\citep{kairos31}, Cosmos3-Edge~\citep{cosmos3}, and LingBot-Video~\citep{lingbotvideo}. Each baseline runs with its own inference settings. VPP2 generates 49 frames at 6~Hz from three views. Wan generates 121 frames at 24~Hz from a single view. Kairos generates 81 frames at 16~Hz from a single view. LingBot-Video runs at a resolution of $320\times192$. HWM-0 conditions video generation on HWM-0-VL. As shown in \ReportFloatRef[Table]{tab:physical_native_contact}, HWM-0 reaches an overall instruction-following accuracy of 90.56\%. This is 30.56 percentage points higher than the strongest baseline, Cosmos3-Edge.

The examples in \ReportFloatRef[Figure]{fig:physical_external_qualitative} highlight a common failure mode in instruction following: several video generators predict interactions with incorrect objects, whereas HWM-0 generates instruction-aligned interactions with the specified objects and arms.

\paragraph{Semantic Conditioning with Task-Oriented VLMs.}

\input{table/vlm_conditioning}

To examine how task-oriented embodied understanding contributes to semantic conditioning for world prediction, we compare three conditioning VLMs: Qwen3.5~\citep{qwen35}, RynnBrain~1.1~\citep{rynnbrain11}, and HWM-0-VL, which is fine-tuned from RynnBrain~1.1 for task-oriented embodied understanding. A separate video generator is trained with each VLM. All three generators use the same architecture, initialization, training data, and optimization settings, differing only in the conditioning VLM. Each model is evaluated on the same 100 RoboDojo and AgileX cases. The 1.6-second window spans nine frames at 5~Hz, including the conditioning frame.

As shown in \ReportFloatRef[Table]{tab:physical_offline_if}, all three models achieve similar accuracy on original instructions (94--96\%), but differ substantially on edited instructions. Accuracy on edited instructions increases from 60\% with Qwen3.5 to 70\% with RynnBrain~1.1 and 86\% with HWM-0-VL. These results suggest that task-oriented embodied understanding improves the ability to distinguish different intended interactions in the same physical scene.

\subsubsection{Instruction-Conditioned Action Execution}
\label{sec:unified_instruction}

We evaluate whether HWM-0 can translate task instructions
into robot actions and compose individual manipulation skills
into complete tasks in the DROID simulation setting of
InstructMove~\citep{instruct}.
We use the same DROID-post-trained HWM-0 checkpoint as in the RoboLab-120 and real-world DROID evaluations, rather than the mid-training checkpoint evaluated in Section~\ref{sec:one_model_oob}.
We consider multi-step pick-and-place tasks involving rigid
and articulated objects under two instruction settings:
subtask-level instructions specifying individual manipulation
goals and full-task instructions specifying the overall goal.
We report progress score (PS, 0--100), which measures partial
task completion, and success rate (SR, \%), which measures
the proportion of successfully completed trials.

\input{table/comparative_instruction}

As shown in \ReportFloatRef[Table]{tab:instruction_following_droid},
HWM-0 (7B) achieves a mean progress score of 35.3,
comparable to Cosmos3-Nano~\citep{cosmos3} (16B, 36.5)
and higher than Cosmos3-Edge~\citep{cosmos3} (4B, 26.8).
Under subtask-level instructions, HWM-0 achieves the highest
progress scores on both rigid (46.5) and articulated (36.2)
objects.

When switching from subtask-level to full-task instructions,
HWM-0's progress scores decrease from 46.5 to 32.7 for
rigid objects and from 36.2 to 25.9 for articulated objects.
Success rates remain low across all compared models.
These results highlight a gap between instruction-conditioned
skill execution and long-horizon task composition,
motivating our exploration of agent-guided execution
(Section~\ref{sec:agent_guided}).

%% file: figure/unified_instruction_side_by_side.tex
\begin{figure}[h]
\centering
\includegraphics[width=\linewidth]{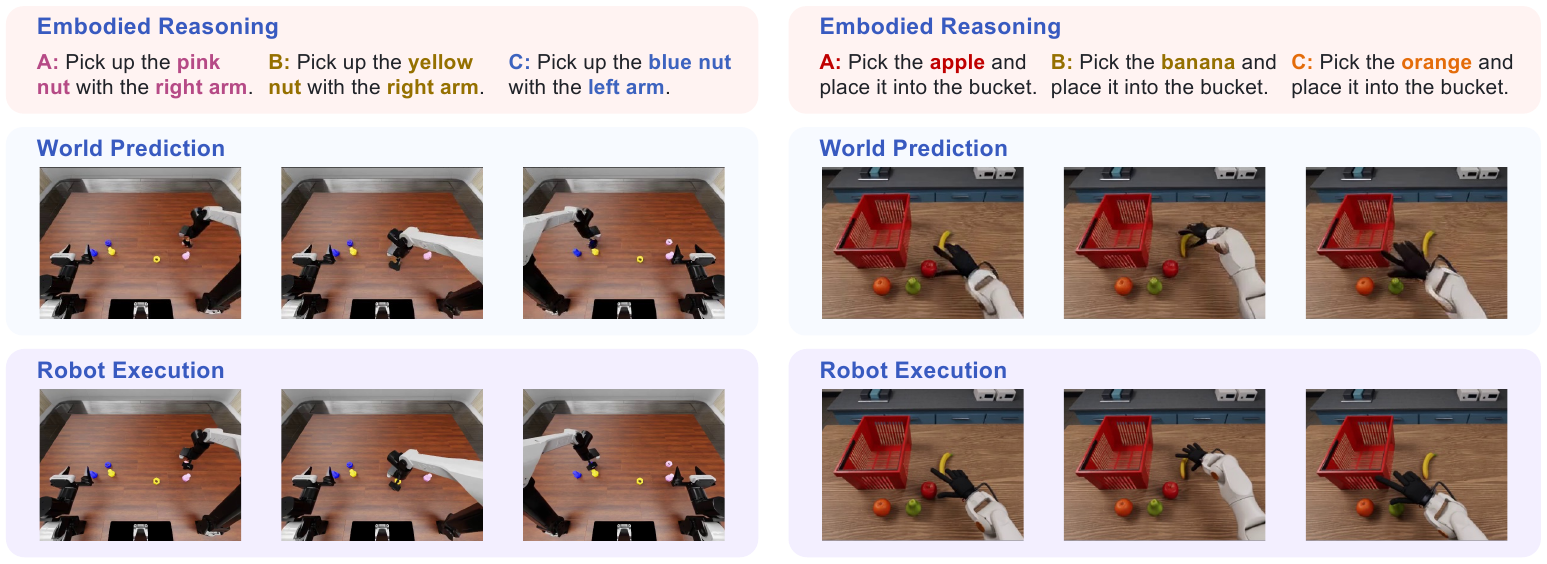}
\caption{\textbf{Same world, different intentions.} Given the same initial observation, we vary the task instruction to examine HWM-0's instruction-following capabilities.
The left example varies the target nut and the acting arm, while the right varies the target fruit. Across both examples, HWM-0 grounds its understanding, world predictions, and robot actions in the specified task intent.}
\label{fig:instructions}
\end{figure}

%% file: table/understanding.tex
\begin{table}[t]
\ReportTableCompact
\centering
\caption{\textbf{Embodied understanding evaluation.}
Bold and underlined values indicate the highest and second-highest distinct scores in each row, respectively. Overall pools all task-oriented evaluation samples. Cosmos3-Edge has 4B parameters; the other models are in the 2B size class. SenseNova-SI-1.1 uses InternVL3~\citep{internvl3}.}
\label{tab:understanding}

\begingroup
\setlength{\tabcolsep}{1.5pt}
\begin{tabular*}{\linewidth}{@{}l@{\hspace{3pt}}>{\columncolor{hwmTableOurs}}c@{\extracolsep{\fill}\hspace{3pt}}*{6}{c}@{}}
\toprule
\rowcolor{hwmTableHead}
\TableHead{Benchmark} &
\cellcolor{hwmTableOurs}\hspace*{0.7em}\TableHeadLines{HWM-0-VL}\hspace*{0.7em} &
\TableHeadLines{Qwen3.5\\2B} &
\TableHeadLines{RynnBrain\\-1.1~2B} &
\TableHeadLines{RynnBrain\\2B} &
\TableHeadLines{Cosmos3-\\Edge\\4B} &
\TableHeadLines{SenseNova-\\SI-1.1\\2B} &
\TableHeadLines{Cosmos-\\Reason2\\2B} \\
\TableFlushRule{\lightrulewidth}

\TableGroup{Task-oriented understanding} & & & & & & & \\
Overall & \textbf{79.26} & \underline{51.78} & 40.13 & 33.84 & 31.35 & 29.77 & 46.67 \\
Object \& Scene Recognition & \textbf{86.42} & \underline{51.34} & 44.90 & 32.84 & 25.91 & 31.03 & 44.63 \\
Subtask Prediction & \textbf{56.02} & \underline{38.81} & 31.13 & 23.90 & 26.86 & 21.19 & 31.55 \\
Process Prediction & \textbf{81.81} & \underline{56.48} & 39.64 & 37.94 & 36.89 & 31.73 & 53.29 \\
\TableFlushRule{\lightrulewidth}

\TableGroup{Public benchmarks} & & & & & & & \\
MMSI
  & \underline{38.4} & 28.3 & \textbf{40.5} & 34.1 & 32.3 & 34.2 & 27.8 \\
RoboSpatial-Pointing
  & \underline{61.21} & --- & 59.6 & \textbf{65.6} & --- & 0.0 & 11.5 \\
RoboSpatial-VQA
  & \textbf{67.98} & --- & 60.4 & 64.9 & --- & 24.8 & \underline{65.3} \\
RoboSpatial-Overall
  & \textbf{65.62} & 41.5 & 62.1 & \underline{65.2} & --- & 16.1 & 47.4 \\
MindCube
  & \underline{60.85} & 37.5 & \textbf{61.7} & 50.1 & --- & 41.8 & 33.7 \\
EmbSpatial
  & 73.85 & 67.7 & \underline{73.9} & \textbf{79.6} & --- & 63.0 & 65.6 \\
RefSpatial-Bench
  & \textbf{64.98} & 30.0 & \underline{58.5} & 52.7 & 48.4 & 5.6 & 23.6 \\
Where2Place
  & \textbf{74.08} & 17.23 & \underline{69.98} & 58.95 & 60.56 & 7.66 & 19.90 \\
RoboAfford-Eval
  & \underline{70.19} & 27.98 & 65.88 & 68.89 & \textbf{70.95} & 11.69 & 34.85 \\
\TableFlushRule{\heavyrulewidth}
\end{tabular*}
\endgroup
\end{table}

%% file: table/world_prediction.tex
\begin{table}[t]
\ReportTableStandard
\setlength{\tabcolsep}{4pt}
\caption{\textbf{Instruction following in world prediction.}
Overall accuracy is computed across all 180 cases. HWM-0 uses the Stage~2 video checkpoint for RoboDojo and AgileX; the Wuji cases use training-set scenes and a separately fine-tuned HWM-0 variant. In each column, the highest distinct accuracy is shown in bold and the second-highest is underlined; ties receive the same formatting.}
\label{tab:physical_native_contact}
\begin{ReportTableBlock}{.65\linewidth}
\begin{tabularx}{\linewidth}{Y*{4}{G{.135\linewidth}}}
    \toprule
    & & \multicolumn{3}{c}{\TableHead{Data source}} \\
    \cmidrule(lr){3-5}
    \TableHead{Model} & \TableHead{Overall} & \TableHead{RoboDojo} & \TableHead{AgileX} & \TableHead{Wuji} \\
    \midrule
    VPP2 & 46.67\% & 38.3\% & 60.0\% & 46.25\% \\
    Wan 2.2 TI2V-5B & 23.89\% & 0.0\% & \underline{75.0\%} & 16.25\% \\
    Kairos 3.1 4B Robot & 53.89\% & \underline{50.0\%} & \underline{75.0\%} & 46.25\% \\
    Cosmos3-Edge & \underline{60.00\%} & 43.3\% & 70.0\% & \underline{67.50\%} \\
    LingBot-Video & 36.67\% & 26.7\% & 40.0\% & 42.50\% \\
    \rowcolor{hwmTableOurs}\textbf{HWM-0} & \TableBest{90.56\%} & \TableBest{95.0\%} & \TableBest{82.5\%} & \TableBest{91.25\%} \\
    \TableFlushRule{\heavyrulewidth}
\end{tabularx}
\end{ReportTableBlock}
\end{table}

%% file: table/vlm_conditioning.tex
\begin{table}[htbp]
\ReportTableStandard
\setlength{\tabcolsep}{3pt}
\caption{\textbf{Instruction following under semantic conditioning with different VLMs.}
Generator checkpoints are trained separately.
Bold and underlining indicate the best and second-best
distinct accuracies in each column.}
\label{tab:physical_offline_if}

\begin{ReportTableBlock}{.68\linewidth}
\begin{tabularx}{\linewidth}{l*{5}{>{\centering\arraybackslash}X}}
\toprule
& &
\multicolumn{2}{c}{\TableHead{Data source}}
& \multicolumn{2}{c}{\TableHead{Instruction}} \\
\cmidrule(lr){3-4}
\cmidrule(lr){5-6}
\TableHead{VLM}
& \TableHead{Overall}
& \TableHead{RoboDojo}
& \TableHead{AgileX}
& \TableHead{Original}
& \TableHead{Edited} \\
\TableFlushRule{\lightrulewidth}
Qwen3.5 & 78.0\% & 75.0\% & \underline{82.5\%} & \TableBest{96.0\%} & 60.0\% \\
RynnBrain~1.1 & \underline{83.0\%} & \underline{80.0\%} & \TableBest{87.5\%} & \TableBest{96.0\%} & \underline{70.0\%} \\
\rowcolor{hwmTableOurs}
\textbf{HWM-0-VL} & \TableBest{90.0\%} & \TableBest{95.0\%} & \underline{82.5\%} & \underline{94.0\%} & \TableBest{86.0\%} \\
\TableFlushRule{\heavyrulewidth}
\end{tabularx}
\end{ReportTableBlock}
\end{table}

%% file: table/comparative_instruction.tex
\begin{table}[t]
\ReportTableStandard
\setlength{\tabcolsep}{3pt}
\caption{\textbf{Compositional instruction following in DROID simulation.}
Cells report progress score (PS, gray; 0--100) /
success rate (SR, black; \%).
Mean weights the four settings equally.
Bold and underlining indicate the best and second-best
distinct nonzero values for each metric.}
\label{tab:instruction_following_droid}
\begin{tabularx}{\linewidth}{lG{.085\ReportTableWidth}*{5}{>{\centering\arraybackslash}X}}
\toprule
& &
\multicolumn{2}{c}{\TableHead{Rigid objects}}
& \multicolumn{2}{c}{\TableHead{Articulated objects}}
& \\
\cmidrule(lr){3-4}
\cmidrule(lr){5-6}
\TableHead{Policy}
& \TableHead{Size}
& \TableHead{Subtask}
& \TableHead{Full task}
& \TableHead{Subtask}
& \TableHead{Full task}
& \TableHead{Mean} \\
\TableFlushRule{\lightrulewidth}
DreamZero & 14B & \IFCell{20.2}{0} & \IFCell{12.3}{0} & \IFCell{16.1}{0} & \IFCell{10.2}{0} & \IFCell{14.7}{0.0} \\
GR00T 1.7 & 3.1B & \IFCell{30.7}{0} & \IFCell{14.2}{0} & \IFCell{13.6}{0} & \IFCell{13.4}{0} & \IFCell{18.0}{0.0} \\
MolmoAct2 & 5.4B & \IFCell{33.7}{2} & \IFCell{\TableBest{33.2}}{\underline{4}} & \IFCell{18.0}{0} & \IFCell{15.0}{0} & \IFCell{25.0}{1.5} \\
$\pi_{0.5}$ & 3.3B & \IFCell{38.3}{\underline{12}} & \IFCell{30.5}{\underline{4}} & \IFCell{31.0}{\TableBest{6}} & \IFCell{21.3}{\underline{2}} & \IFCell{30.3}{6.0} \\
Cosmos3-Edge & 4B & \IFCell{31.5}{6} & \IFCell{22.8}{2} & \IFCell{26.3}{0} & \IFCell{\underline{26.4}}{0} & \IFCell{26.8}{2.0} \\
Cosmos3-Nano & 16B & \IFCell{\underline{43.2}}{10} & \IFCell{\TableBest{33.2}}{\underline{4}} & \IFCell{\underline{35.9}}{\underline{4}} & \IFCell{\TableBest{33.8}}{\TableBest{12}} & \IFCell{\TableBest{36.5}}{\TableBest{7.5}} \\
\rowcolor{hwmTableOurs}
\textbf{HWM-0} & 7B & \IFCell{\TableBest{46.5}}{\TableBest{18}} & \IFCell{\underline{32.7}}{\TableBest{6}} & \IFCell{\TableBest{36.2}}{2} & \IFCell{25.9}{0} & \IFCell{\underline{35.3}}{\underline{6.5}} \\
\TableFlushRule{\heavyrulewidth}
\end{tabularx}
\end{table}

%% file: sections/real_robot.tex
\subsection{Robot Execution and Capability Extension}
\label{sec:physical}

We assess HWM-0's generalist manipulation on a standard robot platform, then explore two extensions: adapting the model for dexterous manipulation and composing it with an agent for complex task execution.

For real-world deployment, HWM-0 supports a fast one-pass mode and an iterative mode for precision-sensitive manipulation (Appendix~\ref{sec:inference_recipe}).

\input{figure/droid_task_figure}

\subsubsection{Generalist Manipulation}
\label{sec:droid_real}

We evaluate HWM-0 on eight real-world manipulation tasks in a shared DROID~\citep{droid} setting, comprising one reference task (Marker to Mug), four atomic tasks involving individual manipulation goals, and three compositional tasks requiring multiple object placements or ordered operations.

We use the same DROID-post-trained HWM-0 checkpoint as in the RoboLab-120 and InstructMove policy comparisons (Sections~\ref{sec:environment_generalization} and~\ref{sec:unified_instruction}), and compare it against publicly available DROID checkpoints of $\pi_{0.5}$~\citep{pi05}, MolmoAct2~\citep{molmoact2}, GR00T~1.7~\citep{gr00tn1,gr00t17}, and Cosmos3-Edge~\citep{cosmos3}.
All models are evaluated using the same ten initial layouts per task. Progress score (PS) measures partial task completion based on predefined milestones, while success rate (SR) measures the proportion of trials completed within the time limit.

As shown in \ReportFloatRef[Figure]{fig:droid_task_profile}, HWM-0 achieves the highest mean PS of 75.75\%, surpassing the next-best model, GR00T~1.7 (67.39\%), by 8.36 percentage points, while achieving a competitive SR of 35.00\% (28/80) compared with GR00T~1.7 (37.50\%, 30/80).
Performance varies substantially with task composition: HWM-0 succeeds in 19 of 40 atomic trials but only 4 of 30 compositional trials. On Object Sorting, it achieves 72\% PS despite completing no trials successfully.
These results demonstrate competitive real-world manipulation capabilities while revealing a gap between individual skill execution and reliable task composition.

\subsubsection{Adaptation to Dexterous Manipulation}
\label{sec:dexterous_real}

Beyond gripper-based manipulation, we evaluate HWM-0's adaptation to dexterous manipulation on a bimanual platform with two 7-DoF arms and two 20-DoF hands, controlled through joint angle targets.
We fine-tune HWM-0 separately for ironing and folding, clothes hanging, and light bulb installation, using 3--6 hours of teleoperated demonstrations per task.
We evaluate ten trials per task under standard and varied conditions, with variations in garment instances, scene configurations, or bulb sizes.
PS measures partial task progress, while success requires completing all stages.

\input{figure/dexterous}
\input{table/dexterous}

Across 60 trials, the adapted policies achieve a mean PS of 84.50\% and an SR of 65.00\% (39/60), completing 16 of 20 ironing and folding trials, 17 of 20 clothes hanging trials, and 6 of 20 bulb installation trials. The results show that HWM-0 can adapt to dexterous tasks involving deformable objects, sustained contact, and bimanual coordination. The lower SR for bulb installation highlights the challenge of precise contact-rich manipulation. \ReportFloatRef[Table]{tab:dexterous_real} gives per-condition results; \ReportFloatRef[Figure]{fig:physical} shows examples.

\subsubsection{Agent-Guided Execution}
\label{sec:agent_guided}

The preceding experiments reveal a gap between instruction-conditioned skill execution and the ability to complete complex tasks.
Rather than learning a separate policy for each such task, we investigate whether the manipulation capabilities acquired through unified world-action mid-training can be composed through external reasoning and planning.
We evaluate HWM-Agent, introduced in Section~\ref{sec:downstream_adaptation}, which uses natural-language subtask instructions to connect an external agent with HWM-0.

\paragraph{Quantitative evaluation on RoboDojo.}
We select six tasks from RoboDojo spanning long-horizon manipulation, memory-dependent execution, and open-ended reasoning.
Both direct and agent-guided execution use the same HWM-0 Stage~3 mid-training checkpoint without task-specific post-training.
The direct policy receives the full-task instruction; the agent selects and updates subtask instructions using visual feedback.

\input{table/agnet_result}

As shown in \ReportFloatRef[Table]{tab:agent}, agent guidance improves performance on all six tasks, increasing the mean progress score from 24.22 to 59.53 and the mean success rate from 13.67\% to 48.37\%.

The largest gains occur on memory-dependent tasks, where success rates increase from 16\% to 76\% on Cover Blocks and from 26\% to 70\% on Match and Pick from Conveyor.
The agent also enables tasks requiring reasoning beyond physical manipulation, increasing Solve Equation success from 0\% to 22\%.

These results show that the manipulation capabilities learned by HWM-0 can support more complex task execution through external planning without updating the policy.
However, agent guidance does not eliminate execution failures and introduces additional inference cost, with an average consumption of 0.21 million agent tokens per episode.

\paragraph{Real-world demonstrations.}
We further demonstrate HWM-Agent on two physical tasks that require different forms of high-level reasoning (\ReportFloatRef[Figure]{fig:agent}).
In object organization, the agent determines object groupings and their destinations based on semantic categories.
In tic-tac-toe, the agent reasons over the board state and selects the next move.
In both tasks, HWM-0 executes the resulting natural-language subtask instructions through physical manipulation.

\begin{figure}[!t]
    \centering
    \includegraphics[width=\linewidth]{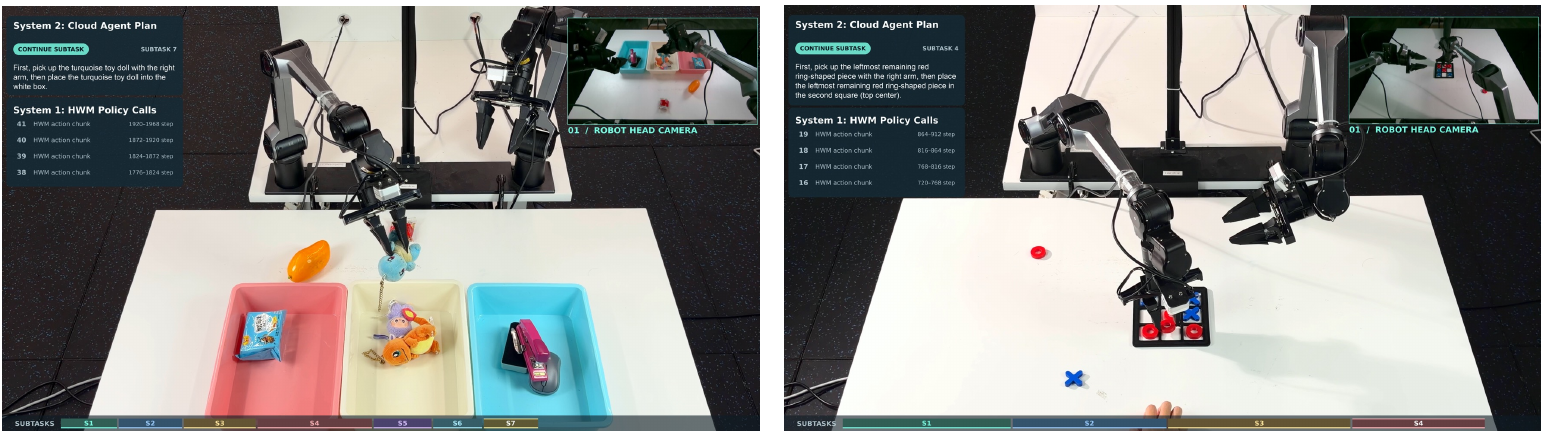}
    \caption{\textbf{Agent-guided physical execution.}
    An external agent performs high-level reasoning and task planning, while HWM-0 executes the resulting natural-language subtask instructions.
    \textbf{(Left)} Object organization: the agent groups objects by semantic category and specifies their destinations.
    \textbf{(Right)} Tic-tac-toe: the agent reasons over the board state and selects the next move. In both tasks, HWM-0 performs the corresponding pick-and-place operations.}
    \label{fig:agent}
\end{figure}

These demonstrations illustrate how a shared instruction-conditioned manipulation interface allows HWM-0 to support different task-level reasoning processes through system composition.

%% file: figure/droid_task_figure.tex
\begin{figure}[!htb]
    \centering
    \adjustbox{
        max width=\linewidth,
        max totalheight=0.65\textheight
    }{
        \includegraphics{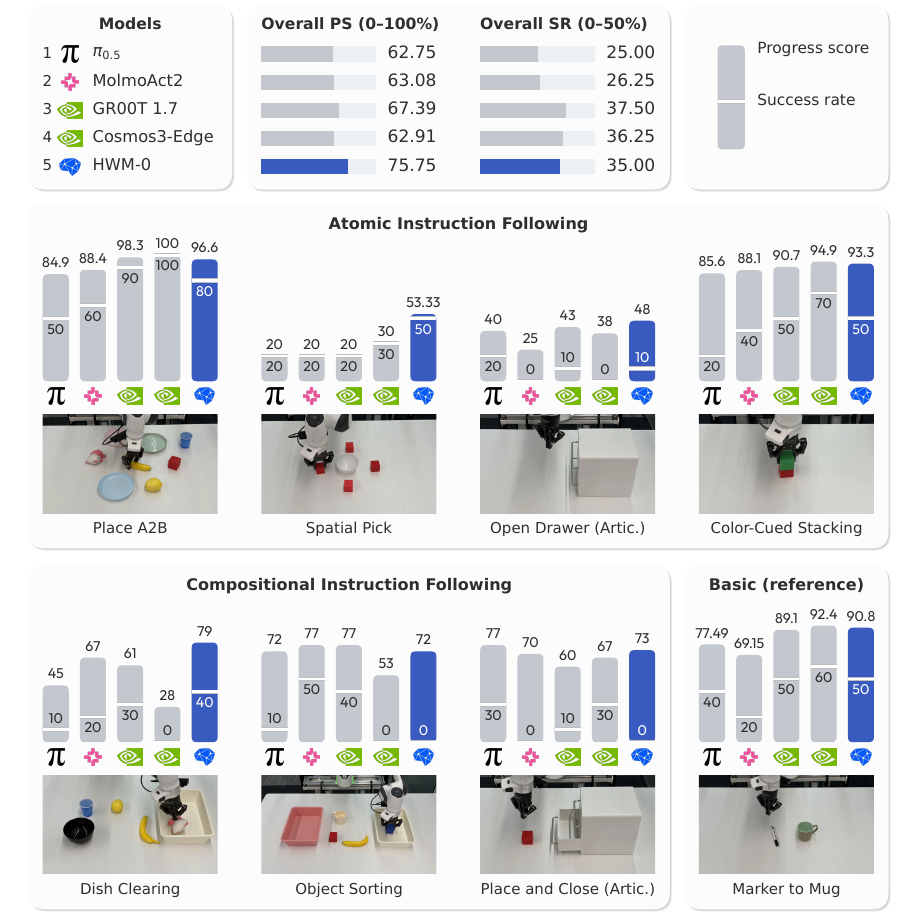}
    }
    \caption{\textbf{Real-world performance in the DROID setting.}
    Bars indicate progress scores (PS), and horizontal markers
    indicate success rates (SR). Overall scores are unweighted
    means across eight tasks.
    Artic.\ denotes articulated object manipulation.}
    \label{fig:droid_task_profile}
\end{figure}

%% file: figure/dexterous.tex
\begin{figure}[t]
  \centering
  \adjustbox{max width=\linewidth}{%
  \includegraphics{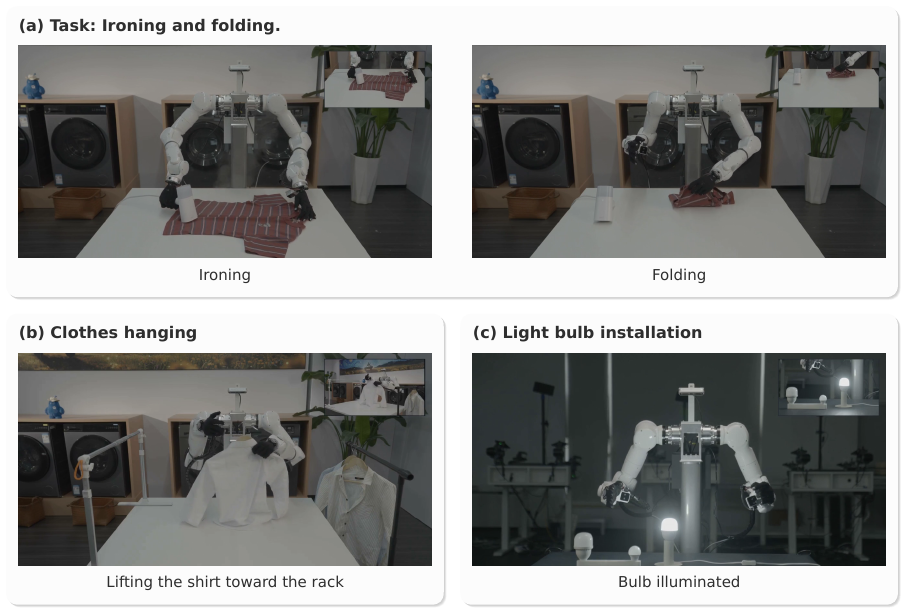}%
  }
\caption{\textbf{Real-world dexterous manipulation with HWM-0.}
Representative executions on a bimanual robot with two 7-DoF arms and two 20-DoF hands:
\textbf{(a)} ironing and folding a garment in one continuous trial,
\textbf{(b)} inserting a hanger into a shirt and lifting it toward a rack, and
\textbf{(c)} screwing a light bulb into a socket and turning on the switch to illuminate it.}
\label{fig:physical}
\end{figure}

%% file: table/dexterous.tex
\begin{table}[t]
\ReportTableStandard
\setlength{\tabcolsep}{3pt}
\caption{\textbf{Real-world dexterous manipulation with HWM-0.}
Each task uses 3--6 hours of teleoperated demonstrations
for fine-tuning, with ten evaluation trials per condition.
Progress score (PS) and success rate (SR) are reported
as percentages.}
\label{tab:dexterous_real}

\begin{tabularx}{\linewidth}{lc*{6}{>{\centering\arraybackslash}X}}
\toprule
\multirow{2}{*}{\TableHead{Task}}
& \multirow{2}{*}{\TableHead{Data (h)}}
& \multicolumn{2}{c}{\TableHead{Standard}}
& \multicolumn{2}{c}{\TableHead{Varied}}
& \multicolumn{2}{c}{\TableHead{Overall}} \\
\cmidrule(lr){3-4}
\cmidrule(lr){5-6}
\cmidrule(lr){7-8}
& & \TableHead{PS} & \TableHead{SR}
& \TableHead{PS} & \TableHead{SR}
& \TableHead{PS} & \TableHead{SR} \\
\TableFlushRule{\lightrulewidth}
Ironing and folding & 3 & 98.33 & 90.00 & 85.00 & 70.00 & 91.67 & 80.00 \\
Clothes hanging & 6 & 93.33 & 80.00 & 98.33 & 90.00 & 95.83 & 85.00 \\
Bulb installation & 6 & 72.00 & 40.00 & 60.00 & 20.00 & 66.00 & 30.00 \\
\TableFlushRule{.55pt}
\textbf{Average} & -- & \textbf{87.89} & \textbf{70.00} & \textbf{81.11} & \textbf{60.00} & \textbf{84.50} & \textbf{65.00} \\
\TableFlushRule{\heavyrulewidth}
\end{tabularx}
\end{table}

%% file: table/agnet_result.tex
\begin{table}[th]
\ReportTableStandard
\setlength{\tabcolsep}{3pt}

\caption{\textbf{Direct versus agent-guided execution on RoboDojo.}
Both configurations use the same HWM-0 mid-training checkpoint
without task-specific post-training.
We report success rate (SR, \%), progress score (PS, 0--100),
and mean agent token usage (millions per episode).
Average weights the six tasks equally.}
\label{tab:agent}

\begin{tabularx}{\linewidth}{lY*{4}{>{\raggedleft\arraybackslash}p{.095\ReportTableWidth}}%
    G{.12\ReportTableWidth}}
\toprule
\rowcolor{hwmTableHead}
& & \multicolumn{2}{c}{\TableHead{HWM-0 (Direct)}}
& \multicolumn{3}{c}{\TableHead{Agent + HWM-0}} \\
\cmidrule(lr){3-4}
\cmidrule(lr){5-7}
\rowcolor{hwmTableHead}
\TableHead{Category} & \TableHead{Task}
& \TableHead{SR} & \TableHead{PS}
& \TableHead{SR} & \TableHead{PS}
& \TableHead{Tokens (M)} \\
\midrule
\multirow{2}{*}{Long-horizon}
& Classify Objects
& 0.00 & 7.80
& \textbf{36.00} & \textbf{49.60} & 0.38 \\
& Organize Table
& 6.00 & 51.00
& \textbf{22.20} & \textbf{69.40} & 0.32 \\
\midrule
\multirow{2}{*}{Memory}
& Cover Blocks
& 16.00 & 18.90
& \textbf{76.00} & \textbf{79.40} & 0.20 \\
& Match and Pick from Conveyor
& 26.00 & 26.00
& \textbf{70.00} & \textbf{70.00} & 0.16 \\
\midrule
\multirow{2}{*}{Open}
& Stack Blocks by Language
& 34.00 & 41.60
& \textbf{64.00} & \textbf{66.80} & 0.10 \\
& Solve Equation
& 0.00 & 0.00
& \textbf{22.00} & \textbf{22.00} & 0.08 \\
\midrule[.55pt]
\multicolumn{2}{l}{\textbf{Average}}
& 13.67 & 24.22
& \textbf{48.37} & \textbf{59.53} & 0.21 \\
\multicolumn{2}{l}{Improvement}
& -- & --
& \textcolor{hwmblue}{+34.70}
& \textcolor{hwmblue}{+35.32}
& -- \\
\bottomrule
\end{tabularx}
\end{table}

%% file: sections/conclusion.tex
\section{Conclusion and Future Work}

HWM-0 demonstrates how unified world modeling can turn diverse world experience into generalist robot capabilities. By learning task semantics, visual dynamics, and shared actions within a unified framework, HWM-0 acquires capabilities that transfer across tasks and embodiments. Increasing egocentric experience improves action prediction and robot execution without expanding the robot dataset. Task-oriented embodied understanding helps ground predicted interactions in task intent, providing an interface for composing learned manipulation skills. Together with embodiment-specific adaptation, these capabilities support unified world modeling as a scalable foundation for acquiring, transferring, and extending robot capabilities.

Despite these advances, several challenges remain on the path toward generalist robots.

\HWMLeadIn{Unified multimodal modeling.}
HWM-0 integrates language, video, and action within a unified architecture, yet their underlying generative paradigms remain different: language is modeled autoregressively, while video and action are modeled through diffusion. Exploring a common generative framework could enable deeper representation sharing, more integrated learning, and more efficient inference across modalities.

\HWMLeadIn{Cross-embodiment learning.} Our shared action representation provides a common basis for learning across embodiments, but end-effector poses and opening alone cannot fully capture complex physical interactions. Extending cross-embodiment learning to dexterous hands and humanoids calls for richer representations of articulation, contact, and whole-body coordination, while preserving the embodiment-specific information required for precise control.

\HWMLeadIn{Learning through interaction.}
Large-scale multimodal pretraining provides broad robot capabilities, but further progress requires learning through interaction.
The success of large-scale reinforcement learning in language models suggests a similar path for embodied intelligence. We aim to extend this paradigm to unified models of language, vision, and action.
Recent advances in generative AI could enable the construction of diverse simulated environments for massively parallel interaction.
Feedback from policy execution can then guide environment generation, creating a closed loop in which environments and policies improve together.

%% file: sections/authors.tex
\section*{Contributors and Acknowledgments}

\textbf{Core Contributors}
\begin{itemize}[leftmargin=1.2em, itemsep=2pt, topsep=3pt, parsep=0pt]
    \item \textbf{World-Action Learning:}
    Xinjiang Wang, Zhihao Sun, Yuhan Guo, Haoyi Jiang.

    \item \textbf{Embodied Understanding and Generation:}
    Xia Chen, Yu Zhong.

    \item \textbf{Post-Training and Evaluation:}
    Taojun Ding, Wenhao Hu, Xinjiang Wang, Zhihao Sun, Wenkang Hu.

    \item \textbf{Data, Robotics, and Agent Systems:}
    Tingyang Xiao, Wei Feng, Jiawei Li, Yiwei Jin.
\end{itemize}

\textbf{Contributors:}
Sicheng Yu, Mengao Zhao, Ziang Li, Chaodong Huang, Hongyu Xie,
Mengchen Ma, Zihao Chen, Zhengmao Sun, Kun Wu,
Haoran Wang, Jinchuan Zhang, Sen Wang, Xinjie Wang.

\textbf{Project Leader:} Liu Liu.

\textbf{Corresponding Author:}
Zhizhong Su (\texttt{zhizhong.su@horizon.auto}).

\textbf{Advisors:} Wei Xu, Ruigang Yang.

\textbf{Acknowledgments:}
We thank Shanghai Jiao Tong University (SJTU) and Neowa
for their collaboration on HWM-0, and Prof. Zuxuan Wu
and Prof. Xinggang Wang for their support.

%% file: sections/appendix.tex
\input{sections/appendix_data_annotation}
\input{sections/appendix_understanding}
\input{sections/appendix_video_generation}
\input{sections/appendix_midtraining}

\input{sections/appendix_benchmark_protocols}

\input{sections/appendix_real_robot}

%% file: sections/appendix_data_annotation.tex
\clearpage
\section{Data Processing and Annotation Protocols}
\label{sec:data_annotation_protocols}
This appendix describes how we process the human egocentric recordings and real-robot demonstrations discussed in Section~\ref{sec:data_processing_annotation}. \ReportFloatRef[Figure]{fig:data_processing} follows a recording from source screening to export. The checks and camera views available at each step depend on the source.

\subsection{Physical Data Processing}
\label{sec:annotation_source_checks}

\HWMLeadIn{Synchronization and clip selection.} We align available RGB streams, proprioceptive joint states, and 3D poses on a common nanosecond timeline and rectify fisheye or omnidirectional views where needed. For long egocentric recordings, we assess visual clarity and motion using video quality assessment and dense optical flow. Open-vocabulary or dedicated hand--object detectors, linked by multi-object tracking, estimate hand visibility in each frame. We extract $5\text{--}120\,\text{s}$ manipulation intervals with stable visibility of both hands, allowing separate temporal tolerances for brief hand occlusions and multi-person interference. For robot teleoperation, we reject corrupted streams, static trajectories, and failed executions.

\HWMLeadIn{Spatial trajectory checks.} Where native 3D hand skeletons and visual-inertial odometry (VIO) head poses are available, we map the skeletons to a common 21-joint representation. We project left- and right-hand keypoints into rectified camera views and match them to temporally smoothed 2D hand detections using bipartite matching. To pass, a frame must meet the bounding-box overlap (intersection-over-union), keypoint containment, and centroid deviation criteria. Disagreement can indicate extrinsic miscalibration, VIO drift, or swapped hand identities.

\HWMLeadIn{Temporal trajectory checks.} We check for monotonic timestamps and inspect the velocity, acceleration, and jerk of world-frame wrist and head tracks. We combine physical limits with local rolling-window median absolute deviation (MAD) tests and a three-frame \emph{jump-return} detector for isolated pose spikes. Clips that pass the checks available for their source proceed to annotation. Diagnostics from rejected clips can guide adapter recalibration or re-segmentation.

\subsection{Embodied Vision-Language Annotation}
\label{sec:annotation_video_protocol}

\HWMLeadIn{Spatiotemporal and multi-view inputs.} A configurable base interval (e.g., $1\,\mathrm{Hz}$) provides coverage across the episode. Where calibrated gripper-opening signals are available, changes between samples can trigger denser sampling from the native stream (e.g., $10\,\mathrm{Hz}$) near a possible contact transition. Source-provided segment boundaries can guide allocation to short intervals. The model's input budget limits the final selection, so brief events may fall between samples. We tile the retained frames in chronological grids (e.g., five columns) rather than submitting each frame as a separate image.

For multi-camera recordings, we align the left and right wrist views to each primary-view timestamp and combine the three views in a tile. The primary view (external or head-mounted) preserves scene layout and object identity; wrist close-ups help resolve contact, insertion alignment, finger closure, and which arm acts. Each tile carries its frame index and episode-relative timestamp and, when calibrated values exist, normalized left and right gripper openings in $[0,1]$. These values are cues for grasp or release, not evidence of contact by themselves.

\HWMLeadIn{Episode-level annotation.} The visual grids, global task information, and controlled atomic action definitions form the prompts for parallel VLM annotation (e.g., with models from the GPT, Gemini, and Qwen series). An episode record includes the task instruction, bilingual scene summary, environment category, illumination, support surfaces, and camera stability and motion. The object catalog gives each task-relevant object one identity across views and subtasks, with its category, color, material, transparency, deformability, initial state and location, and bilingual referring descriptions. Wrist close-ups refer to the same catalog entries as the primary view.

\HWMLeadIn{Subtask-level annotation.} The annotator can fill the structured JSON schema in one pass or first fix the boundaries and then add semantics. Subtasks form a contiguous, non-overlapping partition of the episode. Place an interior boundary at the earliest sampled frame with reliable evidence of a new main operation or explicit idle state. For example, acquisition and destination-directed relocation are separate even if the grasp persists (\ReportFloatRef[Figure]{fig:annotation_demo}); pushing is distinct from picking and placing. Approach, grip adjustment, stabilization, release, and withdrawal can remain phases of the same operation. Stationary pre-grasp waiting counts as idle only if it lasts more than $2\,\mathrm{s}$.

\begin{figure*}[t]
    \centering
    \includegraphics[width=\linewidth]{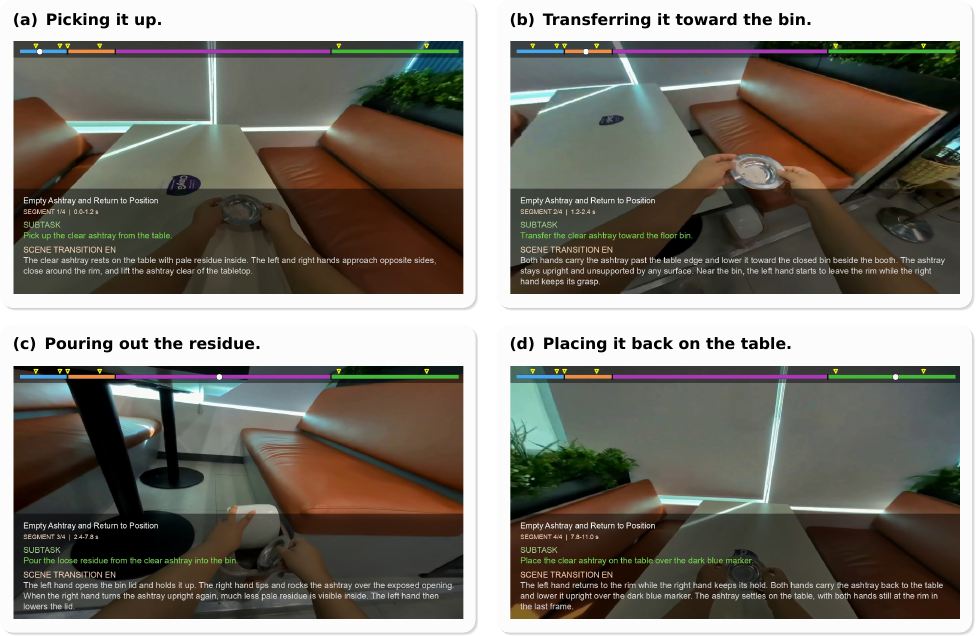}
    \caption{\textbf{Qualitative example of structured annotation for a human egocentric episode.} Panels (a)--(d) show four successive subtasks as a person empties an ashtray and returns it to its original position. Each panel shows the subtask's position on the episode timeline, an imperative instruction, and a description of the observed scene transition.}
    \label{fig:annotation_demo}
\end{figure*}

\HWMLeadIn{Record actions and hand roles.} For each interval, record its native frame and nanosecond boundaries, atomic action label, imperative caption and paraphrases, manipulated and target objects with initial spatial locations, object state changes, and interaction keyframe anchors. Bind each participating hand to its object and role: the \emph{primary manipulator} drives the operation, a \emph{co-manipulator} coordinates or stabilizes a target, and a \emph{passive holder} maintains a grasp without driving the transition. These assignments distinguish, for example, pouring residue with one hand from holding the lid open with the other.

\label{sec:annotation_keyframe_protocol}
\HWMLeadIn{Keyframe selection.} Select the earliest retained frame showing a stable grasp by each effector assigned to grasp an object. Proximity or touch alone does not qualify. If no sample qualifies, select no grasp keyframe; pure pushing and idle intervals have no grasp-based anchors. A second anchor is possible only if it is in the same subtask, at least $0.2\,\mathrm{s}$ after the first, and shows a salient action-induced change in object position, pose, or physical state while the required grasps remain intact.

\HWMLeadIn{Keyframe-level annotation and grounding.} Map each anchor to its native frame index and nanosecond timestamp. Retrieve the primary image and composite synchronized wrist views when available. Describe only what is visible at that instant, without inferring changes from neighboring frames. Each record contains four fields:
\begin{enumerate}
    \item \textbf{Scene and operation caption.} Describe the static background layout, the foreground effector--object arrangement and visible attributes, and the current manipulation or contact state.
    \item \textbf{Environmental context.} Record lighting direction, shadows and glare, viewpoint geometry, and the appearance and clutter of the background.
    \item \textbf{Per-effector interaction.} For each hand, record its role, gripper morphology and closure, the controlled object's size, orientation, shape, color, and material, its relative position, and visible contact effects such as support, compression, or deformation.
    \item \textbf{Object grounding.} For each distinct visible object in the primary view, including tools, containers, and background objects outside the manipulation, record a description, a tight normalized 2D bounding box, and the object's center coordinates.
\end{enumerate}

\subsection{Quality Assurance and Export}
\label{sec:annotation_validation_protocol}

\HWMLeadIn{Structural validation.} Verify that subtask intervals cover the full episode without gaps or overlaps and that nanosecond timestamps increase strictly. All subtask object references must resolve to the episode catalog, labels must belong to their controlled vocabularies, and normalized coordinates for boxes, points, and projected trajectories must lie within their allowed bounds. A structural violation triggers an automated retry or excludes the episode from export.

\HWMLeadIn{Semantic verification.} After structural validation, a separate, stronger VLM reviews a sample drawn across embodiments, tasks, and languages. Its review prompt uses grids that retain the first and last included source frames of each subtask. The reviewer checks action labels, manipulated and target objects, and spatial relations against the visible evidence and flags unsupported claims. It also flags a missing independent operation if that operation is visibly under way more than $2\,\mathrm{s}$ from both interval edges. This tolerance defines when to flag an omission; it does not bound timestamp error.

\HWMLeadIn{Correction and export.} Structural failures and confirmed audit findings guide targeted correction or re-annotation; recurring findings inform prompt refinement. We export structured episode annotations as JSON. Each record links the source video identifier and timestamps to episode context, the object catalog, subtask intervals and captions, and keyframe captions and grounding when available.

\FloatBarrier

%% file: sections/appendix_understanding.tex
\clearpage
\section{Embodied Understanding}
\label{sec:vl_supervision_details}

\subsection{Supervision and Training}
\HWMLeadIn{Multi-level supervision.}
In an AgiBot demonstration of \emph{Pack the permanent magnet ingot}, the right gripper picks up the ingot in frames 0--81 and places it in a foam tray in frames 82--277.
At frame 54, the keyframe annotation describes the grasp. The enclosing segment supplies the action instruction and the outcome, including changes that may only become visible later.

\par\smallskip\begingroup\centering
\small
\begin{tabular*}{\linewidth}{@{\extracolsep{\fill}}l p{.72\linewidth}@{}}
\toprule
\HWMLeadIn{Supervision} & \HWMLeadIn{Example targets for frame 54 (abridged)} \\
\midrule
Gripper state & The right gripper is closed and holding an object. \\
Object recognition & The right gripper holds a rectangular metal ingot. \\
Subtask instruction & Use the right gripper to pick up the brown ingot from the table. \\
Interaction outcome & The ingot lifts clear of the table and remains in the right gripper. \\
Unchanged objects & The foam tray stays in place and the left gripper remains open and empty. \\
\bottomrule
\end{tabular*}
\par\endgroup\smallskip

\HWMLeadIn{Training mixture.}
We draw 80\% of training examples from six demonstration datasets and the remaining 20\% from public data.
Within each demonstration dataset, we sample uniformly among available supervision categories, then select an eligible frame and a question for that frame.

\par\smallskip\begingroup\centering
\small
\begin{tabular*}{\linewidth}{@{\extracolsep{\fill}}l*{6}{c}@{}}
\toprule
\HWMLeadIn{Demonstration source} & EgoSuite & AgiBot & RoboDojo & EgoDex & ABC-130k & AgileX \\
\midrule
Share of all draws (\%) & 34.38 & 14.24 & 13.36 & 11.17 & 6.60 & 0.25 \\
\bottomrule
\end{tabular*}
\par\endgroup\smallskip

\noindent\HWMLeadIn{Subtask sampling.}
We sample frames immediately before, immediately after, or away from annotated subtask transitions with equal probability.
The input includes up to four earlier frames in chronological order. For subtask prediction, we enable semantic memory with a probability of 0.1.

\smallskip
\noindent\HWMLeadIn{Optimization.}
We fine-tune RynnBrain~1.1~2B on 64 GPUs using AdamW with $\beta_1=0.9$, $\beta_2=0.95$ and zero weight decay.
We warm up for 2,000 steps to $2\times10^{-6}$ for the vision encoder and $10^{-5}$ for all other parameters, then apply cosine decay.

\subsection{Task-Oriented Evaluation}
The 4,360 questions span 13 types across object and scene recognition (1,552), subtask prediction (708), and process prediction (2,100). We evaluate spatial localization separately on public benchmarks.

\smallskip
\noindent\HWMLeadIn{Scoring.}
We score arm identification by exact match after parsing the answer.
A text-only judge compares responses with reference answers, scoring gripper state as correct or incorrect and all remaining questions on a 0--5 scale.
We rescale each score to 0--100 and average over all questions.

\clearpage
\subsection{Prompt Templates}
\label{sec:vl_training_prompts}
\begingroup
\definecolor{PTBlue}{HTML}{3959C0}
\definecolor{PTBluePaper}{HTML}{F6F8FF}
\definecolor{PTSlot}{HTML}{E7E7E7}
\setlength{\parindent}{0pt}
\setlength{\parskip}{0pt}
\normalfont\small\color{black}
\newcommand{\ptfield}[1]{\begingroup\setlength{\fboxsep}{.6pt}%
  \colorbox{PTSlot}{\color{black}\footnotesize\ttfamily\{#1\}}\endgroup}
\newcommand{\ptheading}[2][PTBlue]{%
  \par\noindent{\calmregular\bfseries\normalsize\color{#1}#2}\par\vspace{3pt}}
\newcommand{\pttask}{Task: \ptfield{task}}
\newcommand{\ptcontext}{\pttask\quad Current subtask: \ptfield{subtask}}
\newenvironment{ptbox}[4]{%
  \begin{tcolorbox}[title={#2\enspace #3\hfill{\normalfont\footnotesize\color{black}#4}},
    coltitle=#1,coltext=black,colframe=#1,colback=#1Paper,colbacktitle=#1Paper,
    fonttitle=\calmregular\bfseries\small,fontupper=\normalfont\fontsize{8.7}{10.15}\selectfont,
    boxrule=.4pt,titlerule=.22pt,arc=3pt,boxsep=0pt,left=7pt,right=7pt,
    toptitle=1.6pt,bottomtitle=1.6pt,top=2.65pt,bottom=2.65pt,
    before skip=0pt,after skip=3.5pt,
    before upper={\raggedright\setlength{\parskip}{0pt}}]}{\end{tcolorbox}}
\newcommand{\ptitem}[2]{\par\noindent\hangindent=14pt
  \makebox[14pt][l]{\footnotesize #1.}#2\par}
The following examples illustrate 15 question types used in training. Each numbered alternative uses the current observation and the shared inputs in its heading. Gray fields mark variables.\par\vspace{5pt}

\ptheading{Object and Scene Recognition}
\begin{ptbox}{PTBlue}{A.1}{Scene Description}{}
\ptitem{1}{Describe the scene and manipulation in the current image.}
\ptitem{2}{What does this frame show? Describe the scene and manipulation.}
\ptitem{3}{Summarize the scene and manipulation in the image in natural language.}
\ptitem{4}{What scene and manipulation are shown in the current image?}
\ptitem{5}{Provide a caption describing the scene and manipulation in the current image.}
\ptitem{6}{Summarize the scene content and manipulation in this frame.}
\end{ptbox}
\begin{ptbox}{PTBlue}{A.2}{Scene Context}{}
\ptitem{1}{Describe the overall environment of the current scene.}
\ptitem{2}{Summarize the overall environmental characteristics of this frame.}
\ptitem{3}{Summarize the environmental background in the image in natural language.}
\ptitem{4}{What is the background environment like in this frame?}
\ptitem{5}{Provide a description of the environmental background in the image.}
\ptitem{6}{What overall environmental characteristics does the current image have?}
\end{ptbox}
\begin{ptbox}{PTBlue}{A.3}{Region Description}{}
\ptitem{1}{What kind of target object corresponds to the bounding box \ptfield{box}?}
\ptitem{2}{Based on the image, describe the annotated target inside the bounding box \ptfield{box}.}
\ptitem{3}{What is the target annotated by the box \ptfield{box}?}
\ptitem{4}{Describe the annotated target in the box \ptfield{box}.}
\ptitem{5}{What object does the bounding box \ptfield{box} refer to?}
\ptitem{6}{Briefly describe the target corresponding to the box \ptfield{box}.}
\end{ptbox}
\begin{ptbox}{PTBlue}{A.4}{Color}{}
\ptitem{1}{What color is the object in \ptfield{box}?}
\ptitem{2}{Report the color of the object located by \ptfield{box}.}
\ptitem{3}{The target region is \ptfield{box}. What color is the object?}
\ptitem{4}{Identify the color of the target inside bounding box \ptfield{box}.}
\ptitem{5}{Based on its visible appearance, describe the color of the target in \ptfield{box}.}
\ptitem{6}{What is the color of the object visibly associated with the \ptfield{side} arm gripper?}
\end{ptbox}
\begin{ptbox}{PTBlue}{A.5}{Material}{}
\ptitem{1}{What material does the object in \ptfield{box} appear to be made of?}
\ptitem{2}{Describe the apparent material of the object indicated by \ptfield{box}.}
\ptitem{3}{What material description is supported by the appearance of the object indicated by \ptfield{box}?}
\ptitem{4}{What visible material characteristics does the object in \ptfield{box} have?}
\ptitem{5}{The bounding box is \ptfield{box}. State the apparent material of the target.}
\ptitem{6}{What is the apparent material of the object visibly associated with the \ptfield{side} arm gripper?}
\end{ptbox}
\begin{ptbox}{PTBlue}{A.6}{Shape}{}
\ptitem{1}{Briefly describe the shape of the object within \ptfield{box}.}
\ptitem{2}{Identify the shape of the object inside bounding box \ptfield{box}.}
\ptitem{3}{Looking at region \ptfield{box}, what shape does the target have?}
\ptitem{4}{The bounding box is \ptfield{box}. State the overall shape of the target.}
\ptitem{5}{How would you describe the geometric form of the target in region \ptfield{box}?}
\ptitem{6}{What is the shape of the object visibly associated with the \ptfield{side} arm gripper?}
\end{ptbox}
\begin{ptbox}{PTBlue}{A.7}{Arm Identification}{\ptcontext}
\ptitem{1}{Name the primary manipulating arm in this frame.}
\ptitem{2}{Which arm in the image is acting as the primary manipulator?}
\ptitem{3}{Identify the primary manipulating arm in the image.}
\ptitem{4}{For the current manipulation, which arm is the primary manipulator?}
\ptitem{5}{Predict whether the left, right, or both arms will be involved in this subtask.}
\ptitem{6}{Which of the agent’s arms are likely to participate in this subtask?}
\end{ptbox}
\newpage
\ptheading{Object and Scene Recognition \normalfont\small\itshape (continued)}
\begin{ptbox}{PTBlue}{A.8}{Gripper State}{\ptcontext}
\ptitem{1}{Identify the current state of the gripper on the \ptfield{side} arm.}
\ptitem{2}{What gripper state can be seen for the \ptfield{side} arm in the image?}
\ptitem{3}{What state is the gripper on the \ptfield{side} arm showing at this moment?}
\ptitem{4}{Looking at the \ptfield{side} arm in the image, what state is its gripper in?}
\ptitem{5}{What is the current state of the gripper on the \ptfield{side} arm?}
\ptitem{6}{Briefly describe the current gripper state of the \ptfield{side} arm.}
\end{ptbox}
\begin{ptbox}{PTBlue}{A.9}{Contact Description}{\ptcontext}
\ptitem{1}{Briefly describe the contact between the gripper on the \ptfield{side} arm and the object.}
\ptitem{2}{What contact between the gripper on the \ptfield{side} arm and the object can be seen in the current image?}
\ptitem{3}{What visible contact does the gripper on the \ptfield{side} arm have with the object at this moment?}
\ptitem{4}{What contact is visible between the gripper on the \ptfield{side} arm and the object?}
\ptitem{5}{Describe the contact between the gripper on the \ptfield{side} arm and the object.}
\ptitem{6}{What is the contact situation between the gripper on the \ptfield{side} arm and the object in this frame?}
\end{ptbox}
\ptheading{Subtask Prediction}
\begin{ptbox}{PTBlue}{B.1}{Current Subtask}{}
\textbf{System}\enspace Describe the video by detailing the following aspects: 1. The main content and theme of the video.\par 2. Subtask: The tasks that the robot is currently doing under the global task.\par
\textbf{User}\enspace History observation: \ptfield{history}\quad Current observation: \ptfield{image}\par
Robot embodiment: \ptfield{embodiment}\quad Camera: \ptfield{camera}\par
Task instruction: \ptfield{task}\par
\textbf{Assistant}\enspace Subtask: \ptfield{instruction}
\end{ptbox}
\ptheading{Process Prediction}
\begin{ptbox}{PTBlue}{C.1}{Manipulated Object}{\ptcontext}
\ptitem{1}{Identify the object currently being manipulated by the \ptfield{side} arm.}
\ptitem{2}{State what target the \ptfield{side} arm is manipulating in this frame.}
\ptitem{3}{Which object is the \ptfield{side} arm likely to interact with during this subtask?}
\ptitem{4}{Predict the object likely to be assigned to the \ptfield{side} arm in this subtask.}
\ptitem{5}{Predict the objects likely to be handled in this subtask.}
\ptitem{6}{Which objects is the agent likely to manipulate over the current subtask?}
\end{ptbox}
\begin{ptbox}{PTBlue}{C.2}{Object State Change}{\ptcontext}
\ptitem{1}{Predict a plausible course for \ptfield{object} over this subtask, including any change or lack of change.}
\ptitem{2}{Over the current subtask, how might \ptfield{object} change or move? It may also remain unchanged.}
\end{ptbox}
\begin{ptbox}{PTBlue}{C.3}{Subtask Progression}{History observation: \ptfield{history}\quad \pttask}
\ptitem{1}{What overall sequence of interactions and visible changes might characterize the current subtask?}
\ptitem{2}{Infer a plausible overall course of the current subtask shown in this frame, including its interactions and outcome.}
\end{ptbox}
\ptheading{Spatial Localization}
\begin{ptbox}{PTBlue}{D.1}{Point Localization}{Output: $(x,y)$}
\ptitem{1}{Answer with point coordinates: where is the annotated point of \ptfield{object}?}
\ptitem{2}{Give the coordinates of the annotated point of \ptfield{object}.}
\ptitem{3}{Where is the annotated point of \ptfield{object}? Return its point coordinates.}
\ptitem{4}{Given the description \ptfield{object}, return the annotated point location of the target.}
\ptitem{5}{Locate \ptfield{object} in the image and output its annotated point.}
\ptitem{6}{Express the annotated point of \ptfield{object} as a pair of 2D coordinates.}
\end{ptbox}
\begin{ptbox}{PTBlue}{D.2}{Bounding Box Localization}{Output: $(x_1,y_1), (x_2,y_2)$}
\ptitem{1}{Find \ptfield{object} and return its bounding box.}
\ptitem{2}{Give the top-left and bottom-right coordinates of the bounding box for \ptfield{object}.}
\ptitem{3}{The object is described as \ptfield{object}. What are its bounding-box coordinates?}
\ptitem{4}{Which bounding box corresponds to the target described as \ptfield{object}?}
\ptitem{5}{Please detect the object described as \ptfield{object} in the image and return its bounding box.}
\ptitem{6}{Which rectangular region encloses \ptfield{object} in the image? Give its bounding-box coordinates.}
\end{ptbox}
\textit{Inputs.} History in B.1 and C.3 contains up to four earlier frames sampled at 2 Hz, oldest first.
\endgroup
\clearpage

%% file: sections/appendix_video_generation.tex
\clearpage
\section{Embodied Video Generation}
\label{sec:appendix_video_generation}

Stage~2 develops embodied visual generation capabilities through
three complementary tasks: text-to-image generation, single-view
video generation, and multi-view video generation.
These tasks jointly support the learning of visual appearance,
temporal dynamics, and cross-view consistency across diverse
embodied scenarios.
In this section, we first introduce the generation tasks and
subsequently detail the sample construction, data mixture, and
optimization strategies for continued video pretraining.

\subsection{Generation Tasks and Data Preparation}

\HWMLeadIn{Text-to-image generation (T2I).}
Given a textual description, the model generates an image that
captures the specified scene, objects, and spatial relationships.
This task facilitates the learning of visual appearance and
fine-grained text--image alignment.

\HWMLeadIn{Single-view video generation.}
Conditioned on a task instruction and an initial visual
observation, the model predicts a sequence of future observations
from the same camera.
This task focuses on capturing the temporal dynamics of embodied
interactions, including object motion, manipulation behaviors,
and changes in scene configuration.
We adopt a single-view configuration for EgoDex, EgoSuite Standard,
and the six first-person video subsets collectively referred to
as \emph{Egocentric Video} in our training mixture.

\HWMLeadIn{Multi-view video generation.}
Given a task instruction and synchronized initial observations
from multiple cameras, the model jointly predicts future
observations across all views.
This formulation encourages spatial consistency across viewpoints
and temporal coherence throughout the interaction.
At each timestamp, we spatially concatenate the camera views into
a single composite frame, maintaining a fixed layout across the
initial observation and all future frames.
We use three camera views for AgiBot, AgileX, and RoboTwin~2.0.
For EgoSuite Pro, the three views comprise one head-mounted camera
and two wrist-mounted cameras.

\HWMLeadIn{Unified frame layout.}
To accommodate both single-view and multi-view observations within
a unified representation, we adopt a fixed spatial layout with a
resolution of $320\times384$ pixels (width $\times$ height).
Each camera image is padded to the target aspect ratio before
resizing to preserve its original geometry.
The primary view occupies the upper $320\times256$ region of the
canvas, while two auxiliary views, each with a resolution of
$160\times128$, are arranged side by side in the lower region.
Missing views are filled with black pixels.
For single-view samples, only the primary view is populated,
leaving both auxiliary regions black.
This layout gives the model a consistent input format across
camera configurations.

\HWMLeadIn{Temporal sampling and alignment.}
Each training sample consists of a nine-frame temporal window
comprising one initial observation and eight future frames.
We adopt dataset-specific sampling strides to accommodate
differences in the native frame rates of individual data sources.
For example, RoboTwin~2.0 videos are recorded at 15~Hz and sampled
with a stride of three, resulting in an effective frame rate of
5~Hz and a prediction horizon of 1.6~s.

To align temporal representations across heterogeneous frame
rates, we parameterize temporal rotary positional embeddings
(RoPE) using physical time.
Specifically, each frame is assigned a temporal position
corresponding to its elapsed time in seconds relative to the
initial observation.
These temporal positions are computed from recorded timestamps
when available, or derived from frame offsets and the native
frame rate otherwise.
This formulation establishes a common physical time scale across
datasets while preserving the flexibility of dataset-specific
temporal sampling.

\HWMLeadIn{Semantic conditioning.}
We employ our fine-tuned embodied vision-language model (VLM)
as the multimodal encoder for video generation.
The VLM jointly encodes the initial visual observation and a
textual prompt constructed from the available annotations,
providing the video branch with semantic representations
that integrate visual observations and task semantics.

To improve robustness to variations in annotation completeness
and semantic granularity, we adopt a stochastic prompt
construction strategy involving three templates.
With probability 10\%, we omit all assistant-side annotation
fields.
The default template is sampled with probability 40\%, while
the remaining 50\% of samples use an enriched template that
incorporates additional descriptions of the scene, objects,
actions, and motion whenever available.
For the enriched template, we randomly discard two or three
eligible optional fields to increase prompt diversity and
mitigate over-reliance on individual annotation fields.

\subsection{Training Recipe}

\HWMLeadIn{Training data and schedule.}
Our video pretraining corpus comprises egocentric human videos,
real-world robot demonstrations, and simulated robot trajectories.
These complementary data sources cover a broad range of
embodiments, manipulation behaviors, object interactions, and
environmental dynamics.

Pretraining follows a two-phase curriculum. The first phase jointly optimizes single-view video and text-to-image generation at a 95:5 ratio, using the latter as an auxiliary task to preserve visual fidelity and fine-grained text--image alignment. The second phase focuses on multi-view video generation.

The pretraining datasets include six first-person video subsets in
addition to EgoSuite (Pro and Standard) and EgoDex, as well as
RoboDojo, ABC-130K, DROID, RoboTwin~2.0, RoboCasa, AgileX, and AgiBot.

\HWMLeadIn{Training objective.}
We optimize the flow-matching objective over the target video
latents, following the formulation in
Section~\ref{sec:video_pretraining}.
We update only the video
diffusion transformer (DiT), with the video and action loss
weights set to $\lambda_{\mathrm{video}}=1$ and
$\lambda_{\mathrm{action}}=0$, respectively.
The resulting Stage~2 video checkpoint initializes the video
branch in Stage~3.

\begin{samepage}
\HWMLeadIn{Noise scheduling.}
We adopt a shifted timestep sampling strategy for flow-matching
training.
For each video sample, we first draw a scalar $u$ uniformly
from $[0,1)$ and transform it into a noise level $\sigma$ using
a shift factor of $s=2.8$:
\begin{equation}
    \sigma = \frac{s u}{1+(s-1)u},
    \qquad
    t_{\mathrm{model}} = 1000\,\sigma.
\end{equation}
This transformation increases the sampling density at higher
noise levels.
We apply no additional timestep-dependent weighting to the
flow-matching loss.
\par
\end{samepage}

\HWMLeadIn{Optimization.}
We apply a weight decay of 0.01 to all trainable parameters
except biases and normalization parameters.
The learning rate is fixed at $2\times10^{-5}$ throughout
training without warmup.
We clip the global gradient norm to 1.0 and maintain an
exponential moving average (EMA) of the model parameters with
a decay rate of 0.9999.

\HWMLeadIn{Training infrastructure.}
Training is conducted on 64 NVIDIA B300 GPUs with a per-device
batch size of 64, yielding a global batch size of 4{,}096.
We employ BF16 mixed-precision training and ZeRO-2 distributed
optimization for computational and memory efficiency.

%% file: sections/appendix_midtraining.tex
\clearpage
\section{Unified World-Action Mid-Training}
\label{sec:appendix_midtraining}

Stage~3 initializes the video branch from Stage~2 and trains it jointly with a newly initialized action branch. The Stage~1 VLM remains frozen and conditions both branches. We first train on a mixture of human, real-robot, and simulated interactions, then continue on real and simulated robot data alone.

\subsection{Model Configuration}
\label{sec:model_configuration}

\ReportFloatRef[Table]{tab:model_configuration} summarizes the shared architecture. The video and action DiTs together contain 5.035B parameters. Including the VLM brings the total to 7.248B. We count the video VAE separately and exclude embodiment-specific projections and heads (Section~\ref{sec:embodiment_adaptation}).

\input{table/model_configuration}

The video DiT has eight groups of four blocks. Each group uses sliding-window attention twice, followed by dilated sliding-window attention and then Gated DeltaNet. In the 24 windowed attention blocks, action queries attend jointly to action tokens and to current and future video tokens from the same depth. We align video keys to the action time axis using RoPE. Packed history tokens influence action prediction through the video branch but are excluded from the keys and values passed to the action branch. In every fourth block, action self-attention uses only the action sequence. Both DiTs cross-attend to the frozen VLM's hidden states in all 32 blocks.

\subsection{World-Action Data Preparation}
\label{sec:midtraining_alignment}

From the observation at time $t$, we predict eight video frames at 5~Hz and 48 action steps at 30~Hz through $t+1.6$~s; we input the current EEF state separately, with future poses in the main camera frame at $t$.

\begin{figure}[!htb]
\centering
\begin{tabular}{@{}c@{\hspace{.012\linewidth}}c@{\hspace{.012\linewidth}}c@{}}
\includegraphics[width=.32\linewidth]{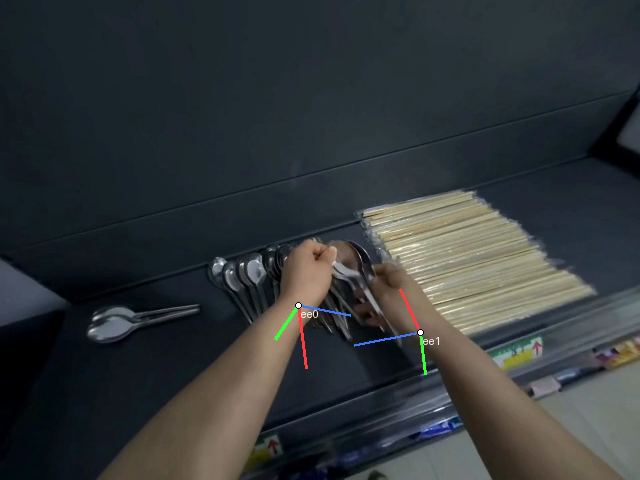} &
\includegraphics[width=.32\linewidth]{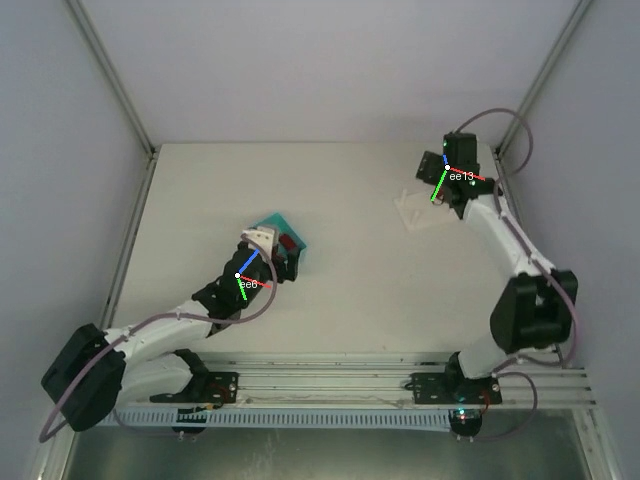} &
\includegraphics[width=.32\linewidth]{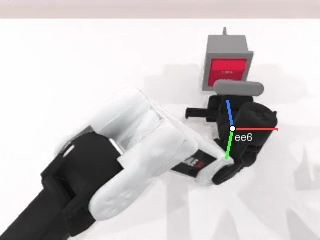} \\
\small EgoSuite: human hands & \small ABC-130K: real robot & \small RoboTwin 2.0 (clean): simulation
\end{tabular}
\caption{\textbf{EEF label alignment.} Red, green, and blue mark the measured local $x$, $y$, and $z$ axes (8~cm) projected into the main camera view. The model receives the images without overlays.}
\label{fig:midtraining_eef}
\end{figure}

We define the shared EEF origin at the human wrist or the base of the robot end effector so that its position is independent of finger length and joint layout (\ReportFloatRef[Figure]{fig:midtraining_eef}). Closing a hand or gripper moves its fingertips even when the wrist stays still. A wrist-centered frame keeps this change in opening separate from the motion of the hand as a whole.
For human hands, the initial $x$ direction points from the wrist toward the centroid of the index, middle, and ring knuckles; $z$ is the cross product of the wrist-to-index and wrist-to-little-finger knuckle vectors. We reverse both directions for the left hand, then orthonormalize the frame. We align robot gripper frames to the same axis convention.

For human hands, opening is the 3D thumb--index fingertip distance, clipped to 6.45--132.38~mm (left) or 5.55--114.75~mm (right) and mapped linearly from closed ($-1$) to open ($+1$). Parallel grippers use jaw separation on the same scale. Each side contributes a standardized position (3 channels), the first two rotation-matrix columns (6), and opening (1). A dexterous hand can reuse the shared pose while an embodiment-specific head predicts individual finger joints (Section~\ref{sec:cross_embodiment}). We mask missing channels and padded steps.

\HWMLeadIn{Action normalization.}
We apply per-channel z-score normalization to the translational components of the shared action representation, leaving the 6D rotation unchanged.
Normalization statistics are computed jointly across all mid-training datasets and retained during downstream adaptation.
Newly introduced embodiment-specific control channels, such as joint targets, are normalized using statistics from the corresponding downstream dataset.

\subsection{Training Recipe}
\label{sec:midtraining_schedule}

We train for approximately 188,000 steps (\ReportFloatRef[Table]{tab:midtraining_recipe}), adding RoboLab demonstrations for the final 6,500. We sample main-camera observations at 1~Hz, drawing 0--8 seconds of observation history initially and 0--20 seconds thereafter. Some sources use the full available history, up to the start of the episode.

\begin{table}[!htb]
\ReportTableStandard
\caption{\textbf{Stage~3 training recipe.} Steps are per phase, rounded to the nearest thousand. Human share is the fraction of samples drawn from human video at the end of each phase.}
\label{tab:midtraining_recipe}
\begin{tabularx}{\linewidth}{@{}Yrrr@{}}
\toprule
\TableHead{Training phase} & \TableHead{Steps} & \TableHead{Human share} & \TableHead{Observation history} \\
\midrule
Human and robot & 113,000 & 48\% & 0--8 s \\
Human and robot, extended history & 25,000 & 48\% & 0--20 s \\
Robot only & 50,000 & 0\% & 0--20 s \\
\midrule
\multicolumn{4}{@{}l}{Global batch size: 4,096 samples (64 per GPU). EMA decay: up to 0.999.} \\
\multicolumn{4}{@{}l}{Learning rate after warmup: $10^{-5}$ (video), $10^{-4}$ (action).} \\
\bottomrule
\end{tabularx}
\end{table}

We train on 64 NVIDIA B300 GPUs across eight nodes using BF16 mixed precision and DeepSpeed ZeRO-2. We use AdamW ($\beta_1=0.9$, $\beta_2=0.95$) with constant learning rates after warmup. We clip the gradient norm to 1 and give the masked video and action losses equal weight.

For the scaling experiments (Section~\ref{sec:scaling}), all five models use the same Stage~2 video checkpoint to initialize the video branch.

\label{sec:midtraining_instruction_dropout}
\HWMLeadIn{Instruction dropout for classifier-free guidance.}
We train with and without task text while retaining the visual observations, embodiment, and camera description. In extended-history training, 10\% of samples omit the task and subtask, providing the task-unconditioned prediction for classifier-free guidance (CFG). We sample the task alone for 40\%, the task and current subtask for 40\%, and a richer prompt with optional scene, object, or motion annotations for 10\%. For example, the utensil-sorting task in \ReportFloatRef[Figure]{fig:midtraining_eef} (left) has the subtask \emph{Align the silver spoons on the shelf}. We sample alternative phrasings where available and join successive subtasks in temporal order when a sample spans a transition.

\subsection{Inference Recipe}
\label{sec:inference_recipe}

HWM-0 supports different inference modes through the same world-action architecture. We distinguish explicit world prediction, joint world-action prediction, and robot control. For robot control, the video branch provides predictive features without requiring RGB decoding.

\HWMLeadIn{World prediction.}
We iteratively denoise future video latents conditioned on the observation context and task instruction, and decode the resulting latents into video frames.

\HWMLeadIn{Joint world-action prediction.}
We iteratively denoise future video latents and action chunks, with the action branch attending to intermediate video features. Both the predicted video and action trajectory are returned.

\HWMLeadIn{Robot control.}
We use two modes that trade off inference efficiency and manipulation precision.
In the \emph{fast mode}, we adopt one-pass future conditioning~\citep{fasterwam}: predictive visual features are extracted in a single video denoising step and reused throughout action denoising.
In the \emph{iterative mode}, the video and action branches are iteratively denoised, allowing the action branch to attend to progressively refined predictive visual features.
The fast mode reduces inference cost, while the iterative mode is preferred for precision-sensitive manipulation.
Neither control mode requires decoding the predicted video.

%% file: table/model_configuration.tex
\begin{table}[!htb]
\ReportTableStandard
\caption{\textbf{HWM-0 model configuration.} Shared parameter counts (B) and Stage~3 prediction settings.}
\label{tab:model_configuration}
\begin{tabularx}{\linewidth}{@{}p{.30\linewidth}Y@{}}
\toprule
\TableHead{Component} & \TableHead{Configuration} \\
\midrule
\multicolumn{2}{@{}l}{\TableGroup{Understanding branch (2.213B)}} \\
VLM architecture & Qwen3.5~2B \\
Vision encoder & 24 blocks, width 1,024, 16 heads \\
Language backbone & 24 blocks, width 2,048, feed-forward width 6,144 \\
Language attention & Full attention every fourth layer, linear attention elsewhere \\
\midrule
\multicolumn{2}{@{}l}{\TableGroup{Video DiT (4.083B) and separate video VAE (0.705B)}} \\
Video transformer & 32 blocks, width 2,560, feed-forward width 10,240 \\
Video autoencoder & Wan~2.2 TI2V-5B causal VAE, 48 latent channels \\
VAE compression $(t,h,w)$ & $4\times16\times16$ \\
Latent patch size $(t,h,w)$ & $1\times2\times2$ for current and future latents \\
History kernels $(t,h,w)$ & $1\times2\times2$, $2\times4\times4$, and $4\times8\times8$ \\
Positional encoding & 3D RoPE over relative time in seconds and spatial coordinates \\
\midrule
\multicolumn{2}{@{}l}{\TableGroup{Action DiT (0.952B)}} \\
Action transformer & 32 blocks, width 1,024, feed-forward width 4,096 \\
Input sequence & One clean state token followed by 48 noisy action tokens \\
Shared action space & 20D total (3D position, 6D rotation, and opening per side) \\
Positional encoding & 1D RoPE over action steps \\
\midrule
\multicolumn{2}{@{}l}{\TableGroup{Joint world-action modeling}} \\
Dot-product attention & 20 heads $\times$ 128 dimensions in both DiTs (2,560 total) \\
Prediction horizon & 1.6\,s, with 8 future frames at 5\,Hz and 48 actions at 30\,Hz \\
Training objective & Equally weighted masked video and action flow-matching losses \\
\bottomrule
\end{tabularx}
\end{table}

%% file: sections/appendix_benchmark_protocols.tex
\section{Simulation Benchmark Protocols}
\label{sec:protocol}

\subsection{Benchmark Tasks and Evaluation Protocols}
\label{sec:benchmark_protocols}

\HWMLeadIn{RoboDojo.}
RoboDojo~\citep{robodojopaper} uses a bimanual ARX X5 in Isaac Sim for 42 tasks: 12 Generalization, 8 Precision, 8 Long-Horizon, 6 Memory, and 8 Open tasks.
We evaluate all five categories in simulation. Each of the 12 Generalization tasks is tested with both standard layouts and randomized objects, clutter, backgrounds, and lighting.
The reference protocol uses three seeds with 50 episodes per task and seed. For each Generalization task, it splits these into 25 standard and 25 randomized episodes. The benchmark sets task-specific horizons from the 90th percentile of demonstration length, with a multiplier of $1.2$ for most tasks and $1.5$ for short automatically generated tasks.
Progress score (PS) gives partial credit and success rate (SR) counts episodes that complete the task. Overall PS and SR weight the five categories equally.

\HWMLeadIn{Mind2Act World.}
Mind2Act World~\citep{mind2actworld} uses a bimanual ARX X5 in Isaac Sim and defines 30 tasks, with 10 each for history-dependent reasoning (Mind), physical execution (Act), and their combination (Mind2Act).
We follow the full end-to-end evaluation protocol. For each task and each of three difficulty levels, we evaluate the same 50 instances in both Clean and Random scenes. Random adds clutter and varies surface materials and lighting while preserving the task instance.
Each policy runs 4,500 episodes per setting, for a total of 9,000 episodes. Both settings use a time limit of $1.2\times$ the 90th percentile of demonstration durations.
The task scorer awards partial credit on a 0--100 scale and checks task-specific conditions for success. We average Clean and Random results equally within each category. The overall score weights Mind, Act, and Mind2Act by 0.25, 0.25, and 0.50, respectively. Overall SR pools all 9,000 episodes.

\HWMLeadIn{RoboLab-120.}
RoboLab-120~\citep{robolabpaper} uses a Franka Panda with a Robotiq 2F-85 gripper in Isaac Sim for 120 language-conditioned manipulation tasks.
We evaluate the Default instruction setting on all 64 simple, 39 moderate, and 17 complex tasks.
We run ten trials per task, for 1,200 trials in total. Task-specific time limits range from 20 to 300 seconds of simulated time.
A rollout succeeds if it meets the task's goal condition. We pool trials within each difficulty and across all tasks to compute the corresponding SRs. The completion score gives a successful rollout full credit and otherwise uses its recorded subtask score.

\HWMLeadIn{RoboCasa365.}
RoboCasa365~\citep{robocasa365} evaluates household manipulation in simulated kitchens with a Franka Panda mounted on an Omron mobile base.
We evaluate a multi-task policy on 50 tasks in the pretraining kitchens. The task set comprises 18 Atomic-Seen, 16 Composite-Seen, and 16 Composite-Unseen tasks. The seen and unseen split names refer to the benchmark's Human300 task split.
The official protocol uses 50 rollouts per task and task-specific horizons.
A rollout is successful when it satisfies the task's completion predicate within its horizon. We average task SRs within each split and across all 50 tasks.

\HWMLeadIn{RoboTwin 2.0.}
RoboTwin 2.0~\citep{robotwin2} evaluates bimanual manipulation on Aloha-AgileX across 50 simulated tasks.
In the co-train track, we post-train HWM-0 on Clean demonstrations and evaluate the same checkpoint on both the Clean and Random splits.
Random varies the visual environment, clutter, and camera viewpoints.
We run 100 trials per task per split, for 5,000 trials per split and 10,000 in total. Task-specific limits range from 400 to 1,700 control steps.
SR counts episodes that satisfy the task success condition. We report the split-level SRs and their arithmetic mean.

\HWMLeadIn{LIBERO-Plus.}
LIBERO-Plus~\citep{liberoplus} applies controlled perturbations to the Spatial, Object, Goal, and Long suites of the simulated Franka manipulation benchmark LIBERO~\citep{libero}.
The test set comprises 10,030 perturbed instances across seven categories: camera viewpoint, robot initialization, language, lighting, background, sensor noise, and object layout. The categories contain different numbers of instances. We evaluate HWM-0 out of the box using the shared Stage~3 mid-training checkpoint, without benchmark-specific post-training.
SR counts rollouts that satisfy the task goal. In \ReportFloatRef[Table]{tab:libero_plus}, \emph{Reported} preserves the aggregate from the original source, and \emph{Mean} gives each of the seven category rates equal weight for comparison.

\HWMLeadIn{LIBERO-Pro.}
LIBERO-Pro~\citep{liberopro} extends the Spatial, Object, Goal, and Long suites of LIBERO~\citep{libero}, which use a simulated Franka arm.
We evaluate four types of perturbations. Object changes the objects to manipulate, Position changes their initial arrangement, Semantic rephrases the instruction, and Task changes the goal.
The reference protocol uses 50 evaluation episodes per task.
SR records whether the robot completes the goal under the perturbed setting. Avg.\ is the arithmetic mean of the four displayed SRs, rounded to two decimal places.

\HWMLeadIn{DexJoCo.}
DexJoCo~\citep{dexjoco} uses Franka Panda arms with Allegro hands in MuJoCo for six single-arm and five bimanual tasks spanning tool use, articulated-object manipulation, and bimanual coordination.
We report the randomized object placement setting, with separate means over all 11 tasks and over the 10 tasks that exclude Unlock iPad.
The benchmark's reference protocol uses 50 episodes per task and random seed, with three evaluation seeds.
A trial succeeds when it meets the task-specific completion condition. Both reported means weight the included tasks equally.

\HWMLeadIn{HandsOn.}
HandsOn~\citep{handson} evaluates dexterous manipulation in PhysX with ROKAE AR5-08 arms and first-generation Wuji Hands.
We use the 50-task split covering primitive, functional, and contact-rich interactions.
The multi-task protocol specifies 100 trials per task. The full evaluation horizon is three times the 75th-percentile expert duration for each task. We also score success at the unscaled 75th-percentile limit.
A rollout succeeds if it meets the task's success condition within the specified time budget. The aggregate SR weights all 50 tasks equally at each horizon.

\HWMLeadIn{Bench2Dex.}
Bench2Dex~\citep{bench2dex} evaluates bimanual tasks such as assembly, packing, and tool use across 26 task--embodiment settings and 12 robot embodiments that pair different arms and dexterous hands.
We use the vision-only multi-task track. Its four channels are None, Equivariance (geometric changes), Invariance (visual changes), and Full (both).
The reference protocol uses 50 episodes per task--embodiment setting and channel with task-partitioned seeds, for 5,200 episodes per policy. It sets the horizon to $1.5\times$ the recorded expert horizon for each task.
A rollout succeeds when the terminal predicate holds for the configured dwell time. Overall SR gives equal weight to all settings within each channel and then averages the four channels equally. Latched stage completion rate (LSCR) credits intermediate stages even when a rollout fails. The composite score combines SR, LSCR, and efficiency on successful trials.

\subsection{Embodiment-Specific Adaptation and Policy Execution}
\label{sec:embodiment_adaptation}

\input{table/benchmark_control_interfaces}

During unified world-action mid-training, HWM-0 learns task-space motion patterns from human, robot, and simulated interactions through a shared action representation (Section~\ref{sec:cross_embodiment}).
Our goal in downstream adaptation is to transfer these motion patterns to each robot while learning the controls needed to execute them.
To keep the motion prediction objective consistent across embodiments, we retain shared action supervision when fine-tuning the Stage~3 mid-training checkpoint (Section~\ref{sec:training}).
We add policy outputs only as required by the robot's control interface.

\subsubsection{Reusing the Shared Action Representation}

On RoboDojo, LIBERO-Plus, and LIBERO-Pro, the action space remains unchanged from mid-training.
For each active arm, the policy predicts a sequence of wrist-centered EEF poses and gripper openings.
We express all poses in an action chunk in the camera frame $C_t$ of the current observation (Section~\ref{sec:cross_embodiment}).

For execution, we transform the predicted poses into the controller's reference frame and account for the offset between the wrist and the gripper's control point.
The controller can use these poses directly or apply inverse kinematics (IK) to compute joint angle targets.

\subsubsection{Extending the Action Space for Embodiment-Specific Control}

EEF motion and gripper opening alone cannot capture individual finger movements during in-hand manipulation or mobile base motion.
We train the policy to predict these additional actions where needed and to output arm joint targets for direct joint-space control.

During fine-tuning, an embodiment-specific input projection maps the robot's proprioceptive state to a state token.
The cross-embodiment action adapter adds embeddings of the native control signals to the corresponding shared action tokens (Section~\ref{sec:cross_embodiment}).
A shared action head predicts shared actions from the action transformer's hidden states, while an embodiment-specific head predicts native actions from the same states.

\ReportFloatRef[Table]{tab:benchmark_control_interfaces} summarizes the action space used across the remaining seven benchmarks.
\emph{Arm dim.} counts arm outputs beyond the nine values per EEF pose (three translation and six rotation), excluding joint targets computed by IK.
\emph{Hand dim.} counts outputs beyond gripper opening, and \emph{Base dim.} counts mobile-base outputs.
On Mind2Act and RoboTwin 2.0, the policy predicts six joint targets per arm (12 in total), while on RoboLab-120 it predicts seven joint targets for the Panda arm; these policies retain the shared gripper-opening representation.
On RoboCasa365, the policy outputs 11 native task-space and mobile-base commands alongside the shared representation (six relative EEF components, one gripper command, and four base-motion values).
On DexJoCo, HandsOn, and Bench2Dex, EEF poses suffice for arm control while the policy predicts finger joint targets: 16 per hand on DexJoCo (16 single-arm, 32 bimanual), 20 per hand on HandsOn (40 total), and 12--44 across the bimanual embodiments in Bench2Dex.

\FloatBarrier

\subsection{Benchmark Post-Training}
\label{sec:benchmark_post_training}
Where downstream adaptation is used, we post-train HWM-0 from the unified world-action mid-training checkpoint on robot demonstrations using the action representation described in Section~\ref{sec:embodiment_adaptation}. LIBERO-Plus and LIBERO-Pro require no benchmark-specific post-training.
\ReportFloatRef[Table]{tab:benchmark_post_training} summarizes the post-training settings for the simulation benchmarks.
The RoboLab-120 comparison, InstructMove policy comparison, and real-world DROID evaluation use a shared HWM-0 checkpoint post-trained on DROID for 20,000 steps.

\input{table/benchmark_post_training}
\subsubsection{HWM-E2E Post-Training on RoboDojo}
\label{sec:robodojo_e2e}

Many RoboDojo tasks require coordinating multiple subtasks over extended horizons.
We therefore adopt HWM-E2E (Section~\ref{sec:downstream_adaptation}) for benchmark-specific post-training, jointly training the internal VLM planner and the world-action policy using robot demonstrations.
The planner operates with a given task procedure and visual observations, without an external agent.

%% file: table/benchmark_control_interfaces.tex
\begin{table}[t]
\ReportTableStandard
\caption{\textbf{Additional action dimensions for each robot embodiment.}
For each robot, we count the scalar outputs predicted at each step beyond the shared EEF pose and gripper opening. Zero indicates no extra output.}
\label{tab:benchmark_control_interfaces}
\setlength{\tabcolsep}{2pt}
\renewcommand{\arraystretch}{1.2}
\begin{tabular*}{\linewidth}{@{\extracolsep{\fill}}lccccccc@{}}
\toprule
\TableHead{Benchmark} & \TableHead{Mind2Act} & \TableHead{RoboLab-120} & \TableHead{RoboCasa365} & \TableHead{RoboTwin~2.0} & \TableHead{DexJoCo} & \TableHead{HandsOn} & \TableHead{Bench2Dex} \\
\midrule
Arm model & ARX X5 & Panda & Panda & AgileX & Panda & AR5-08 & Multiple \\
Arm count & 2 & 1 & 1 & 2 & 1 or 2 & 2 & 2 \\
End effector & Gripper & 2F-85 & Gripper & Gripper & Allegro & Wuji & Multiple \\
\midrule
Arm signal & Joints & Joints & EEF & Joints & EEF & EEF & EEF \\
Hand signal & Opening & Opening & Opening & Opening & Joints & Joints & Joints \\
\midrule
Arm dim. & 12 & 7 & 6 & 12 & 0 & 0 & 0 \\
Hand dim. & 0 & 0 & 1 & 0 & 16 or 32 & 40 & 12--44 \\
Base dim. & 0 & 0 & 4 & 0 & 0 & 0 & 0 \\
\midrule
\textbf{Total added} & 12 & 7 & 11 & 12 & 16 or 32 & 40 & 12--44 \\
\bottomrule
\end{tabular*}
\end{table}

%% file: table/benchmark_post_training.tex
\begin{table}[!ht]
\ReportTableStandard
\caption{\textbf{Benchmark-specific post-training settings for HWM-0.}
A dash (--) indicates that a setting is not used; LIBERO-Plus and LIBERO-Pro are evaluated directly with Stage~3 mid-training checkpoints without benchmark-specific post-training.}
\label{tab:benchmark_post_training}
\renewcommand{\arraystretch}{1.2}
\begin{tabular*}{\linewidth}{@{\extracolsep{\fill}}lccc@{}}
\toprule
\TableHead{Benchmark} & \TableHead{Global batch size} & \TableHead{Training steps} & \TableHead{Image augmentation} \\
\midrule
RoboDojo       & 768  & 50{,}000 & Color jitter \\
Mind2Act World & 256  & 50{,}000 & -- \\
RoboLab-120    & 2048 & 20{,}000 & Crop + jitter \\
RoboCasa365    & 1024 & 30{,}000 & -- \\
RoboTwin~2.0   & 2048 & 10{,}000 & Color jitter \\
LIBERO-Plus    & --   & OOB (Stage~3) & -- \\
LIBERO-Pro     & --   & OOB (Stage~3) & -- \\
DexJoCo        & 256  & 50{,}000 & -- \\
HandsOn        & 256  & 50{,}000 & -- \\
Bench2Dex      & 256  & 80{,}000 & -- \\
\bottomrule
\end{tabular*}
\end{table}
\FloatBarrier

%% file: sections/appendix_real_robot.tex
\section{Real-World Manipulation Protocols}
\label{sec:real_world_protocols}
We compare five policies on the same DROID tasks and evaluate task-specific HWM-0 checkpoints on a bimanual robot with dexterous hands.

\subsection{Generalist Manipulation on DROID}
\label{sec:droid_real_world_results}

\HWMLeadIn{Setup and trials.} The 7-DoF Franka Emika Panda uses a Robotiq 2F-85 parallel-jaw gripper, two external ZED~2 stereo cameras, and one wrist-mounted ZED Mini. We use HWM-0 after 20,000 post-training steps on DROID and public DROID checkpoints for the baselines. We reset the arm before every trial and match the ten initial layouts per task across policies. Retries share the trial's time limit; timeouts count as failures.

\HWMLeadIn{Scoring.} PS averages the share of available milestone credit earned (including partial credit) over ten trials. SR is the share of trials completed in time. Overall weights all eight tasks equally (\ReportFloatRef[Table]{tab:droid_real_world}).

\HWMLeadIn{Task instructions.} The atomic tasks are Place A2B, Spatial Pick, Open Drawer, and Color-Cued Stacking. Stacking uses ``Put the red block on the green block'' or ``Put the green block on the red block.'' Of the three compositional tasks, Dish Clearing (``Put both cups and the bowl into the bin'') and Object Sorting (``Pack the red objects in right container and blue object in the left container'') allow any placement order. Place and Close requires placement before drawer closure. Marker to Mug is the basic reference.

\HWMLeadIn{Results by task group.} HWM-0 leads on mean PS for atomic (72.81\%) and compositional tasks (74.67\%). Its atomic SR is 47.50\% (19/40), behind Cosmos3-Edge at 50.00\% (20/40). On compositional tasks, GR00T~1.7 leads at 26.67\% (8/30); HWM-0 reaches 13.33\% (4/30), all on Dish Clearing (4/10). HWM-0 records 0/10 successes each on Object Sorting (72\% mean PS) and Place and Close (73\%).

\input{table/droid_real_world}

\FloatBarrier
\subsection{Dexterous Physical Interactions}
\label{sec:dexterous_physical_protocol}

\HWMLeadIn{Platform and task adaptation.} Each 7-DoF Tianji arm carries a 20-DoF Wuji Hand~2. Both arms and hands receive joint angle targets at deployment. We fine-tune HWM-0 for 20,000 steps per task on teleoperated demonstrations collected on this platform: three hours for ironing and folding, six for clothes hanging, and six for bulb installation.

\HWMLeadIn{Ironing and folding.} A trial begins with ironing and continues with folding the same garment. We run ten trials on test-set garments and ten on garments of different colors and sizes that were absent from both training and adaptation.

\HWMLeadIn{Clothes hanging.} The robot picks up a hanger, uses both hands to insert it into the garment, and hangs the garment on a rack. Ten trials use a single garment; ten require the robot to hang a specified target from among several garments.

\HWMLeadIn{Bulb installation.} The robot must select the target bulb, align it with the socket, screw it in, and turn on the switch to light it. Ten trials use medium bulbs. The varied condition combines five trials with small bulbs and five with large bulbs.

\HWMLeadIn{Stage scores and aggregation.} Each clothing trial has six stages; each bulb trial has five. We score each stage as 1 for a pass and 0 for a failure. For PS, we calculate the percentage of stages passed in each trial and average these percentages, giving clothing and bulb trials equal weight. SR is the percentage of trials in which every stage scores 1 (\ReportFloatRef[Table]{tab:dexterous_real}).

%% file: table/droid_real_world.tex
\begin{table}[!htbp]
\ReportTableStandard
\caption{\textbf{Physical DROID trials by task and policy.} Cells give progress score (PS, gray; 0--100) / success rate (SR, black; \%) over ten trials. Overall weights the eight tasks equally. Bold and underlining mark the two highest distinct values per metric and row, including ties. Artic.: articulated object manipulation; IF: instruction following.}
\label{tab:droid_real_world}
\setlength{\tabcolsep}{2.2pt}
\begin{tabularx}{\linewidth}{lY*{4}{c}>{\columncolor{hwmTableOurs}}c}
\TableFlushRule{\heavyrulewidth}
\TableHead{Category} & \TableHead{Task} & \TableHead{$\pi_{0.5}$} & \TableHead{MolmoAct2} & \TableHead{GR00T 1.7} & \TableHead{Cosmos3-Edge} & \TableHead{HWM-0} \\
\TableFlushRule{\lightrulewidth}
Atomic IF & Place A2B & \IFCell{84.90}{50} & \IFCell{88.40}{60} & \IFCell{\underline{98.30}}{\underline{90}} & \IFCell{\TableBest{100.00}}{\TableBest{100}} & \IFCell{96.60}{80} \\
 & Spatial Pick & \IFCell{20.00}{20} & \IFCell{20.00}{20} & \IFCell{20.00}{20} & \IFCell{\underline{30.00}}{\underline{30}} & \IFCell{\TableBest{53.33}}{\TableBest{50}} \\
 & Open Drawer (Artic.) & \IFCell{40.00}{\TableBest{20}} & \IFCell{25.00}{0} & \IFCell{\underline{43.00}}{\underline{10}} & \IFCell{38.00}{0} & \IFCell{\TableBest{48.00}}{\underline{10}} \\
 & Color-Cued Stacking & \IFCell{85.60}{20} & \IFCell{88.10}{40} & \IFCell{90.70}{\underline{50}} & \IFCell{\TableBest{94.90}}{\TableBest{70}} & \IFCell{\underline{93.30}}{\underline{50}} \\[2.5pt]
Compositional IF & Dish Clearing & \IFCell{45.00}{10} & \IFCell{\underline{67.00}}{20} & \IFCell{61.00}{\underline{30}} & \IFCell{28.00}{0} & \IFCell{\TableBest{79.00}}{\TableBest{40}} \\
 & Object Sorting & \IFCell{\underline{72.00}}{10} & \IFCell{\TableBest{77.00}}{\TableBest{50}} & \IFCell{\TableBest{77.00}}{\underline{40}} & \IFCell{53.00}{0} & \IFCell{\underline{72.00}}{0} \\
 & Place and Close (Artic.) & \IFCell{\TableBest{77.00}}{\TableBest{30}} & \IFCell{70.00}{0} & \IFCell{60.00}{\underline{10}} & \IFCell{67.00}{\TableBest{30}} & \IFCell{\underline{73.00}}{0} \\[2.5pt]
Basic (reference) & Marker to Mug & \IFCell{77.49}{40} & \IFCell{69.15}{20} & \IFCell{89.10}{\underline{50}} & \IFCell{\TableBest{92.40}}{\TableBest{60}} & \IFCell{\underline{90.80}}{\underline{50}} \\
\TableFlushRule{.55pt}
\textbf{Overall} &  & \IFCell{62.75}{25.00} & \IFCell{63.08}{26.25} & \IFCell{\underline{67.39}}{\TableBest{37.50}} & \IFCell{62.91}{\underline{36.25}} & \IFCell{\TableBest{75.75}}{35.00} \\
\TableFlushRule{\heavyrulewidth}
\end{tabularx}
\end{table}